\documentclass{article}
\usepackage{graphicx,booktabs,longtable}
\usepackage{hyperref}
\usepackage{bookmark}
\usepackage[preprint]{icml2027}
\hypersetup{pdfsubject={Preprint}}
\usepackage{amsmath,amssymb,mathtools,amsthm}
\usepackage{tikz}
\usepackage{pgfplots,pgfplotstable}
\usetikzlibrary{arrows.meta,plotmarks}
\usepgfplotslibrary{fillbetween}
\pgfplotsset{compat=1.16}
\definecolor{ink}{HTML}{223349}
\definecolor{tealcap}{HTML}{007364}
\definecolor{rust}{HTML}{B34417}
\definecolor{bluecap}{HTML}{205687}
\definecolor{slate}{HTML}{60708A}
\pgfplotsset{
 paper/.style={scale only axis,axis lines*=left,axis line style={slate,thin},
   tick style={slate,thin},tick align=outside,major tick length=2pt,
   ymajorgrids,grid style={slate!22,line width=.3pt},font=\small,
   tick label style={font=\footnotesize,text=ink},label style={text=ink},
   legend style={draw=none,fill=none,font=\footnotesize,text=ink,
   cells={anchor=west},/tikz/every even column/.append style={column sep=6pt}},
   every axis plot/.append style={line width=1pt,mark size=1.8pt}},
 twin/.style={paper,width=6.45cm,height=3.45cm},
}

\newcommand{\revised}[1]{#1}
\newif\ifshowchanges
\showchangesfalse
\DeclareRobustCommand{\revmark}{\ifshowchanges\color{red}\hypersetup{linkcolor=red,citecolor=red,urlcolor=red}\fi}
\newcommand{\revtext}[1]{{\revmark #1}}

\ifdefined\XeTeXversion
\usepackage{kotex}
\setmainhangulfont{Noto Serif CJK KR}[ItalicFont={Noto Serif CJK KR}]
\setsanshangulfont{Noto Sans CJK KR}
\else
\input{glyphtounicode}
\fi
\newtheorem{theorem}{Theorem}
\newtheorem{proposition}{Proposition}
\newtheorem{lemma}{Lemma}
\newtheorem{corollary}{Corollary}
\DeclareMathOperator{\TV}{TV}
\DeclareMathOperator{\KL}{KL}
\DeclareMathOperator{\sm}{softmax}
\newcommand{\KF}{K_F}
\newcommand{\PF}{P_F}
\newcommand{\R}{\mathbb R}
\newcommand{\figref}[1]{Figure~\ref{#1}}
\newcommand{\tabref}[1]{Table~\ref{#1}}
\icmltitlerunning{Certifying MIL under Sparse Attention Score Perturbations}
\AtBeginDocument{%
  \lefthyphenmin=2
  \righthyphenmin=3
}
\begin{document}
\bookmark[level=0,dest=section.1]{1. Introduction}
\bookmark[level=0,dest=section.2]{2. Related Work}
\bookmark[level=0,dest=section.3]{3. Preliminaries}
\bookmark[level=0,dest=section.4]{4. Method}
\bookmark[level=0,dest=section.5]{5. Experiments}
\bookmark[level=0,dest=section.6]{6. Conclusion}
\twocolumn[
\icmltitle{Certifying Multiple Instance Learning under Sparse~Attention~Score~Perturbations}
\begin{icmlauthorlist}
\icmlauthor{Mingi Hong}{independent}
\end{icmlauthorlist}
\icmlaffiliation{independent}{Independent Researcher}
\icmlcorrespondingauthor{Mingi Hong}{me@mghong.dev}
\icmlkeywords{Multiple instance learning, certified robustness, attention pooling}
\vskip 0.3in
]
\printAffiliationsAndNotice{}
\begin{abstract}
In attention-based multiple instance learning (MIL), a small subset of instances can collectively dominate a prediction even when individual attention weights are capped.
We propose Coalition-Constrained MIL (CoCoMIL), which bounds the attention mass of each subset according to its size.
With patch evidence fixed, we characterize the exact worst-case redistribution of attention under sparse score perturbations. For a given input, we also derive the exact upper bound on the attention mass each subset can receive.
Sparse Prefix certifies predictions using these bounds. We bound its margin error and establish asymptotic sharpness for Coalition under specified scaling conditions.
\revised{Across three pathology datasets, we compare Coalition and Individual pooling on shared checkpoints with the same cap on each attention weight. Under unbounded score perturbations with a 5\% budget, moderate Coalition improves worst-case robust accuracy over Individual by at least 4.58 percentage points (pp) on average.}
With pooling fixed to moderate Coalition, Sparse Prefix raises certified robust accuracy by 4.78 pp over Exact-TV, which solves the total variation relaxation exactly.
In separate training comparisons, Scorer-Only Entropy improves clean classification by restricting direct entropy gradients to the attention scorer.
We also extend certification to bounded feature perturbations.
\end{abstract}

\section{Introduction}
Multiple instance learning (MIL) is a weakly supervised learning framework in which each bag receives a single label while individual instances remain unlabeled.
Identifying the instances that support the bag-level prediction is therefore a central challenge.
In histopathology, for example, a small lesion spanning only a few patches in a whole-slide image (WSI) may determine the diagnosis.
A model must therefore identify discriminative evidence under weak supervision while remaining robust to errors in estimating patch importance.

Attention-based MIL assigns an importance score to each patch and aggregates patch features using normalized attention weights \citep{ilse}.
Capping individual weights limits the influence of any single patch, but a group of high-scoring patches can accumulate substantial attention mass.

\begin{figure*}[!t]
\centering\resizebox{\textwidth}{!}{\input{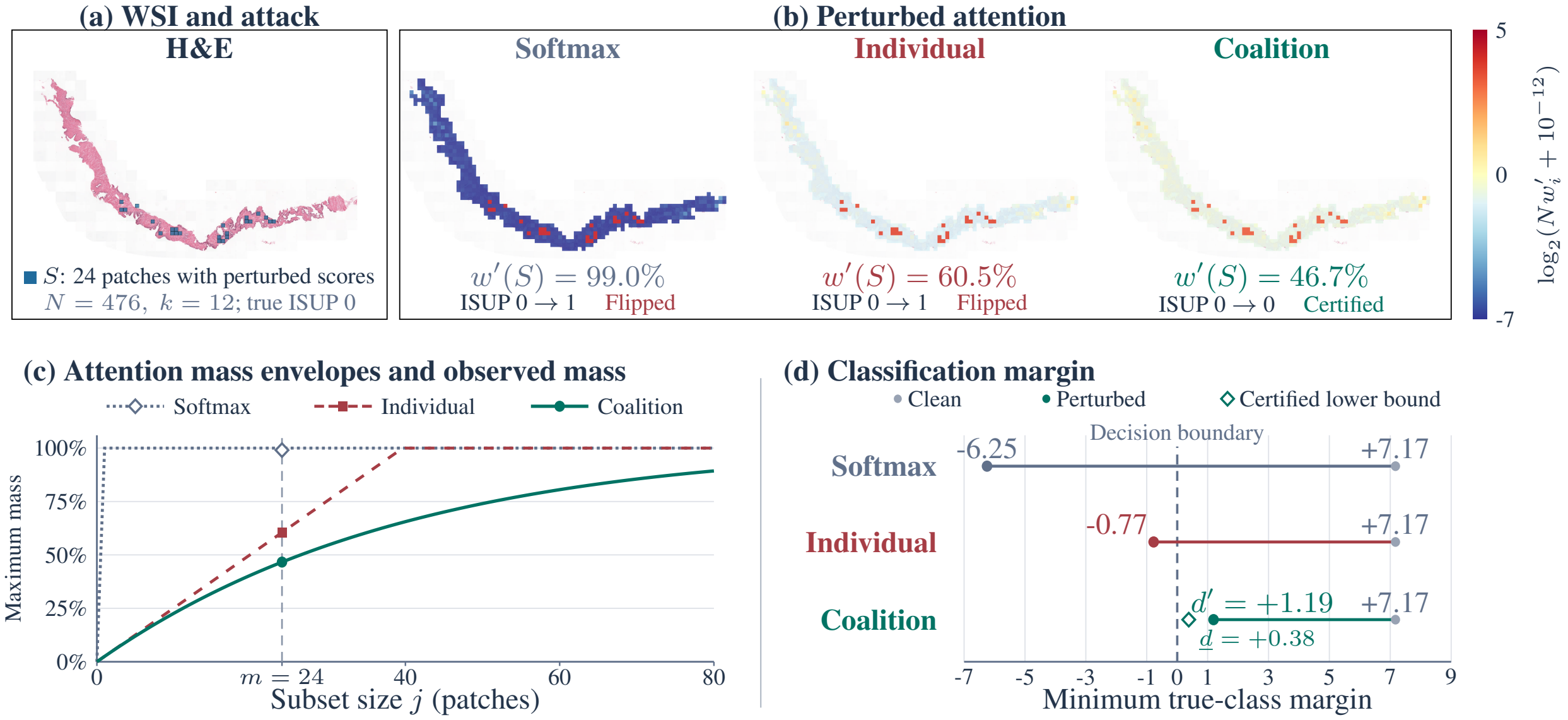}}
\caption{
Sparse score perturbations on PANDA Fold 5 ($N=476$, $k=12$, $m=24$), using the same SOE checkpoint, features, and classifier.
(a) H\&E image and perturbed set; (b) attention under the same architecture-bounded perturbation for all three pooling methods.
(c) Theoretical subset mass bounds and observed masses; (d) minimum true-class margins before and after perturbation.
\revised{Coalition certifies a margin of at least $+0.38$ against every competing class for up to 24 architecture-bounded score changes.}
}
\label{fig:example}
\end{figure*}

\figref{fig:example} shows an architecture-bounded attack on a PANDA slide.
Changing 24 of 476 scores gives those patches 60.5\% of the attention under Individual and flips the prediction despite a 2.52\% per-patch cap. With the same cap and edits, Coalition assigns them 46.7\% and preserves the correct prediction.
We call this concentration of attention on a small group of patches \emph{collective attention concentration}.

Prior work encourages the use of diverse cues by masking high-weight patches or increasing attention entropy during training \citep{acmil,mhim,aem}.
However, these training objectives provide no explicit inference-time bound on the attention mass assigned to a particular subset.
To study how collective attention concentration affects prediction stability, we vary a small number of attention scores while holding patch evidence fixed.
This isolates the effect of attention redistribution and lets us identify when errors in estimating patch importance can change a prediction.

We propose Coalition-Constrained MIL (CoCoMIL).
Its pooling operator, Coalition-Constrained Attention Pooling (CAP), limits the total attention that any group of patches can receive.
Under Coalition, the extra mass allowed per patch diminishes as the group grows.
CAP enforces these constraints by projecting the Softmax weights onto the feasible set.
It can also be applied at inference without retraining the model.

\begin{samepage}
How much attention can a subset actually receive on a given slide? Its size sets a cap, but the clean scores and edit budget may make that cap unreachable. Sparse Prefix uses the exact supremum for each group of lowest-evidence patches. If different groups require different edits, how conservative is the resulting certificate?
\par\end{samepage}

A separate question is whether gains in clean accuracy come from the pooling constraints or from training. Standard entropy regularization updates both the scorer and the feature adapter. Scorer-Only Entropy (SOE) restricts direct entropy gradients to the scorer while preserving the classification gradient path.

Our contributions are threefold.
\begin{itemize}
\item
We introduce CAP and exactly characterize its global worst-case attention redistribution under sparse score perturbations for general concave coalition envelopes.
\item
Global total variation (TV) sensitivity alone cannot rank pooling rules by robustness on a given input. We derive exact subset mass suprema and bound the Sparse Prefix margin error. An exact worst-case gap formula for a three-level evidence family yields asymptotic sharpness for Coalition.
\item
On shared checkpoints across three pathology test sets, moderate Coalition improves worst-case robust accuracy over matched-cap Individual by at least 4.58~pp on average under a 5\% unbounded score budget. We also certify bounded feature changes.
\end{itemize}

\section{Related Work}
\begin{figure*}[!t]
\centering
\resizebox{\textwidth}{!}{\input{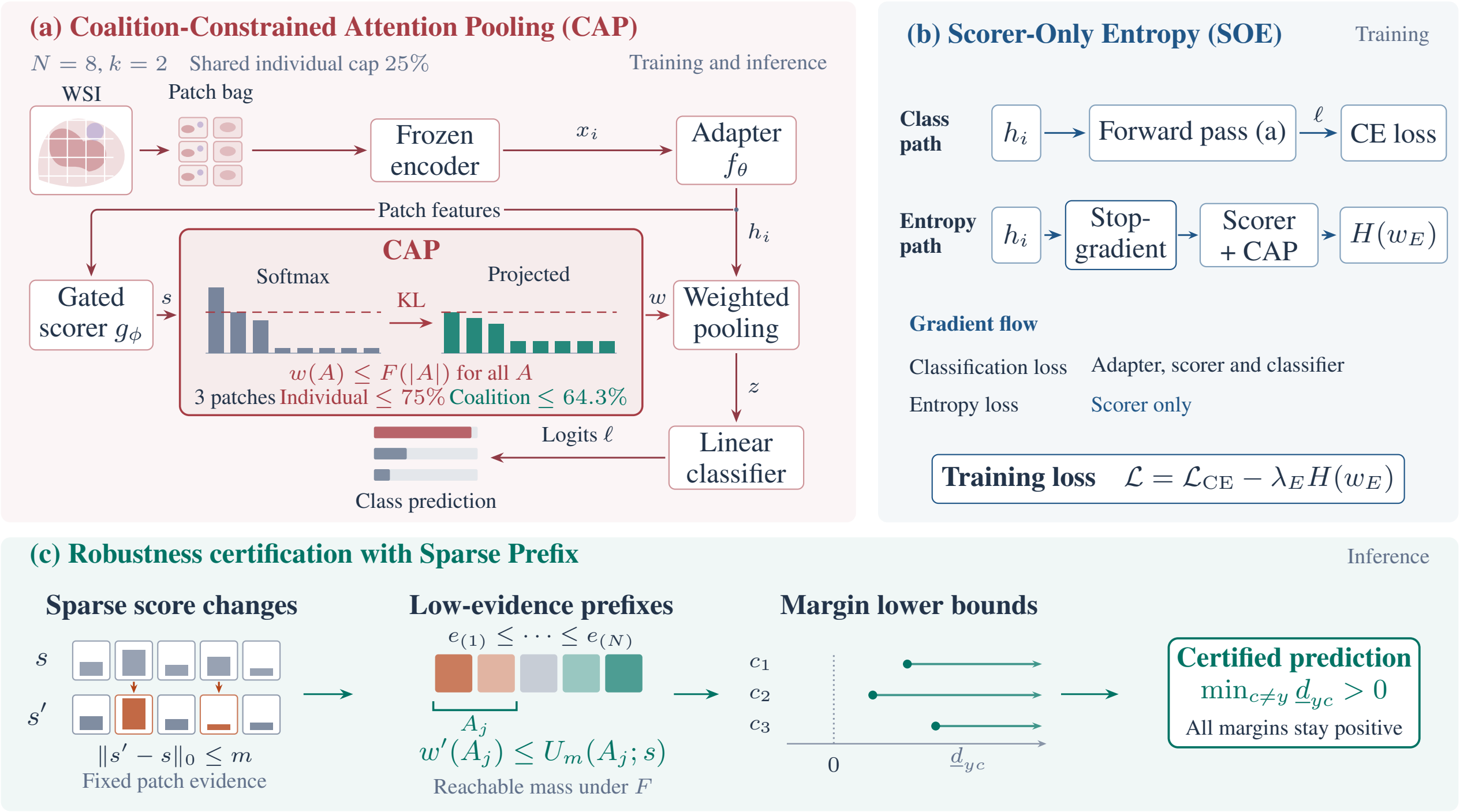}}
\caption{\revised{CoCoMIL overview. (a) CAP projects Softmax weights onto the feasible set. For $N=8$ and $k=2$, both methods cap each weight at $1/4$ (dashed line). Any three patches can receive at most $3/4$ of the attention under Individual and $9/14$ under Coalition. Here, Coalition reduces the top three patches' mass from $0.85$ to $9/14$. (b) SOE blocks entropy gradients to the adapter. (c) With fixed evidence, Sparse Prefix bounds reachable prefix mass. Positive margin lower bounds for all competing classes certify the prediction.}}
\label{fig:method}
\end{figure*}
\paragraph{Attention-based MIL and regularization.}
\revised{Attention-based MIL (ABMIL) \citep{ilse} can concentrate attention on a few patches, leaving other discriminative cues unused. To encourage broader coverage, prior work explores masking, entropy regularization, attention stabilization, and counterfactual interventions \citep{acmil,mhim,aem,asmil,cia}.}
SOE retains the entropy objective of Attention Entropy Maximization (AEM) but restricts its direct gradients to the attention scorer.
\paragraph{Robustness certification for attention.}
\revised{The choice of perturbation model determines which changes in attention a certificate covers.} CAR-MIL studies how local $\ell_1$-bounded perturbations to attention logits affect classification margins in MIL \citep{car}.

Vertex-Softmax exactly optimizes linear objectives over Softmax outputs given per-score intervals \citep{vertexsoftmax}.
For token perturbations in Transformers, \citet{ataei2026conic} presents an exact optimization method for fixed queries and a conic relaxation for varying queries.
We allow arbitrary changes to a limited number of scores. Under coalition constraints, the subset whose mass we seek to bound can include unedited patches, since projection can redistribute attention to them as well.

\paragraph{Constrained attention.}
\revised{Constrained Softmax caps individual weights \citep{martins,malaviya,box}. Our analysis also requires bounds on the total probability of each subset.}
\revised{The chance that a subsample intersects a given subset can define such a bound \citep{artstein}.}
Such constraints can be handled efficiently through majorization and projection onto a permutahedron \citep{rado,lim,blondel}.
Prior results on projection distances and monotonicity provide the mathematical tools needed to analyze the sensitivity of constrained attention distributions \citep{horodecki,fujishige,harks}.
These tools let us compute the projected distribution for a given score vector. For certification, we must also optimize over which scores change and by how much.

\paragraph{Robustness certification via subsampling.}
\revised{Randomized ablation and PointGuard certify predictions using the probability that a subsample avoids corrupted coordinates \citep{levine,pointguard}.}
PointCert aggregates predictions of deterministically partitioned subsets by voting \citep{pointcert}.
CAP uses the probabilities that subsamples drawn without replacement intersect specified subsets as upper bounds on attention mass and performs a single deterministic pooling operation.
Its certificate combines reachable attention mass bounds with patch-level evidence, without requiring repeated predictions over subsamples.

\section{Preliminaries}
\subsection{Attention-based MIL}
\revised{Attention pooling determines how much each patch contributes to the classification margin.} Given a bag of $N$ frozen patch features $x_i$, an adapter produces $h_i=f_\theta(x_i)$ and a scorer assigns unnormalized scores $s_i=g_\phi(h_i)$.
For $s=(s_1,\ldots,s_N)$, a pooling operator $P$ and a linear classifier with parameters $W,b$ yield
\begin{equation}
 w=P(s),\quad z=\sum_{i=1}^N w_i h_i,\quad \ell=Wz+b.
 \label{eq:mil}
\end{equation}
ABMIL uses $P(s)=\sm(s)$, where $w_i=\exp(s_i)/\sum_j\exp(s_j)$.
Let $y$ be the class predicted on the clean input and $c$ a competing class. Define patch evidence $e_i=(W_y-W_c)^\top h_i$ and bias difference $b_{yc}=b_y-b_c$, giving the margin $d_{yc}(w)=b_{yc}+w^\top e$.
Positive evidence favors the predicted class $y$, whereas negative evidence favors its competitor $c$.
With fixed patch features, attention redistribution alone can change the classification margin.

\subsection{Sparse Score Perturbations}
\revised{To isolate attention redistribution, we allow at most $m$ attention scores to change to arbitrary finite values.}
\[
 \mathcal U_m(s)=\{s'\in\R^N:\|s'-s\|_0\le m\}.
\]
We set $m=\min(N,\lceil\eta N\rceil)$ for a relative budget $\eta$ and allow unbounded increases and decreases.
\revised{We hold the bag composition, patch features, and model parameters fixed.}
\revised{Patch evidence is therefore fixed.}
We certify prediction invariance by establishing positive lower bounds on $d_{yc}(P(s'))$ for all $c\ne y$ and every $s'\in\mathcal U_m(s)$.
Sections 4.2.4 and 4.2.5 extend this threat model to bounded score changes and feature perturbations that affect attention scores and patch evidence.

\section{Method}
\subsection{Coalition-Constrained Attention Pooling (CAP)}\label{sec:pooling}
\revised{CAP limits collective attention concentration by bounding the mass of every subset according to its size. Sparse Prefix uses these constraints to certify predictions (\figref{fig:method}).}
For $[N]=\{1,\ldots,N\}$ and $A\subseteq[N]$, define $p(A)=\sum_{i\in A}p_i$ and assume a coalition envelope $F$ with $F(0)=0$, $F(N)=1$, and nonnegative, nonincreasing rank increments $v_j=F(j)-F(j-1)$.
CAP projects the Softmax weights onto a feasible set within the probability simplex $\Delta_N$:
\begin{align}
 \KF&=\{p\in\Delta_N:p(A)\le F(|A|),\ \forall A\subseteq[N]\},\notag\\
 \PF(s)&=\arg\min_{p\in\KF}\KL(p\Vert\sm(s)).
 \label{eq:kl}
\end{align}
We write $w=P_F(s)$ for the clean attention weights.
Concavity ensures that the additional mass permitted by the envelope is nonincreasing with subset size.
Whenever the clean Softmax distribution belongs to $\KF$, its KL projection leaves the attention weights unchanged.
\revised{The same constraints can still restrict attention after a perturbation.}

\paragraph{Coalition envelope.}
For a subsample fraction $\rho\in(0,1]$, we set $k=\lceil\rho N\rceil$, with smaller $k$ imposing tighter constraints.
Coalition bounds the mass on any $j$ patches by the probability that a uniformly sampled $k$-subset intersects them.
Individual caps each weight separately.
\begin{align}
 F_C(j)&=1-\binom{N-j}{k}\big/\binom Nk,\label{eq:cap}\\
 F_I(j)&=\min\{1,jk/N\}.\notag
\end{align}
Both share the individual cap $k/N$, and the union bound gives $F_C\le F_I$. Coalition therefore imposes subset constraints at least as tight as those of Individual.
Under Individual, the subset mass bound grows linearly with subset size until it reaches one.
For Coalition, the increment is the probability of sampling the new patch while missing all previous ones. This probability is nonincreasing with subset size.
\revtext{CAP projects the weights deterministically without subsampling. Appendix~\ref{app:envelopes} compares alternative envelopes.}

By majorization \citep{rado}, $\KF$ is the convex hull of permutations of $v$, enabling KL projection via sorting and block merging in $O(N\log N)$ time and $O(N)$ space without additional trainable parameters (Appendix~\ref{app:A}).

\subsection{Robustness Certification}
With patch evidence fixed, how far can attention move globally (Theorem~\ref{thm:tv}), and how much mass can a subset receive on a given input (Theorem~\ref{thm:prefix})? We bound the margin error from optimizing prefixes separately (Theorem~\ref{thm:sp-gap}) and show when the bound is sharp (Theorem~\ref{thm:sp-sharp} and Corollary~\ref{cor:sp-sharp}).

\subsubsection{Exact Global Sensitivity}
\revised{The envelope $F$ determines the largest possible redistribution under at most $m$ score changes. We measure redistribution by total variation, $\TV(p,q)=\tfrac12\|p-q\|_1=\max_{A\subseteq[N]}[p(A)-q(A)]$.}
For any subset of size $j$, the envelope bounds its mass between $L(j)=1-F(N-j)$ and $F(j)$.

\begin{theorem}[Sparse TV]\label{thm:tv}
Let $m_\star=\min(m,\lfloor N/2\rfloor)$ and $D_F(m)=F(m_\star)+F(N-m_\star)-1$. Then
\begin{equation}\label{eq:sparse-tv}
 \sup_{\substack{s,s'\in\R^N\\\|s'-s\|_0\le m}}\TV(\PF(s'),\PF(s))
 =D_F(m).
\end{equation}
\end{theorem}
Both score vectors vary in Eq.~\eqref{eq:sparse-tv}. Fixing the clean scores can reduce the supremum. We express TV as a subset mass difference. The difficulty is that projection can change the weights of unedited coordinates. We must control their contribution to TV even when some scores increase and others decrease. To do so, we compare two limiting projections with opposite edits on the same support. Coordinatewise ordering of their residual rank increments controls the unchanged coordinates. Moving $m_\star$ scores from very low to very high approaches the bound (Appendix~\ref{app:B}).
\begin{corollary}
We have $D_{F_C}(m)\le D_{F_I}(m)$.
\end{corollary}
A smaller global TV bound does not guarantee greater robustness on a given input. Even with identical clean weights and margins, either operator can be the only one to preserve the prediction under all allowed perturbations (Appendix~B.3, Proposition~\ref{prop:bidirectional}).

The \textbf{TV bound} is $d_{yc}(w)-D_F(m)(\max e-\min e)$ \citep{tv,gaubert}.
\revtext{It allows the entire TV budget to move mass from the highest- to the lowest-evidence patches.}

\subsubsection{Evidence-Aware Certification}
Sort $e_{(1)}\le\cdots\le e_{(N)}$. Let $A_j$ index the $j$ lowest values and $g_j=e_{(j+1)}-e_{(j)}$.
For $p=P_F(s')$ with $p(A_j)\le B_j$, summation by parts gives
\begin{equation}
 \begin{aligned}
 d_{yc}(p)&=b_{yc}+e_{(N)}-\sum_{j<N}g_jp(A_j)\\
 &\ge b_{yc}+e_{(N)}-\sum_{j<N}g_jB_j.
 \end{aligned}
 \label{eq:lower}
\end{equation}
With $W_j=w(A_j)$, \textbf{Envelope} uses $B_j=F(j)$ and \textbf{Combined} uses
\begin{equation}
 B_j=\min\{F(j),W_j+D_F(m)\}.\label{eq:combined-prefix}
\end{equation}
Since $g_j\ge0$, Combined is at least as tight as TV and Envelope. \textbf{Exact-TV} minimizes the margin over $\KF\cap\{p:\TV(p,w)\le D_F(m)\}$ (Appendix~\ref{app:C}). This relaxation can include distributions unreachable with $m$ score edits.

\subsubsection{Sparse Prefix Certification}
For fixed scores $s$ and a subset $A$, define the reachable mass supremum $U_m(A;s)=\sup_{\|s'-s\|_0\le m}P_F(s')(A)$. An exchange argument reduces the search to at most $m+1$ splits per subset between raising scores inside $A$ and lowering scores outside.

\begin{theorem}[Exact supremum of reachable subset mass]\label{thm:prefix}
Let $0\le m\le N$.
For each split $a+b=m$, $0\le a\le |A|$, $0\le b\le |A^c|$, choose the $a$ lowest-scoring coordinates within $A$ as $U$ and the $b$ highest-scoring coordinates outside $A$ as $V$.
Let $C=[N]\setminus(U\cup V)$.
Let $Q_d$ denote the residual KL projection onto the convex hull of the permutations of the rank increment vector $d$.
Setting $q=Q_{v_{a+1:N-b}}(s_C)$ yields
\begin{equation}
 U_m(A;s)=\max_{a,b}\big\{F(a)+q(A\cap C)\big\}.
 \label{eq:reach}
\end{equation}
\end{theorem}
The residual mass is $F(N-b)-F(a)$. The supremum may require scores tending to $\pm\infty$ (Appendix~\ref{app:D}). Setting $B_j=U_m(A_j;s)$ in Eq.~\eqref{eq:lower} gives \textbf{Sparse Prefix}, at least as tight as Combined. Each prefix bound is exact, but different prefixes may require incompatible edits. How large can the margin error be?
\begingroup\revmark
\begin{theorem}[Sparse Prefix approximation error]\label{thm:sp-gap}
For admissible $F$ and fixed $s$, let $d^*$ be the infimum of a class-pair margin under at most $m$ unbounded score edits. With fixed evidence of range $R_e=e_{(N)}-e_{(1)}$ and Sparse Prefix bound $L_{\rm SP}$,
\[
0\le d^*-L_{\rm SP}\le R_e\min\{D_F(m),1-F(m),1/\mathrm e\}.
\]
\end{theorem}
With two evidence levels, only one gap in Eq.~\eqref{eq:lower} is positive, so Sparse Prefix is exact. Can three levels make the bound sharp?

\begin{samepage}
\begin{theorem}[Three-level gap]\label{thm:sp-sharp}
Let $1\le m<N/2$ and $F$ be admissible. Let $e_t=(0^m,t^{N-2m},1^m)$ with $0\le t\le1$, where exponents denote counts. For a split into $x$ boosts and $y=m-x$ suppressions, set $c_x=(0^x,1^x,t^{N-2m},0^y,1^y)$. The bias cancels, so set it to zero. Then
\[
 \sup_{s\in\R^N}(d^*-L_{\rm SP})=\min_{x\in\{0,\ldots,m\}}v^\top c_x-L_{\rm SP},
\]
where $L_{\rm SP}=t[1-F(m)]+(1-t)L(m)$ is independent of $s$.
\end{theorem}
\end{samepage}
For $s=T e_t$ with $T>0$, the gap lies within $(\log N)/T$ of this supremum (Appendix~\ref{app:sp-gap}).
For Coalition, the $1-F_C(m)$ term in Theorem~\ref{thm:sp-gap} is asymptotically sharp. If $m/N\le1/2-\delta$ for fixed $\delta>0$, $k\le N-m$, and $km/N\to\infty$, then $\sup_{s,e:R_e>0}(d^*-L_{\rm SP})/R_e\sim1-F_C(m)$ (Corollary~\ref{cor:sp-sharp}). A small error can coexist with a negative worst-case margin.
\endgroup

\paragraph{Efficient certification.}
\revtext{Theorems~\ref{thm:sp-gap}--\ref{thm:sp-sharp} assume exact prefix suprema. If Combined is inconclusive, we refine conservative bounds until we reach a decision or the computational limit (Appendices~\ref{app:adaptive-prefix} and~\ref{app:sp-gap}).}

\subsubsection{Bounded Score Perturbations}
\revised{Bounded score changes restrict the attention mass reachable by each prefix. For CAP, we tighten the mass bounds and account for the shared perturbation support across prefixes. For Softmax, the positive normalizer lets us determine the margin sign exactly by optimizing its numerator under the same sparse budget (Appendix~\ref{app:E}.2--\ref{app:E}.5).}

\subsubsection{Feature-Space Certification}
\revised{Feature perturbations can change both attention and patch evidence. We bound their effects separately.}
Let $h'_i=h_i+\delta_i$ with $\|\delta_i\|_2\le r$ on a shared set $S$, $|S|\le m$, and $\delta_i=0$ elsewhere.
For a fixed gated scorer with tanh and sigmoid branch matrices $V,U$ and output weights $u$, the score change obeys
\[
 |\Delta s_i|\le\varepsilon=Gr,\quad
 G=\|u\|_2(\|V\|_{\rm op}+\tfrac14\|U\|_{\rm op}).
\]
Let $T$ denote the sum of the largest $m$ clean attention weights and define $H_t(x)=xe^t/(1-x+xe^t)$.
For perturbed attention $q=P_F(s')$, the mass on $S$ and the total variation satisfy
\begin{align*}
 q(S)&\le M_r=\min\{F(m),H_\varepsilon(T)\},\\
 \TV(w,q)&\le D_r=\min\{D_F(m),\varepsilon F(m),\\
 &\qquad\log(1-T+Te^\varepsilon)\}.
\end{align*}
Let $L_{yc}(m,\varepsilon;D_r)$ be a valid fixed-evidence margin lower bound using the architecture-bounded range, induced score limits, and TV bound. Then
\begin{equation}
 d'_{yc}\ge L_{yc}(m,\varepsilon;D_r)
 -r\|W_y-W_c\|_2M_r.
 \label{eq:feature-margin}
\end{equation}
The first term accounts for attention changes. By Cauchy--Schwarz, each modified patch loses at most $r\|W_y-W_c\|_2$ in evidence and their total mass is at most $M_r$. Positive bounds for all competitors certify invariance (Appendix~\ref{app:features}).

\subsection{Training with Scorer-Only Entropy (SOE)}
\revised{Certification is independent of the training objective. To study clean accuracy, we apply SOE to Softmax or CAP. Stop-gradient $\operatorname{sg}$ acts only on the adapter output in the entropy branch.}
\begin{align*}
 w_E&=P_F(g_\phi(\operatorname{sg}(h))),\\
 \mathcal L_{\rm SOE}&=\mathcal L_{\rm CE}-\lambda_E H(w_E).
\end{align*}
\revised{Here $\mathcal L_{\rm CE}$ is cross-entropy, $H$ is Shannon entropy, and $\lambda_E$ is its coefficient. SOE preserves the scorer's entropy gradients while blocking their direct propagation to the adapter. Scorer updates can still affect the adapter indirectly (Appendix~\ref{app:A}.4).}

\section{Experiments}

\noindent\revised{\textbf{RQ1.} Do coalition constraints improve worst-case robust accuracy over matched individual constraints?}

\noindent\revised{\textbf{RQ2.} How much does accounting for sparse reachability at each input tighten the certificate?}

\noindent\revised{\textbf{RQ3.} How do coalition constraints and entropy gradient routing affect clean classification and the trade-off between accuracy and robustness?}

\noindent\revised{\textbf{RQ4.} How does robustness vary with perturbation magnitude, prediction target, and changes in patch features?}

\subsection{Experimental protocol}
On shared Softmax + SOE checkpoints, RQ1 varies pooling and RQ2 varies the certificate at fixed pooling. For RQ3, we train separate models to isolate pooling and entropy routing. CoCoMIL uses fixed CAP during training and inference.
The fixed configuration uses $\rho=64/\bar N\approx0.1205$ and $\lambda_E=0.1$, where $\bar N$ is the mean training bag size in PANDA Fold 1.

\paragraph{Data and training.}
\revised{We use five folds on PANDA and five seeds on fixed CAMELYON17 (CAM17) and BRACS test sets \citep{cam,panda,bracs}, yielding 12,050 evaluations on 10,902 unique slides. Our primary experiments use frozen UNI2-h features \citep{uni}. We select the first checkpoint maximizing validation $J=(\text{Macro-AUROC}+\text{Macro-F1})/2$ and compute $\bar J$ by averaging $J$ equally over runs within each dataset and then across datasets (Appendices~\ref{app:F} and~\ref{app:G}).}

\paragraph{Constraint strength and baselines.}
\revised{We target effective intervention rates of 10, 30, and 60\% on validation data for weak, moderate, and strong constraints. Effective intervention requires $k>1$ and projection TV $\TV(w,\sm(s))\ge0.01$. Before testing, we match Individual to Coalition separately by individual cap, mean normalized effective sample size (ESS/$N$), or mean projection TV (Appendices~\ref{app:F}.3 and~\ref{app:F}.5). We chose to highlight the moderate setting after reviewing test results, so we treat strength-specific comparisons as exploratory.}

\paragraph{Perturbations and metrics.}
We allow unbounded edits to at most $m=\lceil0.05N\rceil$ scores and test architecture-bounded, training-quantile, and additive changes (Appendix~\ref{app:E}). Matched controls share attack and stopping rules. We verify feasibility and prediction reversal (Appendices~\ref{app:E}.6 and~\ref{app:G}.2). Worst-case robust accuracy ($\mathrm{RA}^*$) is the fraction correct under all allowed edits. Certified robust accuracy (CRA, $L$) counts certified correct samples. The attack upper bound $U$ counts initially correct samples that survived all tested attacks. All fractions use the full evaluation set.
\[
 L=\mathrm{CRA}\le\mathrm{RA}^*\le U\le\mathrm{Acc}_{\rm clean}.
\]
Certified balanced accuracy (CBA) averages class-specific CRA. The unresolved fraction is $U-L$. Bootstrap intervals quantify sampling uncertainty in both endpoints. For Coalition ($C$) and Individual ($I$) on the same samples under the same threat,
\begin{equation}
 L_C-U_I\le\mathrm{RA}_C^*-\mathrm{RA}_I^*\le U_C-L_I.
 \label{eq:gap}
\end{equation}
Thus, $L_C-U_I>0$ establishes higher worst-case robust accuracy for Coalition on the evaluated samples.
We average runs within datasets and weight datasets equally. Paired bootstrap 95\% CIs and Holm-adjusted $p$-values account for repeated observations and dataset-specific clustering (Appendix~\ref{app:G}).

\subsection{Effect of coalition constraints (RQ1)}
At a 5\% unbounded score budget, moderate Coalition improved worst-case robust accuracy over matched-cap Individual by at least 4.58~pp on average across three datasets.
\begin{table}[!ht]
\caption{%
Inference-time pooling on shared SOE checkpoints under moderate constraints and a 5\% score perturbation budget.
(a) Clean and robust performance under unbounded perturbations (\% except $\bar J$).
(b) Lower bounds on robust accuracy differences (pp), paired 95\% CIs, and Holm-adjusted $p$-values.
(c) Dataset-wise matched-cap comparisons. Differences use unrounded values.
}\label{tab:matched}
\centering\small
\setlength{\tabcolsep}{1pt}
\begin{tabular*}{\columnwidth}{@{\extracolsep{\fill}}lrrrrr@{}}
\toprule
(a) Pooling & $\bar J\uparrow$ & Acc.$\uparrow$ & CRA$\uparrow$ & CBA$\uparrow$ & $U$\\\midrule
Softmax & \textbf{.79907} & \textbf{77.26} & 0.08 & 0.07 & 0.08\\
Individual (cap) & .77536 & 75.28 & 9.88 & 8.12 & 11.07\\
Individual (ESS) & .77472 & 75.25 & 10.44 & 8.53 & 12.01\\
Individual (TV) & .77476 & 75.16 & \underline{11.09} & \underline{8.90} & 12.74\\
Coalition & \underline{.77927} & \underline{75.41} & \textbf{15.65} & \textbf{12.54} & 19.97\\\bottomrule
\end{tabular*}
\par
\vspace{2pt}
\begin{tabular*}{\columnwidth}{@{\extracolsep{\fill}}llr@{}}
\toprule
(b) Matching & $L_C-U_I\uparrow$ [95\% CI] & Holm $p$\\\midrule
\multicolumn{3}{l}{\textit{Unbounded}}\\
Cap & \textbf{+4.58} [2.73, 6.55] & .00030\\
ESS & \underline{$+3.64$} [1.83, 5.55] & .00060\\
TV & $+2.92$ [1.21, 4.73] & .00190\\\midrule
\multicolumn{3}{l}{\textit{Architecture-bounded}}\\
Cap & \textbf{+3.55} [1.97, 5.15] & .00030\\
ESS & \underline{$+2.61$} [1.08, 4.13] & .00140\\
TV & $+2.02$ [0.54, 3.52] & .00560\\\bottomrule
\end{tabular*}
\par\smallskip
\begin{tabular*}{\columnwidth}{@{\extracolsep{\fill}}lrrr@{}}
\toprule
(c) Dataset & $L_C\uparrow$ (\%) & $U_I$ (\%) & $L_C-U_I\uparrow$ (pp)\\\midrule
PANDA & 10.47 & 9.02 & $+1.44$\\
CAM17 & 6.60 & 3.50 & $+3.10$\\
BRACS & 29.89 & 20.69 & $+9.20$\\\midrule
Average & 15.65 & 11.07 & $+4.58$\\\bottomrule
\end{tabular*}
\end{table}%

\begin{table}[!ht]
\caption{%
CRA (\%) for each certificate under unbounded score perturbations with a 5\% budget, using shared SOE checkpoints and fixed pooling within each column.
}\label{tab:cert}
\centering\small
\setlength{\tabcolsep}{3pt}
\begin{tabular*}{\columnwidth}{@{\extracolsep{\fill}}lrrrr@{}}
\toprule
& \multicolumn{2}{c}{Moderate} & \multicolumn{2}{c}{Strong}\\
\cmidrule(lr){2-3}\cmidrule(lr){4-5}
Certificate & Individual & Coalition & Individual & Coalition\\\midrule
TV & 0.43 & 1.39 & 10.69 & 11.47\\
Combined & \underline{7.26} & 10.86 & \underline{27.00} & 29.77\\
Exact-TV & \underline{7.26} & \underline{10.87} & \underline{27.00} & \underline{29.85}\\
Sparse Prefix & \textbf{9.88} & \textbf{15.65} & \textbf{34.75} & \textbf{37.81}\\\bottomrule
\end{tabular*}
\end{table}%

\begin{samepage}Coalition's CRA of 15.65\% exceeded Individual's attack upper bound of 11.07\%. The lower endpoint in Eq.~\eqref{eq:gap} was positive on all three test sets (Table~\ref{tab:matched}c). The 95\% CI for the average lower endpoint was $[2.73,6.55]$~pp.\par\end{samepage}
Matching ESS and projection TV yields lower bounds of 3.64 and 2.92 pp, respectively. All three comparisons remain significant under architecture-bounded perturbations after Holm correction (\tabref{tab:matched}).
Moderate Coalition reduces clean $\bar J$ by 1.98 pp relative to Softmax and outperforms all three matched Individual baselines in $\bar J$, CRA, and CBA.

\begingroup\revmark
With ESS or TV matching, robust accuracy intervals separate on CAM17 and BRACS but overlap on PANDA (\tabref{tab:endG}). The matched-cap CRA gain persists across four training methods (Appendix~\ref{app:H}.5).

As Proposition~\ref{prop:bidirectional} shows, identical clean attention need not imply identical robustness. At the 5\% unbounded budget, Coalition certified 339 cases on 304 slides where both methods were initially correct and an attack overturned Individual. In 321 of these cases (94.7\%), clean weights, logits, and true-class margins agreed within $10^{-8}$. After attack, Individual exceeded the Coalition mass bound most at subset size $m$ in 90.3\% of the 339 cases (Appendix~\ref{app:I}.2).

On PANDA, the matched-cap advantage at 5\% transfers to Hibou-L and H-optimus-0 under both threats (\tabref{tab:enc-cap}).
\endgroup

\subsection{Certificate tightness and efficiency (RQ2)}
\begingroup\revmark
With moderate Coalition fixed at a 5\% unbounded score budget, replacing Exact-TV with Sparse Prefix raised CRA by 4.78~pp, from 10.87\% to 15.65\% (\tabref{tab:cert}). Transferring UNI2-h coefficients yielded gains of 5.20--6.75~pp across three PANDA encoders (\tabref{tab:enc-cert}).

In 32,256 synthetic cases with uniform scores, Sparse Prefix missed 105 of the 25,860 robust cases identified by Theorem~S1 and issued no false certificates (Appendix~\ref{app:boundary}).

On 17,220 sub-bags from 287 test slides ($k=N/8$), we tested each sub-bag's own clean prediction. With identical attacks, Sparse Prefix reduced the unresolved fraction from 15.82\% to 5.00\% relative to Exact-TV (\tabref{tab:subbags}).

Appendix~\ref{app:sp-chain} characterizes when Sparse Prefix dominates Exact-TV for all evidence vectors at fixed scores, envelope, and budget. Universal dominance remains open.

At 5\%, moderate Coalition certification took 8.18~ms per slide on average with cached scores and logits (Appendix~\ref{app:I}.5).
\endgroup

\subsection{Classification and robustness trade-offs (RQ3)}
\begin{table}[!ht]
\caption{%
Classification performance under controlled pooling and entropy gradient routing with a gated scorer of width 128.}
\label{tab:compactAblation}
\centering\small
\begin{tabular*}{\columnwidth}{@{\extracolsep{\fill}}llr@{}}
\toprule
Pooling & Entropy gradient & $\bar J\uparrow$\\\midrule
Softmax & None & .77640\\
Softmax & Full & .78831\\
Softmax & Scorer-only & \underline{.79907}\\\midrule
Fixed CAP & None & .77761\\
Fixed CAP & Full & .78781\\
Fixed CAP & Scorer-only & \textbf{.79957}\\\bottomrule
\end{tabular*}
\end{table}%

SOE accounts for most of the clean classification gain (\tabref{tab:compactAblation}). On shared checkpoints, moving from moderate to strong Coalition raised CRA from 15.65\% to 37.81\% under the 5\% unbounded budget while reducing clean $\bar J$ from .77927 to .72448 (\tabref{tab:training}).
CoCoMIL achieves the highest mean Joint score ($\bar J=0.79957$) among nine methods, exceeding AEM by 1.126~pp (95\% CI $[0.447,1.688]$~pp, Appendix~\ref{app:H}.1).

\paragraph{Component ablation.}
\revised{AEM and SOE use the same entropy coefficient $\lambda_E=0.1$ (Appendix~\ref{app:F}.2).}
Switching from full-gradient entropy regularization to SOE improves $\bar J$ by 1.08 pp with Softmax and 1.18 pp with fixed CAP (\tabref{tab:compactAblation}).
\revised{Adding fixed CAP to SOE improves $\bar J$ by 0.05~pp, with a confidence interval including zero (Appendix~\ref{app:H}.2).}

\paragraph{Matched classification budgets.}
\revised{At a 2~pp validation $J$-loss budget, Coalition improves robustness at comparable clean performance. We maximize validation CRA within budget for each pooling rule.}
\revised{Test $\bar J$ is 0.79510 for Individual and 0.79493 for Coalition.}
Under unbounded score perturbations with a 5\% budget, Coalition increases CRA from 5.41\% to 7.87\%, with a worst-case robust accuracy difference bounded by $[1.65,5.43]$ pp on the evaluated samples.
The lower bound is significant after Holm correction across five budgets ($p=0.01975$) but not across all 45 comparisons for this threat ($p=0.09085$). Individual has higher CRA at the smallest validation $J$-loss budget (\tabref{tab:matchedBudgets}).

\subsection{Robustness across perturbation regimes (RQ4)}
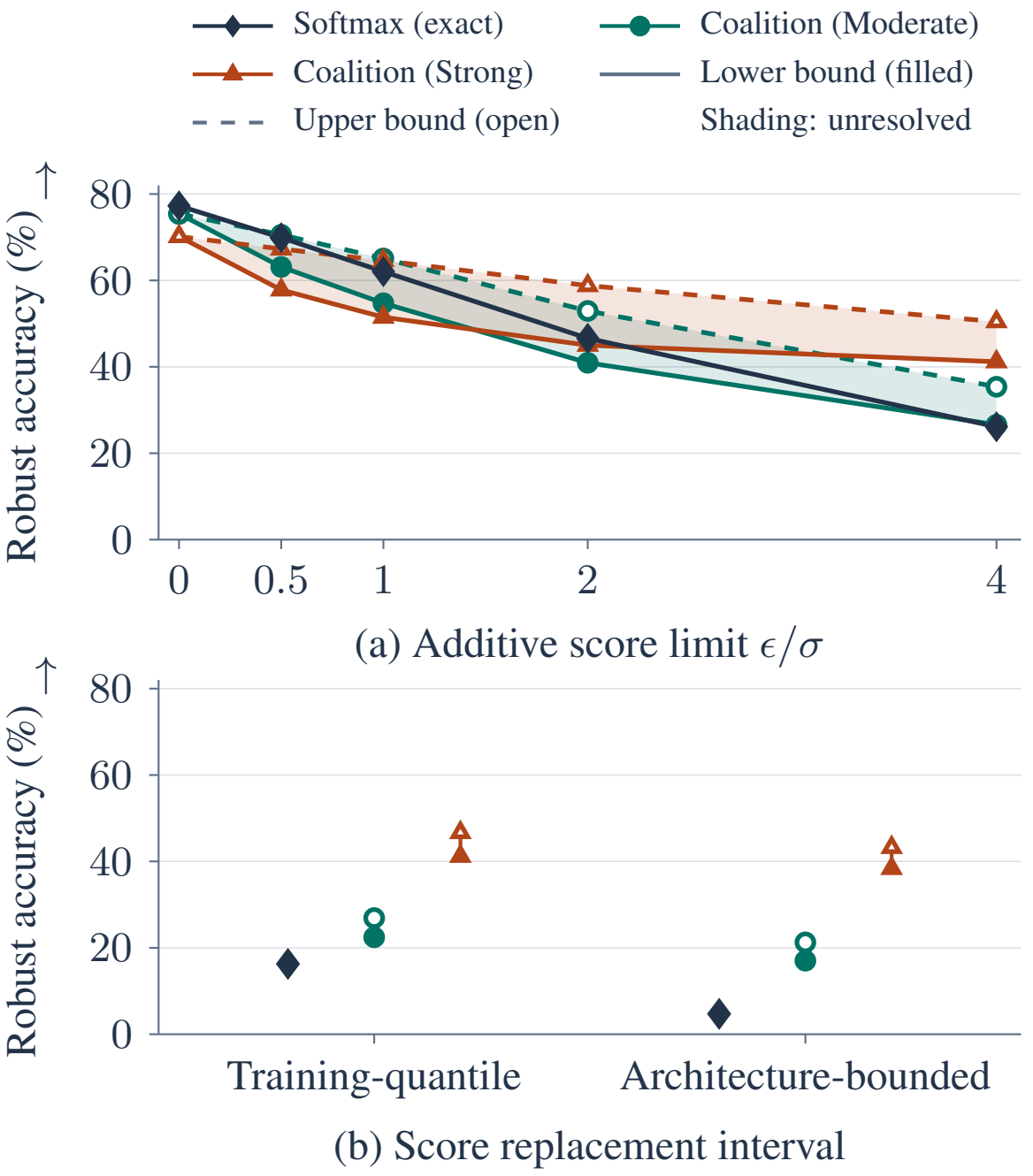
\begin{figure}[!ht]
\centering\begin{tikzpicture}
\begin{axis}[paper,name=additive,width=6.45cm,height=2.65cm,xmin=-.10,xmax=4.12,ymin=0,ymax=82,
 xtick={0,.5,1,2,4},ytick={0,20,40,60,80},xlabel={(a) Additive score limit $\epsilon/\sigma$},
 ylabel={Robust accuracy (\%) \rotatebox{-90}{$\uparrow$}},legend columns=2,legend style={at={(.5,1.08)},anchor=south,font=\scriptsize,column sep=2pt}]
\addlegendimage{ink,mark=diamond*,thick}
\addlegendentry{Softmax (exact)}
\addlegendimage{tealcap,mark=*,thick}
\addlegendentry{Coalition (Moderate)}
\addlegendimage{rust,mark=triangle*,thick}
\addlegendentry{Coalition (Strong)}
\addlegendimage{slate,thick,mark=none}
\addlegendentry{Lower bound (filled)}
\addlegendimage{slate,dashed,thick,mark=none}
\addlegendentry{Upper bound (open)}
\addlegendimage{empty legend}
\addlegendentry{Shading: unresolved}
\foreach \id/\col/\sym in {r3/tealcap/*,r4/rust/triangle*}{
 \edef\drawband{\noexpand\addplot[\col,name path=\id low,mark=\sym,forget plot]
  table[x=x,y=\id lo]{figures/data/additive.dat};
 \noexpand\addplot[\col,dashed,name path=\id high,mark=\sym,mark options={solid,fill=white},forget plot]
  table[x=x,y=\id hi]{figures/data/additive.dat};
 \noexpand\addplot[fill=\col,fill opacity=.14,forget plot] fill between[of=\id low and \id high];}
 \drawband
}
\addplot[ink,mark=diamond*,forget plot,mark size=2.5pt] table[x=x,y=softlo]{figures/data/additive.dat};
\end{axis}
\begin{axis}[paper,at={(additive.south west)},anchor=north west,yshift=-1.05cm,width=6.45cm,height=2.65cm,
 xmin=-.5,xmax=1.5,ymin=0,ymax=82,ytick={0,20,40,60,80},ylabel={Robust accuracy (\%) \rotatebox{-90}{$\uparrow$}},
 xtick={0,1},xticklabels={Training-quantile,Architecture-bounded},xlabel={(b) Score replacement interval}]
\addplot[only marks,ink,mark=diamond*,mark size=2.6pt] table[x expr=\thisrow{x}-.20,y=softlo]{figures/data/replacement.dat};
\pgfplotstableread{figures/data/replacement.dat}\rangesdata
\pgfplotstableforeachcolumnelement{x}\of\rangesdata\as\xx{%
 \pgfplotstablegetelem{\pgfplotstablerow}{r3lo}\of\rangesdata\edef\alow{\pgfplotsretval}
 \pgfplotstablegetelem{\pgfplotstablerow}{r3hi}\of\rangesdata\edef\ahigh{\pgfplotsretval}
 \pgfplotstablegetelem{\pgfplotstablerow}{r4lo}\of\rangesdata\edef\blow{\pgfplotsretval}
 \pgfplotstablegetelem{\pgfplotstablerow}{r4hi}\of\rangesdata\edef\bhigh{\pgfplotsretval}
 \edef\bars{\noexpand\draw[tealcap,thick] (axis cs:\xx,\alow)--(axis cs:\xx,\ahigh);
 \noexpand\draw[rust,thick] (axis cs:{\xx+.2},\blow)--(axis cs:{\xx+.2},\bhigh);}\bars}
\addplot[only marks,tealcap,mark=*] table[x=x,y=r3lo]{figures/data/replacement.dat};
\addplot[only marks,tealcap,mark=*,mark options={fill=white}] table[x=x,y=r3hi]{figures/data/replacement.dat};
\addplot[only marks,rust,mark=triangle*] table[x expr=\thisrow{x}+.2,y=r4lo]{figures/data/replacement.dat};
\addplot[only marks,rust,mark=triangle*,mark options={fill=white}] table[x expr=\thisrow{x}+.2,y=r4hi]{figures/data/replacement.dat};
\end{axis}
\end{tikzpicture}
\caption{
\revtext{Worst-case robust accuracy on shared SOE checkpoints at a 5\% budget.}
\revtext{(a) Additive changes in units of $\sigma$, the square root of mean within-slide training score variance. Zero denotes clean accuracy.}
\revtext{(b) Score replacement within training quantiles or the architecture-bounded range.}
\revtext{Diamonds show exact robust accuracy for Softmax. Coalition intervals span the certified lower and attack-based upper bounds. Their width is the unresolved fraction.}
}\label{fig:ranges}
\end{figure}

Rankings vary with score range (\figref{fig:ranges}). On CAM17, non-Negative status can be easier to preserve than exact grade.
\paragraph{Bounded score perturbations.}
Under architecture-bounded perturbations, moderate Coalition achieves 17.02\% CRA, above Softmax's exact robust accuracy of 4.71\%.
At $0.5\sigma$, Softmax's robust accuracy exceeds the attack-based upper bound of strong Coalition. Clean accuracy also differs.
At $2\sigma$, the CRA advantage over matched-cap Individual decreases to 0.37 pp after certificate refinement and is statistically inconclusive (\tabref{tab:boundedCertI}).

\paragraph{Class-specific robustness.}
At a 0.25\% unbounded score budget, moderate Coalition certified non-Negative status for all 221 initially correct CAM17 macrometastasis predictions and the exact grade for 142.
\revtext{At 5\%, all 66 correct predictions certified by moderate Coalition were Negative. Verified attacks changed 266 of its 268 initially correct non-Negative predictions to Negative (\tabref{tab:rareJ}).}

\paragraph{Feature-space robustness.}
We set the radius to the validation median of the maximum displacement under clustered replacements. For all changes within this radius, moderate Coalition certified 53.99\% of evaluations at 0.1\% and 0.0157\% at 5\%, matching Individual at 5\%. Sampled replacements at 5\% preserved 98.74\% of initially correct predictions for Coalition and 98.68\% for Individual (Appendices~\ref{app:J}.4--\ref{app:J}.7).

Appendix~\ref{app:survival} extends Sparse Prefix to survival ranking.

\section{Conclusion}
CAP limits collective attention concentration. We derive exact global TV sensitivity and subset mass suprema at a given input. Identical clean attention can still lead to different predictions under the same score edits. Optimizing prefixes separately can introduce a margin error. We bound it and prove asymptotic sharpness for Coalition in the regime of Corollary~\ref{cor:sp-sharp}.



\revtext{With 5\% of scores subject to unbounded changes, moderate Coalition improves worst-case robust accuracy over matched-cap Individual by at least 4.58~pp on average across three datasets. For moderate Coalition, Sparse Prefix raises CRA by 4.78~pp over Exact-TV. SOE accounts for most of the clean classification gain.}


\paragraph{Limitations.}
Theorems~\ref{thm:tv}--\ref{thm:sp-sharp} concern score edits with patch evidence fixed. The sharpness result assumes unbounded edits and exact prefix suprema. Even exact prefix bounds can yield a conservative margin when their optima require incompatible edits. Stopping refinement early can further loosen the certificate. Our feature certificates rely on a scorer Lipschitz bound and apply only in feature space. Aggregate robustness can mask class-specific risks on CAM17.

\clearpage
\bibliographystyle{icml2027}
\makeatletter
\let\originalbibsection\bibsection
\renewcommand{\bibsection}{%
  \originalbibsection
  \bookmark[level=0,dest=\@currentHref]{\refname}%
}
\makeatother
\bibliography{references}
\clearpage
\onecolumn
\appendix
\renewcommand{\thefigure}{S\arabic{figure}}
\renewcommand{\thetable}{S\arabic{table}}
\renewcommand{\thealgorithm}{S\arabic{algorithm}}
\setcounter{figure}{0}
\setcounter{table}{0}
\setcounter{algorithm}{0}
\providecommand{\theHalgorithm}{}
\renewcommand{\theHalgorithm}{supp.\arabic{algorithm}}
\pdfbookmark[0]{Supplementary Material}{paper.supplement}
\bookmark[level=1,dest=appendix.A]{A. Notation, Projection, and Gradient Routing}
\bookmark[level=1,dest=appendix.B]{B. Exact Robustness of Coalition-Constrained Attention}
\bookmark[level=1,dest=appendix.C]{C. Relaxed Certificates and Exact TV Optimization}
\bookmark[level=1,dest=appendix.D]{D. Sparse Reachability and Exact Margin Optimization}
\bookmark[level=1,dest=appendix.E]{E. Certification under Bounded Score Perturbations}
\bookmark[level=1,dest=appendix.F]{F. Data, Training, and Operating Points}
\bookmark[level=1,dest=appendix.G]{G. Evaluation Metrics and Statistical Inference}
\bookmark[level=1,dest=appendix.H]{H. Benchmark Details and Ablations}
\bookmark[level=1,dest=appendix.I]{I. Certificate Tightness and Computational Cost}
\bookmark[level=1,dest=appendix.J]{J. Rare Classes and Tissue Replacement}
\bookmark[level=1,dest=appendix.K]{K. Robustness Across Frozen Encoders on PANDA}
\bookmark[level=1,dest=appendix.L]{L. Certifying Patient-Level Survival Ranking}
\section*{Supplementary Material}
\begingroup\revmark
Appendices~\ref{app:A}--\ref{app:E} develop the projection, sensitivity, and certification results. Appendices~\ref{app:F} and~\ref{app:G} describe the experiments and inference procedures. Appendices~\ref{app:H}--\ref{app:encoder} examine classification, robustness, tissue replacement, and encoder transfer.

The fixed-CAP model in \tabref{tab:compactAblation} uses CAP during training and inference. Tables~\ref{tab:matched}--\ref{tab:cert} and Figures~\ref{fig:example} and~\ref{fig:ranges} compare inference or certification rules on shared Softmax + SOE checkpoints.
Appendix~\ref{app:survival} bounds patient-level concordance using certificates and attacks on shared survival checkpoints.
\endgroup

\begin{center}\small
\begin{tabular*}{\linewidth}{@{\extracolsep{\fill}}llll@{}}\toprule
Main result & Training & Comparison variable & Appendix\\\midrule
Table~\ref{tab:matched}, Figure~\ref{fig:example} (RQ1) & Softmax + SOE & \revtext{Pooling and matching} & \revtext{A.2, F.3, F.5, G, I.2, K.2}\\
Table~\ref{tab:cert} (RQ2) & Softmax + SOE & \revtext{Certificate at fixed pooling} & \revtext{C, \ref{app:sp-gap}--\ref{app:subbags}, G.3, I.3, I.5, K.3}\\
Table~\ref{tab:compactAblation} (RQ3) & Fixed CAP + SOE, etc. & \revtext{Pooling and entropy routing} & \revtext{A.5, F.1--4, H.1--2, H.4, K.5}\\
Figure~\ref{fig:ranges} (RQ4) & Softmax + SOE, etc. & \revtext{Score ranges and feature perturbations} & \revtext{E, G, H.5--6, I.4, J}\\\bottomrule
\end{tabular*}\end{center}
\begingroup\revmark
\tabref{tab:training} compares pooling on shared SOE checkpoints. Appendices~\ref{app:H}.3 and~\ref{app:H}.5 cover training choices, and Appendix~\ref{app:I}.2 covers clean-equivalent predictions. Appendix~\ref{app:D}.3 gives exact margins for uniform scores. Appendix~\ref{app:sp-gap} proves the error bound (Theorem~\ref{thm:sp-gap}), the three-level gap formula (Theorem~\ref{thm:sp-sharp}), and Coalition sharpness (Corollary~\ref{cor:sp-sharp}). Appendices~\ref{app:sp-compare}--\ref{app:sp-chain} cover dominance and reversals, and Appendices~\ref{app:boundary}--\ref{app:subbags} test certification near the decision boundary and on nonuniform sub-bags. See Appendix~\ref{app:envelopes} for envelope comparisons and Appendices~\ref{app:scaling} and~\ref{app:I}.5 for scaling.
\endgroup
\begin{figure}[!ht]
\centering\resizebox{0.62\textwidth}{!}{\input{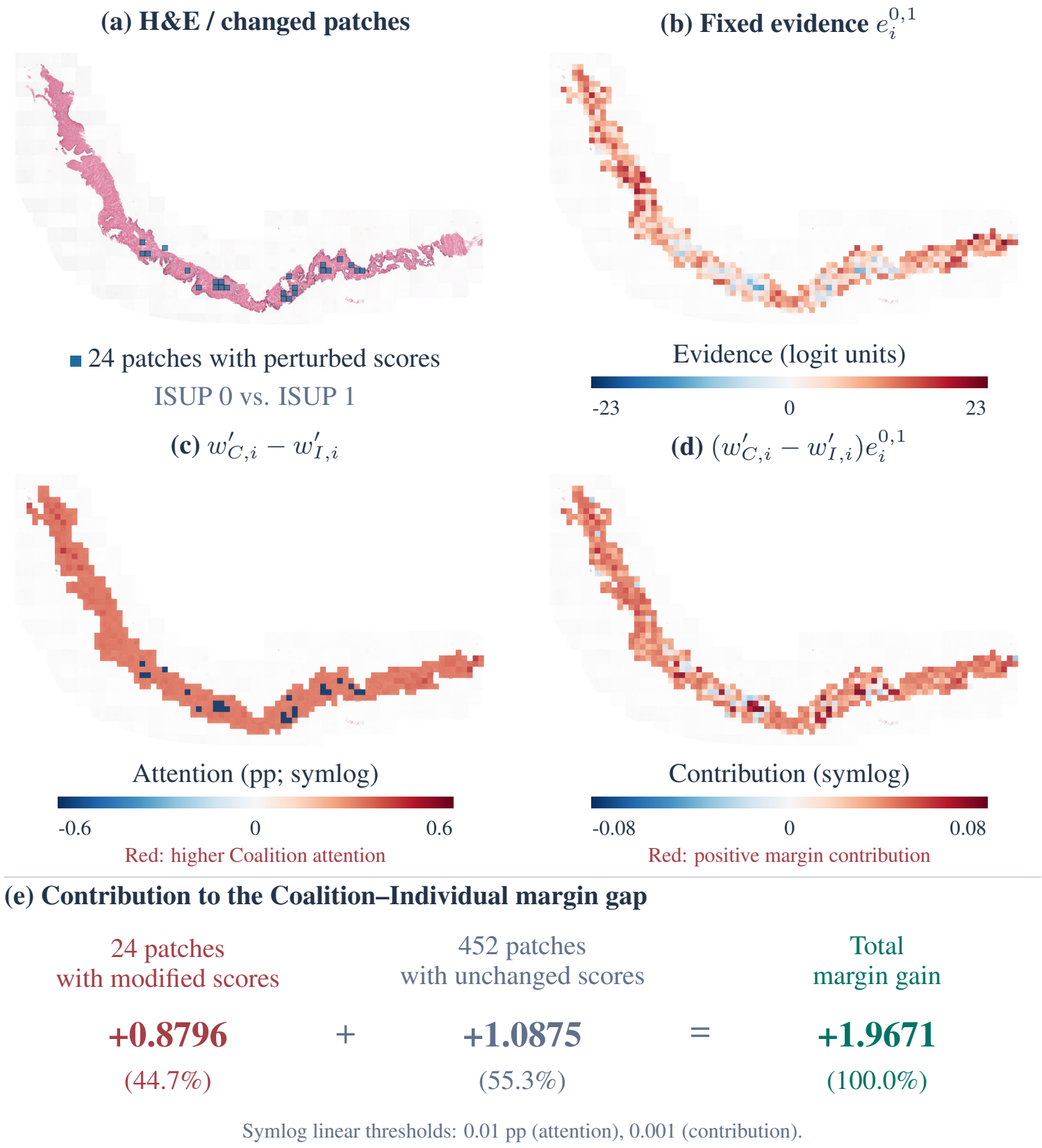}}
\caption{%
Spatial distribution and decomposition of the class-pair (ISUP 0 vs. 1) margin difference for the same PANDA slide and perturbation as in Figure~\ref{fig:example}.
\figref{fig:example}(d) shows the minimum margin over all competing classes.
Here, we compare the margins between ISUP 0 and ISUP 1 for the two pooling methods.
(a) Original H\&E image and set of patches with perturbed scores.
(b) Fixed evidence $e_i^{0,1}$, (c) the attention weight difference between Coalition and Individual after perturbation, and (d) the product of this difference and the evidence.
Red indicates a higher weight under Coalition in (c) and a positive contribution to the margin difference in (d).
(e) The fixed classifier has the same bias term for both pooling methods, which cancels in the margin difference. The resulting decomposition $\Delta d=\sum_i(w'_{C,i}-w'_{I,i})e_i^{0,1}$ separates contributions from the perturbed and remaining coordinates.
The contribution ratios follow from the evidence definition and fixed-bias decomposition in this example.}
\label{fig:wsiContribution}
\end{figure}

\clearpage
\paragraph{Score and Evidence Interventions.}
Let $(s,e)$ denote the original scores and evidence and $(s',e')$ the corresponding values obtained from the donor.
Comparing $(s',e)$, $(s,e')$, and $(s',e')$ using the same patch pairs reveals whether changing the attention weights or the discriminative evidence alone is sufficient to reverse the prediction.
The effects of the two changes on the margin need not be additive.

\begin{figure}[!ht]
\centering\resizebox{0.75\textwidth}{!}{\input{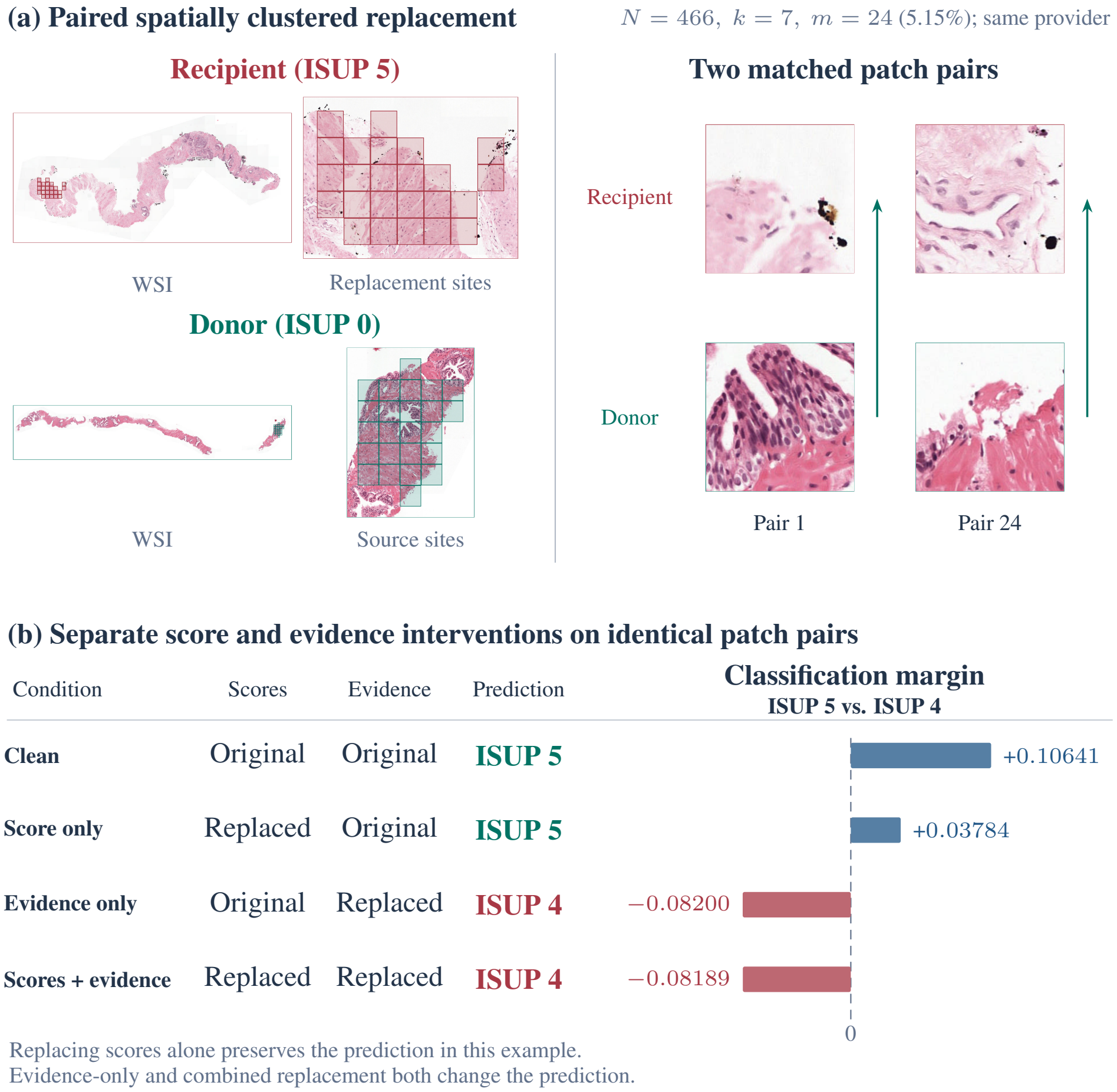}}
\caption{%
Decomposing score and evidence changes under spatially clustered tissue replacement at the frozen feature level in PANDA.
(a) Patches from another ISUP 0 slide from the same provider were matched one-to-one with the selected recipient patches.
The right-hand panel shows magnified views of two patch pairs.
Patient IDs could not be verified.
(b) With the same patch correspondence, score-only replacement preserves the clean prediction, while evidence-only and joint replacement reverse the prediction.
The margin is the logit difference between ISUP 5 and ISUP 4.
The score-only result in this example is an observation for a particular replacement, and no universal certificate was obtained.}
\label{fig:wsiTissue}
\end{figure}

\figref{fig:wsiTissue} presents an observation from a single slide with $k=7$.
\tabref{tab:casesJ} reports separate results for three slides with $k=1$ that were certified against unbounded score perturbations.
J.3 describes how replacement locations and donors were selected. J.4--5 report retention among samples correctly classified by both methods before perturbation and discuss the scope of certification.
\clearpage

\section{Notation, Projection, and Gradient Routing}\label{app:A}
The robustness analysis of CAP relies on the properties of the feasible attention set and KL projection.
We first characterize the geometry of the feasible set and derive the residual projection and monotonicity properties required for the proofs of Theorems~\ref{thm:tv} and \ref{thm:prefix}.
We then describe an efficient algorithm for the projection and the gradient routing in SOE.

\subsection{Feasible Set and Rank Increments}
Let $[N]=\{1,\ldots,N\}$, $w(A)=\sum_{i\in A}w_i$, $v_i=F(i)-F(i-1)$, and $L(j)=1-F(N-j)$.
We have $F(0)=0$, $F(N)=1$, and $v_1\ge\cdots\ge v_N\ge0$.
For $w\in K_F$, applying the subset constraints to $A$ and its complement gives $L(|A|)\le w(A)\le F(|A|)$.
\begin{proposition}[Majorization]\label{prop:maj}
Among all subsets of size $j$, the subset of indices of the $j$ largest entries of $w$ attains the largest mass.
Consequently, the subset constraints are equivalent to $\sum_{i=1}^j w_i^\downarrow\le\sum_{i=1}^j v_i$, with equality at $j=N$.
This is the definition of majorization, and the representation as a convex hull of permutations follows from Rado's theorem.

That is, $K_F=\operatorname{conv}\{\pi v:\pi\text{ is a permutation}\}$ \citep{rado}.
\end{proposition}

For the Coalition envelope, binomial coefficients with upper indices smaller than their lower indices are defined as zero.
The Coalition rank increments $v_j=\binom{N-j}{k-1}/\binom Nk$ are nonincreasing and satisfy the general envelope assumptions.
Both feasible sets consist of the uniform distribution at $k=1$ and equal the probability simplex at $k=N$. They also coincide at $k=N-1$.
For $2\le k\le N-2$, the feasible-set inclusion is strict, as shown in Appendix~B.3.

\subsection{KL Projection and Isotonic Regression}
For a nonnegative, nonincreasing vector $d$, define $Q_d(t)$ as the vector maximizing $\langle t,p\rangle-\sum_i p_i\log p_i$ over the convex hull of all permutations of $d$.
This set consists of vectors with total mass $\sum_i d_i$ for which the $j$ largest entries sum to at most $\sum_{i\le j}d_i$ \citep{rado}.
When dealing with residual coordinates, we retain this mass without renormalizing it to one.
We define the solution to be the empty vector when $d$ is empty and the zero vector when its total mass is zero.

We have $Q_v(s)=P_F(s)$.
On the probability simplex, the KL objective differs from $-\langle s,p\rangle-H(p)$ only by a constant, with Shannon entropy $H(p)=-\sum_i p_i\log p_i$.
Prior results on approximate majorization and separable optimization sensitivity provide related tools for studying projection distances and monotonicity \citep{horodecki,fujishige,harks}.
The objective is continuous and strictly concave over a compact convex set, so the solution is unique.
For finite scores and positive total mass, every component is positive.
Suppose a zero component exists.
Mixing with a uniform vector of the same total mass in proportion $\varepsilon$ increases the entropy contribution of the zero component by order $-\varepsilon\log\varepsilon$, whereas the changes in the linear term and the entropy contributions of positive components are $O(\varepsilon)$.
For sufficiently small positive $\varepsilon$, the objective increases, so every component of the optimal solution is positive.
Permuting the scores permutes the optimal solution accordingly. Swapping the masses of two coordinates whose scores and masses have opposite order improves the linear term of the objective.
We use this order-preserving property and the isotonic projection structure of permutahedra \citep{lim,blondel}.

With $z_i=\exp(t_i)$, the block ratios are the nondecreasing isotonic fit of $d_i/z_i$ in descending score order with weights $z_i$ \citep[Section~2]{henzi2022accelerating}. For positive increments, exponentiating the entropic projection formula of \citet[Proposition~3 and Eq.~(8)]{blondel} gives the same ratios. The proof below allows zero increments.
Score monotonicity determines the optimal support in Theorem~\ref{thm:prefix}. Monotonicity in rank increments lets us compare residual projections in Theorem~\ref{thm:tv}.
The block structure underlies the efficient projection computation in A.3.

\begin{lemma}\label{lem:mono}
Let $t_1\ge\cdots\ge t_n$ and $z_i=\exp(t_i)$.
Then
\[
 Q_d(t)_i=z_i c_i,\qquad
 c_i=\max_{l\le i}\min_{r\ge i}\frac{\sum_{j=l}^r d_j}{\sum_{j=l}^r z_j}.
\]
Increasing the score of one coordinate does not increase the mass of any other coordinate.
With $t$ fixed, increasing $d$ componentwise does not decrease the solution componentwise.
\end{lemma}
\begin{proof}
Consider the case of positive total mass.
Consider an interval starting from the first rank $l$ that has yet to be assigned to a block.
Define the ratio of the interval $[l,r]$ as $R(l,r)=\sum_{j=l}^r d_j/\sum_{j=l}^r z_j$.
Fix $l$, choose the largest $r$ minimizing $R(l,r)$, and assign this ratio to every coordinate of that block.
The ratio of the next block must be strictly larger.
Otherwise, merging the two blocks would violate either minimality or the longest-interval condition.
For every prefix of each block, the sum of $p_i=z_ic_i$ is at most the corresponding sum of $d$, with equality at the end of the block.
The last entry of the block is at least its corresponding entry of $d$, and the first entry of the next block is at most its corresponding entry of $d$, so descending order is preserved at block boundaries.
Thus $p$ belongs to the feasible set.
The objective's gradient entries $-1-\log c_i$ are nonincreasing and change only where cumulative constraints hold with equality.
By summation by parts, $\langle t-\mathbf 1-\log p,q-p\rangle\le0$ for every feasible $q$, establishing optimality.

When $l$ is the start of the block containing $i$, the inner minimization $\min_{r\ge i}R(l,r)$ in the lemma attains $c_i$ at the end of the block.
For any $l\le i$, choosing $r$ as the end of the block containing $i$ gives $R(l,r)\le c_i$.
This follows because the ratio of any block suffix is at most the ratio of the entire block.
This establishes the formula.
While the score ordering remains fixed, increasing one score can only increase the interval denominators, while increasing $d$ can only increase the numerators.
At the finitely many boundaries where the order changes, we use continuity of the unique solution with respect to the scores and symmetry of tied coordinates.
\end{proof}

\begingroup\revmark
\newtheorem{projectionequivalence}{Proposition}[section]
\begin{projectionequivalence}[Projection equivalence under matched caps]\label{prop:projection-equivalence}
Let $F$ satisfy the assumptions of Section~\ref{sec:pooling} and put $c=F(1)$.
For finite scores $s$, let $p=P_I(s)$ for $F_I(j)=\min(1,jc)$ and
$q=P_F(s)$. Order the coordinates by decreasing score and write
$A_j=\{1,\ldots,j\}$, including $A_0=\varnothing$. Then
\[
 \operatorname{TV}(p,q)
 =\max_{0\le j\le N}\{p(A_j)-F(j)\}.
\]
In particular, the two projections agree exactly if and only if
$p\in K_F$.
\end{projectionequivalence}

\begin{proof}
Since $q(A_j)\le F(j)$, the right-hand side is at most
$\operatorname{TV}(p,q)$. If $p=q$, equality follows at $j=N$.
Otherwise write $z_i=\exp(s_i)$. The capped-simplex KL solution is
$p_i=\min(c,\tau z_i)$ for a common $\tau>0$, by stationarity and
normalization. By Lemma~\ref{lem:mono}, $q_i=a_i z_i$ with nondecreasing block
multipliers $a_i$, and whenever $a_j<a_{j+1}$ the prefix is tight,
$q(A_j)=F(j)$. Let $t$ be the first index with $q_t>p_t$, which exists
by conservation of mass. As $q_t\le c$, we have $p_t=\tau z_t$ and
$a_t>\tau$. For all $i\ge t$, $p_i=\tau z_i$ and $a_i\ge a_t>\tau$,
so $q_i>p_i$. Hence $t>1$. Further,
$a_{t-1}\le p_{t-1}/z_{t-1}\le\tau<a_t$. Consequently
\[
 \operatorname{TV}(p,q)=p(A_{t-1})-q(A_{t-1})
 =p(A_{t-1})-F(t-1).
\]
As $p$ is sorted, zero violation is
equivalent to feasibility by Proposition~\ref{prop:maj}.
\end{proof}

\paragraph{Two checks for paired predictions.}
For the hypergeometric envelope with $1<k<N$,
$F_C(2)=2c-k(k-1)/(N(N-1))<2c$. If the original Softmax is
infeasible for $K_C$ but $p=q$, exactly one coordinate of $p$ must
be at the cap. Indeed, at least one is capped since otherwise $p$
would be the original Softmax, and two would violate the pair constraint.
This is a necessary check. The remaining prefixes must still be tested.

\begin{corollary}[Constraint violation under a shared perturbation]
For a common perturbed score vector $s'$ and a fixed class pair $(y,b)$,
write $e_i=(W_y-W_b)^\top h_i$, $R_e=\max_i e_i-\min_i e_i$,
$p'=P_I(s')$ and $q'=P_F(s')$. With shared evidence and bias,
if $d_{yb}(p')<0<\underline d^F_{yb}\le d_{yb}(q')$, then $R_e>0$ and
\[
 0<\frac{\underline d^F_{yb}-d_{yb}(p')}{R_e}
 \le \operatorname{TV}(p',q')
 =\max_j\{p'(A'_j)-F(j)\}.
\]
Here $A'_j$ is ordered by $s'$.
\end{corollary}
\begin{proof}
The common bias cancels in the margin difference. Since $q'-p'$ sums to zero, subtracting $\min_i e_i$ from each evidence value leaves the difference unchanged. The positive part of $q'-p'$ has total mass $\TV(p',q')$, so
\[
0<\underline d^F_{yb}-d_{yb}(p')\le (q'-p')^\top e
\le R_e\TV(p',q').
\]
This forces $R_e>0$. Dividing by $R_e$ and applying \revtext{Proposition~\ref{prop:projection-equivalence}} gives the claim.
\end{proof}
The maximizing prefix is defined by the perturbed score order. Its size can equal the budget even when its membership differs from the attack support.
\endgroup

\subsection{Pool-Adjacent-Violators (PAV) and Differentiation}
\paragraph{Computation.}
We use $d$ for a general residual problem and set $d=v$ for the full projection.
For scores $t_i$ in descending order, define the ratio $c(B)=\sum_{i\in B}d_i/\sum_{i\in B}\exp(t_i)$.
A block is a contiguous interval in score order sharing one ratio.
Initialize each rank as a singleton block and examine adjacent blocks in score order.
Because the ratios $c(B)$ must be nondecreasing, merge adjacent blocks $B,C$ whenever $c(B)\ge c(C)$.
Every prefix ratio of the merged block is at least its overall ratio, because both original blocks satisfy the prefix condition and the left block has a ratio at least as large as the right block's.
At termination, the optimality conditions of Lemma~\ref{lem:mono} therefore hold, and at most $n-1$ merges occur.
The forward pass takes $O(n\log n)$ time including sorting. With the blocks stored, the backward pass takes $O(n)$ time and the additional space requirement is $O(n)$.
In practice, a common maximum is subtracted before exponentiation, and block sums for extreme scores can be computed via log-sum-exp.

\begin{proposition}[Differentiation with fixed blocks]
Let the mass of a final block $B$ be $M_B=\sum_{j\in B}v_j$.
For the scalar training loss $\mathcal L$, let $g_i=\partial\mathcal L/\partial w_i$.
\revtext{On an open region where the partition of labeled coordinates into blocks is fixed,}
\[
 w_i=M_B\frac{\exp(s_i)}{\sum_{j\in B}\exp(s_j)},\qquad
 \frac{\partial\mathcal L}{\partial s_i}=w_i\left(g_i-\frac{\sum_{j\in B}w_jg_j}{M_B}\right).
\]
\end{proposition}
The first equation follows from the block ratio in Lemma~\ref{lem:mono}, and the second follows from differentiating softmax within the block.
This uses the isotonic projection and differentiation structure in Proposition 3, Lemma 2, and Proposition 4 of \citet{blondel}.
Tied scores receive equal mass.
\revtext{At active-set boundaries, an ordinary derivative may fail to exist. At equal-ratio ties, we use the block partition returned by the forward pass as a backward convention. For tied, strictly capped coordinates, this convention may differ from the derivative of the projection even where it exists. We used this convention when training Individual for \tabref{tab:indH}.}

\begingroup\revmark
For example, under Individual with $N=6$ and $k=2$, take $\exp(s)=(10,10,1,1,1,1)$. The first two weights stay at $1/3$ in a neighborhood of this input, so $\partial w_1/\partial s_1=0$. The forward pass merges the first two blocks because both ratios equal $1/30$. Applying the block formula to this merged block gives $(1/3)(1-(1/3)/(2/3))=1/6$. The merged partition is not locally fixed.
\endgroup
Even if some rank increments are zero, the final blocks have positive mass when the total mass is positive and scores are finite.
A residual problem with zero mass is treated as a constant zero vector.
For CAP with $k=1$, the feasible set consists of the uniform distribution alone, so the Jacobian with respect to scores is the zero matrix.
Even in this case, the classification loss still propagates gradients to the patch features through the weighted sum.

\paragraph{Minimum TV Distortion.}
Let $a$ be the softmax distribution sorted in descending order.
The TV distance from $a$ to any distribution in the feasible set is at least $\max_j(\sum_{i\le j}a_i-F(j))$.
The ratio of the projected distribution to $a$ is nondecreasing across blocks, so $a_i-w_i$ changes from positive to negative at most once.
If positive differences occur, the cumulative mass of the projection equals $F(j)$ at the block boundary where they end.
Thus this lower bound is attained.
If the input softmax distribution belongs to the feasible set, the minimum displacement is zero.
This is the distance from a distribution to the set, distinct from the distance between two projections in Theorem~\ref{thm:tv}.

\subsection{Gradient Routing in SOE}
\begin{figure}[H]
\centering
\resizebox{0.82\linewidth}{!}{\begin{tikzpicture}[font=\small,text=ink,>=Stealth,
 box/.style={draw=bluecap,fill=bluecap!5,rounded corners=2pt,
  minimum width=1.15cm,minimum height=.78cm,align=center},
 reg/.style={box,fill=tealcap!5,draw=tealcap},
 flow/.style={->,bluecap,thick},aux/.style={->,tealcap,thick}]
\node (x) at (0,0) {$X$};
\node[box] (h) at (2,0) {Adapter $f_\theta$};
\node[box] (s) at (5,0) {Scorer $g_\phi$};
\node[box] (w) at (8,0) {CAP $P_F$};
\node[box] (z) at (11,0) {$\sum_i w_i h_i$};
\node[box] (ce) at (14,0) {$\mathcal L_{\rm CE}$};
\draw[flow] (x)--(h);
\draw[flow] (h)--node[above] {$h$} (s);
\draw[flow] (s)--node[above] {$s$} (w);
\draw[flow] (w)--node[above] {$w$} (z);
\draw[flow] (z)--node[above] {classifier} (ce);
\draw[flow] (h.north)--++(0,.55) -| (z.north);
\node[above,bluecap] at (6.5,.95) {Patch features $h$};
\node[reg] (sg) at (2,-1.6) {Stop-gradient};
\node[reg] (se) at (5,-1.6) {Scorer $g_\phi$};
\node[reg] (we) at (8,-1.6) {CAP $P_F$};
\node[reg] (loss) at (11,-1.6) {$-\lambda_E H(w_E)$};
\draw[aux] (h)--(sg);
\draw[aux] (sg)--(se);
\draw[aux] (se)--node[above] {$s_E$} (we);
\draw[aux] (we)--node[above] {$w_E$} (loss);
\node[tealcap] at (14,-1.6) {Training only};
\end{tikzpicture}}
\caption{The two paths share the scorer and projection.
The stop-gradient operation in the lower path blocks the direct gradient from the entropy term to the adapter.
Only the upper path is used for inference.}\label{fig:paths}
\end{figure}
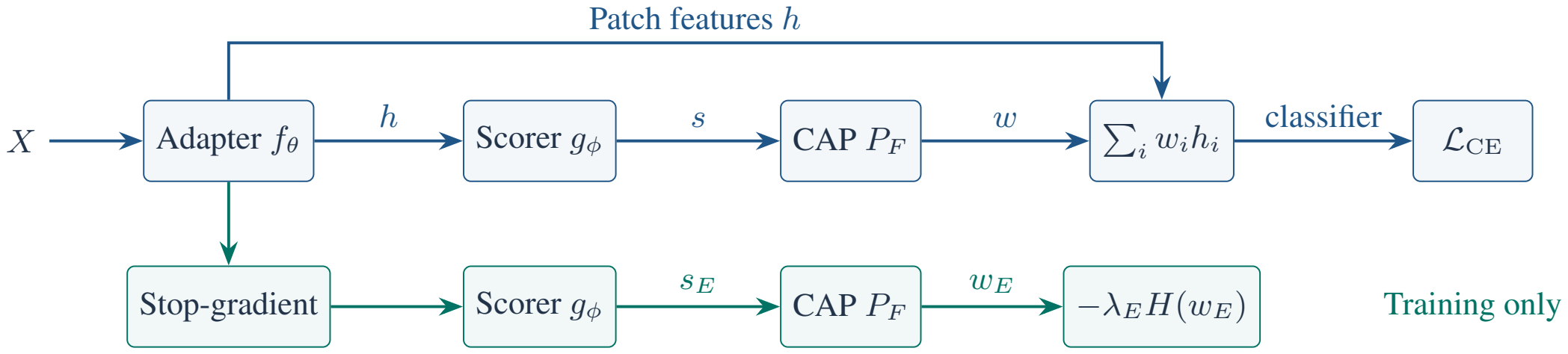

Let $g_\phi(h)=u^\top[\tanh(Vh+b_{\rm tanh})\odot\sigma(Uh+b_{\rm sig})]+b_{\rm out}$, where $\sigma$ is the sigmoid.
With identical forward inputs, parameters, and random states, $\operatorname{sg}(h)$ has value $h$ and zero derivative with respect to $h$.
Thus the gradient of the entropy term with respect to the scorer is identical to that under full-gradient entropy, with the direct gradient to the adapter removed. \revtext{Both paths use the same backward convention at ties.}
All CE derivatives are preserved.
The two training paths and the location of stop-gradient are shown in \figref{fig:paths}.
The two branches use the same scorer and projection, requiring no additional trainable parameters.
Selectively blocking auxiliary gradients to shared representations has also been used in other learning problems \citep{yarats}.
This gradient equality need not hold between checkpoints reached along different training trajectories.
\begin{algorithm}[ht]
\caption{One training step of CoCoMIL}
\begin{algorithmic}[1]
\REQUIRE Bag $X$, label $y$, envelope $F$, entropy coefficient $\lambda_E$
\STATE $h\gets f_\theta(X)$, $s\gets g_\phi(h)$, $s_E\gets g_\phi(\operatorname{sg}(h))$
\FOR{each $t$ in the ordered list $(s,s_E)$}
\IF{$F(j)=j/N$ for all $j$ ($k=1$ in CAP)}
\STATE Assign uniform weights $\mathbf{1}/N$ and designate each coordinate as a singleton block.
\STATE Set the score Jacobian to zero.
\ELSE
\STATE Obtain the permutation that sorts $t$ in descending order and initialize an empty stack.
\FOR{$i=1,\ldots,N$}
\STATE Add rank $i$ as a singleton block.
\WHILE{The last two blocks $B,C$ exist and $c(B)\ge c(C)$}
\STATE Merge the two blocks and update the mass and sum of exponentials of the merged block.
\ENDWHILE
\ENDFOR
\STATE Compute $M_B\,\sm(t_B)$ in each block and apply the inverse permutation.
\ENDIF
\ENDFOR
\STATE \revtext{Retain the forward blocks for backpropagation, including merges at equal ratios.}
\STATE Denote the two results by $w,w_E$ and backpropagate $\mathcal L=\mathrm{CE}(W\sum_i w_i h_i+b,y)-\lambda_E H(w_E)$.
\end{algorithmic}
\end{algorithm}

\begingroup\revmark
\subsection{\revmark Gradient Interaction at Fixed Parameters}\label{app:gradients}
At epoch 50, the entropy and classification gradients would have conflicted in the adapter on 53.13\% of training slides on PANDA, 21.88\% on CAM17, and 57.81\% on BRACS if both losses had updated the adapter. SOE blocks the direct entropy gradient to the adapter while preserving the scorer's entropy gradient at fixed parameters. We computed the counterfactual adapter gradient of $-\lambda_E H(w)$ at the same parameters and counted a conflict when its inner product with the classification gradient was negative. We used the same 64 training slides at seven checkpoints from one run per dataset (PANDA Fold~1 and seed~42 for CAM17 and BRACS). These local gradient measurements cannot establish the cause of the classification differences in \tabref{tab:compactAblation}.
\endgroup

\section{Exact Robustness of Coalition-Constrained Attention}\label{app:B}
Sparse score perturbations affect the attention weights of both perturbed and unperturbed coordinates.
In particular, when score increases and decreases occur together, an exact global TV upper bound requires knowing the direction of redistribution among unchanged coordinates.
To this end, we first analyze how extreme score changes affect residual projections.

\subsection{Residual Projection under Extreme Scores}
\begin{lemma}\label{lem:face}
For disjoint sets $U,V$, replace their scores with $T,-T$, respectively.
For $a=|U|$, $b=|V|$, and $C=[N]\setminus(U\cup V)$, as $T\to\infty$, the masses of the two sets approach $F(a),L(b)$, respectively, and the solution on the remaining set $C$ approaches $Q_{v_{a+1:N-b}}(s_C)$.
\end{lemma}
\begin{proof}
The coefficient of $T$ in the objective is $p(U)-p(V)$.
The greedy characterization of the maximizing face \citep[Proposition~4.2(c)]{bach} assigns the largest $a$ entries to $U$ and the smallest $b$ entries to $V$ at each maximizing permutation vertex.
As the remaining objective is bounded, any limit point belongs to the face maximizing this linear term.
Comparing the optimum with any point of that face shows that a limit point also maximizes the remaining objective over the face.
The convex hull of the maximizing permutations is the Cartesian product of the permutation convex hulls of the three rank intervals, and the residual objective separates.
Convergence follows from the uniqueness of each solution.
\end{proof}

\subsection{Exact Sparse Total Variation}
\begin{proof}[Proof of Theorem~\ref{thm:tv}]
Write $D(j)=F(j)-L(j)$.
The symmetry $D(N-j)=D(j)$ and the increment $D(j+1)-D(j)=v_{j+1}-v_{N-j}$ imply that the maximum is attained at $j=\lfloor N/2\rfloor$.
Since the mass difference of every subset is bounded by this maximum, the upper bound for $m\ge\lfloor N/2\rfloor$ holds.

For mixed increases and decreases, the key step is to compare the residual projections obtained by reversing the changes on the same support. For $m<\lfloor N/2\rfloor$, choose a set $A$ whose mass after perturbation minus its original mass attains the TV distance, and partition the changed coordinates into those inside $A$ (set $U$) and those outside $A$ (set $V$).
By Lemma~\ref{lem:mono} and mass conservation, increasing scores inside or decreasing scores outside cannot decrease the mass of $A$.
Let $p^+$ be the limit obtained after perturbation by sending scores in $U$ to $+\infty$ and scores in $V$ to $-\infty$, and let $p^-$ be the limit obtained before perturbation by reversing these directions. The difference $p^+(A)-p^-(A)$ gives an upper bound.
If $a=|U|\ge b=|V|$, the residual increments for the fixed coordinates satisfy $v_{a+i}\le v_{b+i}$.
On $C=[N]\setminus(U\cup V)$, the two residual projections given by Lemma~\ref{lem:face} have identical input scores.
By the monotonicity with respect to rank increments in Lemma~\ref{lem:mono}, $p_i^+\le p_i^-$ for all $i\in C$.
Since $U\subseteq A$ and $V\cap A=\varnothing$,
\[
p^+(A)-p^-(A)=F(a)-L(a)+\sum_{i\in A\cap C}(p_i^+-p_i^-)
\le F(a)-L(a)\le D_F(m).
\]
If $a<b$, applying the argument to the complement gives $p^-(A^c)-p^+(A^c)\le D(b)$.
Both bounds are at most $D(m)$.
Finally, changing only $m_\star$ coordinates from $-T$ to $+T$ yields a mass difference for that set converging to $D(m_\star)$.
For $m_\star=0$, the difference is zero.
\end{proof}

Substituting $F_C$ into Theorem~\ref{thm:tv} gives the closed form
\[
 D_{F_C}(m)=1-\frac{\binom{N-m_\star}k+\binom{m_\star}k}{\binom Nk}.
\]
The global worst-case redistribution is nondecreasing in $m$.
The global TV supremum is zero for $k=1$ and one for $N>1$, $k=N$, and $m\ge1$.

\subsection{Separation under Matched Individual Caps}
The probability that a uniformly chosen set of $k$ elements has a nonempty intersection with a fixed set of size $j$ is $F_C(j)$, and the expected size of the overlap is $jk/N$.
Thus $F_C(j)\le\min(1,jk/N)$.
For $k=1,N-1,N$, the two envelopes coincide.
If $2\le k\le N-2$, both bounds are strict for a set of size two, because the probabilities of selecting both elements and avoiding both elements are positive.
The Individual increment vector attains that bound, so the set inclusion is strict.
By Theorem~\ref{thm:tv}, global sensitivity is no larger for Coalition, and for $m=1$ the two sensitivities coincide because the two envelopes agree at both ranks $1$ and $N-1$.

\begin{proposition}[Bidirectional separation at fixed inputs]\label{prop:bidirectional}
For $F_I(j)=\min(1,jk/N)$ and $F_C(j)=1-\binom{N-j}{k}/\binom Nk$, let
\[
\rho_F=\inf_{\substack{s'\in\mathbb R^N\\\|s'-s\|_0\le m}}
\bigl(b_{yc}+\langle e,P_F(s')\rangle\bigr)
\]
be the worst-case margin.
Even when the two methods share $(N,k,m,s,e,b_{yc})$ and the individual weight cap $k/N$, satisfy $P_{F_I}(s)=P_{F_C}(s)$, and have positive clean margins, there exist inputs with $\rho_{F_C}>0>\rho_{F_I}$ and inputs with $\rho_{F_I}>0>\rho_{F_C}$.
\end{proposition}
\begin{proof}
In each example, let $A$ be the set with low evidence.
The margin is a decreasing affine function of $x=P_F(s')(A)$, so the worst-case margin can be computed exactly using the supremum of $x$.

\emph{Case where only Coalition guarantees a positive margin.}
Set $(N,k,m)=(1000,8,125)$, $s=0$, $A=\{1,\ldots,125\}$, the evidence inside and outside $A$ to $-1,4$, respectively, and the intercept to zero.
Both methods start from the uniform distribution, so the initial margin $4-5x$ is $27/8$.
We always have $x\le F(125)$, and by Lemma~\ref{lem:face}, $x$ approaches this upper bound as all scores in $A$ tend to $+\infty$.
Thus
\[
\rho_{F_C}=5\frac{\binom{875}{8}}{\binom{1000}{8}}-1
\simeq 0.711149>0,\qquad \rho_{F_I}=-1.
\]
Indeed, after changing all scores in $A$ to 50, the softmax mass of $A$ is $x=(1+7\exp(-50))^{-1}>4/5$.
Since every coordinate has mass at most $1/125$, this solution is feasible and the margin is negative.
For Coalition, $x=F_C(125)$ with uniform allocation within each group is feasible.
This follows from the concavity of $F_C$, since the sorted cumulative sums lie on two chords joining the points of its graph at ranks $0,125,1000$.
The unconstrained optimal mass is larger than this upper bound.
Thus symmetry within the two groups and concavity of the objective imply optimality at the upper bound.
The margin lower bound $27/8-5D_F(125)$ obtained from global TV in this example is approximately $0.086149$ for Coalition and $-13/8$ for Individual.

\emph{Case where only Individual guarantees a positive margin.}
Set $(N,k,m)=(7,2,2)$, $z=\exp(s)=(1,1,4,4,3,4,5)$, $A=\{1,2,3,4\}$, the evidence inside and outside $A$ to $-1,0$, respectively, and the intercept to $3/4$.
The cumulative sums of the entries of $z/22$ sorted in descending order are $(5,9,13,17,20,21,22)/22$, bounded by the Coalition cumulative upper bounds $(6,11,15,18,20,21,21)/21$.
Thus both methods start from $z/22$, and the initial margin $3/4-x$ is $13/44$.

By Theorem~\ref{thm:prefix}, increase the smallest $a$ scores inside $A$ and decrease the largest $b=2-a$ scores outside.
Applying the block ratios from Lemma~\ref{lem:mono} to the residual ranks gives the following limits of $x$ for each split.
\[
\begin{array}{c|ccc}
(a,b)&(0,2)&(1,1)&(2,0)\\ \hline
F_I &26/35&11/16&26/35\\
F_C &25/33&31/45&5/7
\end{array}
\]
For example, for $(0,2)$, the remaining $z$ in descending order is $(4,4,3,1,1)$.
For Individual, the first two coordinates each reach the cap of $2/7$ and the remaining mass is divided in the ratio $3:1:1$, giving $x=4/7+(3/7)(2/5)=26/35$.
Coalition allocates $15/21$ to the first three coordinates and $5/21$ to the next two, in proportion to $z$ within each block, giving $x=(15/21)(8/11)+5/21=25/33$.
Thus
\[
\rho_{F_I}=\frac34-\frac{26}{35}=\frac1{140}>0,\qquad
\rho_{F_C}=\frac34-\frac{25}{33}=-\frac1{132}<0.
\]
Indeed, changing $z_6,z_7$ to $1/10$ each gives Coalition the sorted blocks $(4,4,3)$, $(1,1)$, and $(1/10,1/10)$.
In the original coordinate order, the solution is
\[
\left(\frac5{42},\frac5{42},\frac{20}{77},\frac{20}{77},
\frac{15}{77},\frac1{42},\frac1{42}\right)
\]
so this finite score change attains $-1/132$.
Under the same change, the Individual margin is $5/364$.
In this example, global TV also satisfies $D_{F_C}(2)=10/21<4/7=D_{F_I}(2)$.
The global TV supremum also optimizes over the original scores, so it does not determine the ordering of worst-case margins at fixed original scores.
\end{proof}

\paragraph{Numerical validation.} For each envelope, we tested whether the TV distance between two projections exceeded the theoretical upper bound for 328,847 score-vector pairs, combining a three-level grid for $N\le5$ with random samples.
This test validates the implementation on finite inputs, and tightness of the supremum follows from the limiting construction above.

\begingroup\revmark
\begin{samepage}
\subsection{\revmark Scaling of the Hypergeometric Envelope}\label{app:scaling}
\begin{corollary}[Scaling limits of Theorem~\ref{thm:tv}]
For the hypergeometric envelope $F_C$ let $D=D_{F_C}(m)$, with $m\le\lfloor N/2\rfloor$. For fixed positive integers $K,M$, constants $a,b>0$, $0<\rho<1$, and $0<\eta\le 1/2$, the following limits hold as $N\to\infty$. Integer rounding is allowed subject to the budget restriction.
\[
\begin{array}{lll}
\toprule
\text{Constraint parameter} & \text{Budget} & \lim D\\
\midrule
k=K & m/N\to\eta & 1-(1-\eta)^K-\eta^K\\
k/\sqrt N\to a & m/\sqrt N\to b & 1-\exp(-ab)\\
k/N\to\rho & m/\sqrt N\to b & 1\\
k=K & m=M &0\\
k/N\to\rho & m=M & 1-(1-\rho)^M\\
\bottomrule
\end{array}
\]
\end{corollary}
\end{samepage}
\begin{proof}
By Theorem~\ref{thm:tv} and Eq.~\eqref{eq:cap},
\[
 1-D=\frac{\binom{N-m}{k}}{\binom Nk}+\frac{\binom{m}{k}}{\binom Nk}=:A+B.
\]
For fixed $k=K$, the falling-factorial ratios tend to $(1-\eta)^K$ and $\eta^K$ whenever $m/N\to\eta$, including $\eta=0$. In the other three regimes $B\le(m/N)^k\to0$. When $k,m$ scale as $\sqrt N$, expansion of
$\log A=\sum_{i=0}^{k-1}\log(1-m/(N-i))$
gives $-km/N+O(km(k+m)/N^2)\to-ab$. For $k/N\to\rho$ and $m/\sqrt N\to b$, $A\le\exp(-km/N)\to0$. For $m=M$ and $k/N\to\rho$, use $A=\binom{N-k}{M}/\binom{N}{M}\to(1-\rho)^M$.
\end{proof}

\paragraph{Fixed fractions.}
For $k=\lceil\rho N\rceil$ and $m=\lceil\eta N\rceil$ with $0<\eta<1/2$, eventually $1-D\le 2(1-\eta)^k$. Thus the global TV bound approaches one at fixed positive fractions. This conclusion concerns a supremum over inputs. It does not determine the certificate for a given slide.
\endgroup

\clearpage
\section{Relaxed Certificates and Exact TV Optimization}\label{app:C}
TV and the coalition envelope impose different constraints on the perturbed attention distribution.
We derive the margin lower bound of the Combined certificate, which combines both sources of information, and analyze cases where different prefix mass suprema cannot be approached simultaneously.
Based on these limitations, we derive Exact-TV, which computes the optimum of the TV relaxation.
The scope of exactness is summarized below.

\begin{center}\small\setlength{\tabcolsep}{5pt}
\begin{tabular}{@{}lll@{}}\toprule
Result & Quantity computed exactly & Scope\\\midrule
Theorem~\ref{thm:tv} & Global TV supremum & Optimizes both original and perturbed scores\\
Exact-TV (C.3) & Minimum margin over the intersection of $K_F$ and the TV ball & Relaxes sparse reachability\\
Theorem~\ref{thm:prefix} & Supremum of one subset mass at a fixed input & Simultaneous attainment not guaranteed\\
Theorem S1 & Worst-case margin infimum under uniform initial scores & Optimizes the entire margin under one perturbation\\
Eq.~\eqref{eq:sign} & Bounded Softmax decision & Determines margin sign via minimum numerator\\\bottomrule
\end{tabular}\end{center}

\subsection{Prefix-Based Margin Bounds}
Let $A_j$ denote the set of the first $j$ patches in ascending evidence order and $g_j=e_{(j+1)}-e_{(j)}$.
Let the reference attention be $w$ and $W_j=w(A_j)$.
For any distribution $p$,
\[
 b+e^\top p=b+e_{(N)}-\sum_{j<N}g_j p(A_j).
\]
For $D=D_F(m)$, the constraints $p\in K_F$ and $\TV(p,w)\le D$ imply $p(A_j)\le F(j)$ and $p(A_j)\le W_j+D$, respectively.
Substituting only the TV upper bound yields $d-D(e_{(N)}-e_{(1)})$, and using only the Envelope upper bound yields $b+\sum_i v_i e_{(i)}$.
The Envelope upper bounds are attained simultaneously for all $j$ by assigning the entries of $v$ in descending order to patches in ascending evidence order \citep{bach}.
Since $g_j\ge0$, Combined uses the smaller of the two prefix upper bounds, $B_j$, yielding a margin lower bound at least as large as either individual lower bound.
\[
 \underline d_{\rm combined}\ge
 \max\{\underline d_{\rm TV},\underline d_{\rm env}\}.
\]
Combined integrates the exact greedy Envelope solution \citep{bach} with cumulative constraints \citep{pbox} and can be computed via cumulative sums after sorting.

\subsection{Limits of Simultaneous Attainment}
Choose $N=5,k=2,D=0.4$, $e=(0,1,2,3,4)$, $w=(0.10,0.01,0.39,0.30,0.20)$, and $b=0$.
Attaining all prefix mass upper bounds $B=(0.4,0.51,0.9,1,1)$ simultaneously would require $p_1+p_3=0.79$, whereas $F(2)=0.7$.
Combined yields $1.19$, while the minimum of the relaxed problem is $1.28$.
The primal and dual witnesses in the next subsection establish this minimum.

\subsection{Strong Duality and Nested Minimizers}
Transforming the TV relaxation into dual form allows us to exploit the nesting of optimal sets.
This property enables efficient rank-based optimization in place of enumerating every subset.
Define the relaxation excluding the class-pair intercept as $M(D)=\min_{p\in\KF,\,\TV(p,w)\le D}e^\top p$.
TV equals $\sum_i[p_i-w_i]_+$.
The linear program obtained by introducing auxiliary variables for the positive parts satisfies strong duality even at $D=0$, since $w$ is feasible and the objective is bounded.
Applying $\lambda[x]_+=\max_{0\le z\le\lambda}zx$ for fixed $\lambda$ and bilinear minimax over two compact convex sets gives
\[
 M(D)=\max_{\lambda\ge0}\{H_*(\lambda)-\lambda D\},\qquad
 H_*(\lambda)=\max_{0\le z\le\lambda\mathbf1}
 \left\{\min_{p\in\KF}(e+z)^\top p-z^\top w\right\}.
\]
Here $\lambda$ is the dual variable for TV.
The function $h(S)=F(|S|)-w(S)$ is submodular and vanishes at $\varnothing$ and $[N]$ \citep{bach}.
Using the lower-level sets $S_t=\{i:u_i\le t\}$ of $u=e+z$, summation by parts gives $\min_p u^\top(p-w)=-\int h(S_t)\,dt$.
Thus
\[
 H_*(\lambda)=e^\top w-
 \int_{\mathbb R}\min_{\{i:e_i+\lambda\le t\}\subseteq S\subseteq\{i:e_i\le t\}} h(S)\,dt .
\]
Indeed, the minimizers at each $t$ are closed under union and intersection.
For $t<t'$, choosing the inclusion-minimal minimizers $X,Y$ at $t,t'$, respectively, ensures that $X\cap Y$ is feasible at $t$ and $X\cup Y$ is feasible at $t'$.
By submodularity and optimality, both are minimizers, so $X=X\cap Y$.
Thus, setting $u_i$ to the first threshold at which coordinate $i$ enters the nested sets realizes the minimizers simultaneously on all intervals.

\paragraph{Computation and Numerical Validation.}
In the set optimization, the possible inclusion of each coordinate changes at $t=e_i$ or $t=e_i+\lambda$.
We define these two values as breakpoints.
At fixed $t$, elements satisfying $e_i+\lambda\le t$ must be included and elements satisfying $e_i>t$ must be excluded.
When adding $j$ of the remaining elements, $F(|S|)$ depends on the set size, so minimizing $h(S)$ amounts to choosing the elements with largest $w_i$ first.
Compare objective values for all possible $j$ and select the smallest $j$ attaining the minimum to obtain the inclusion-minimal optimal set.
Using nesting, we separate selected and unselected elements at the central breakpoint and recursively narrow their respective entry intervals.
Recursing while preserving the ordering of $w$ gives at most $N$ total elements per depth.
As the lower envelope of affine functions, $H_*$ is concave and linear on intervals where breakpoint order is preserved.
For $\lambda\ge\max e-\min e$, $p=w$ is optimal.
Within $[0,\max e-\min e]$, we evaluate the objective at intersections of the two supporting lines to narrow the interval containing a maximizer.
For $T$ evaluations, time is $O(TN\log N)$ and additional space is $O(N)$.
For certification, we use the largest dual lower bound obtained during the search.
On 800 small problems, the maximum absolute difference from an LP using all subset constraints was below $10^{-14}$.

\begin{algorithm}[ht]
\caption{Dual lower and upper bounds of Exact-TV}
\begin{algorithmic}[1]
\REQUIRE $e,w,F,D,b$, tolerance $\delta$, computational budget
\STATE $R\gets\max e-\min e$, $Q(\lambda)\gets H_*(\lambda)-\lambda D$
\STATE Evaluate $Q$ at the endpoints $0,R$ and compute the right derivative at $0$.
\STATE Set the slope at the right endpoint to $-D$.
\STATE Set the lower bound to the maximum of the two endpoint values and the upper bound to $e^\top w$.
\IF{The left slope is nonpositive}
\STATE \textbf{return} $Q(0)$ for both bounds.
\ENDIF
\WHILE{The gap exceeds $\delta$ and computational budget remains}
\STATE Reduce the upper bound to the common height at the intersection $x$ of the two supporting lines.
\STATE Compute nested minimizing sets in ascending order of the breakpoints $e_i$ and $e_i+x$, and evaluate $Q(x)$ and its right derivative.
\STATE Update the lower bound to $\max\{\text{lower bound},Q(x)\}$.
\STATE Replace the left supporting line if the slope is positive, and the right supporting line otherwise.
\ENDWHILE
\STATE \textbf{return} both bounds on the relaxed objective.
\end{algorithmic}
\end{algorithm}
The certified margin is computed by adding intercept $b$ to the lower bound.

The optimal set is constant between consecutive breakpoints.
When $e_i$ coincides with $e_j+\lambda$, prioritizing $e_i$ gives the breakpoint order for increasing $\lambda$.
Thus differentiation of the integration interval lengths gives the right derivative.
For $\lambda\ge R$, we have $e^\top(w-p)\le R\,\TV(p,w)$, so $H_*(\lambda)=e^\top w$.
This establishes the sufficiency of the search interval and the validity of the right supporting line.
The implementation uses $\delta=10^{-11}$ and at most 90 iterations. When only the decision is required, the search terminates once the objective bounds shifted by the intercept place the entire interval on one side of the decision threshold.
In the above counterexample, $p=(0.40,0.11,0.30,0.19,0)$ has sorted cumulative sums $(0.40,0.70,0.89,1,1)$ and TV $0.4$.
Its objective value $1.28$ equals the dual value $2.30-0.22-0.80$ at $\lambda=2$, $z=(2,2,0,0,0)$.

The mass upper bounds of Combined are valid for both the TV relaxation and the sparse reachability problem.
Thus
\[
\underline d_{\rm Combined}\le\min\{b+M(D),\underline d_{\rm SP}\}
\le\max\{b+M(D),\underline d_{\rm SP}\}\le\inf_{s'\in\mathcal U_m(s)}d_{yc}(P_F(s')).
\]
\revtext{\tabref{tab:cert} reports the two certificates separately. The higher empirical CRA of Sparse Prefix does not establish pointwise dominance over Exact-TV. Appendices~\ref{app:sp-compare} and~\ref{app:sp-chain} use the dual formulation above to study this comparison.}

\begin{samepage}
\subsection{Exactness of Combined for Individual Constraints}

Setting $u=k/N$, $B_0=0$, and $B_j=\min(ju,1,W_j+D)$ gives $B_j-B_{j-1}\in[0,u]$.
The residual $B_j-W_j$ is nondecreasing for $ju\le1$ and nonincreasing for $ju\ge1$.
The residual is unimodal regardless of the sign of the single difference crossing the boundary, so the TV distance between the distribution with masses $B_j-B_{j-1}$ and $w$ equals $\max_j(B_j-W_j)\le D$.
Thus every prefix upper bound is attained simultaneously.
\par\end{samepage}

The exactness here is limited to the TV relaxation. \revtext{For Individual, this gives $L_{\rm ETV}=L_{\rm Combined}\le L_{\rm SP}$ for all scores.}
The relaxation imposes no requirement that this distribution be realizable through sparse score changes.

\section{Sparse Reachability and Exact Margin Optimization}\label{app:D}
Exact-TV minimizes the margin over feasible attention weights within a TV ball. Sparse Prefix can tighten the margin lower bound by using the subset masses reachable under sparse score perturbations.
\revtext{Theorem~\ref{thm:prefix} gives the exact mass bound for each subset. We characterize when these bounds yield the exact worst-case margin, bound the approximation error, and compare Sparse Prefix with Exact-TV.}

\subsection{Exchange Argument for Sparse Prefix Optimization}
Let $j$ be the size of $A$.
For $\max(0,m+j-N)\le a\le\min(j,m)$, let $U_a$ be the $a$ coordinates with the smallest original scores inside $A$, and $V_a$ the $m-a$ coordinates with the largest scores outside.
Denote the remaining coordinates by $C_a$.
The notation $q_j(a)$ below refers to $A=A_j$, and the same argument holds for any $A$.
\begin{equation}\label{eq:suppsplit}
q_j(a)=F(a)+Q_{v_{a+1:N-m+a}}(s_{C_a})(A\cap C_a),\qquad U_m(A;s)=\max_a q_j(a).
\end{equation}
\begin{proof}[Proof of Theorem~\ref{thm:prefix}]
For each split, symmetry and score monotonicity determine the optimal support. We can select $m$ coordinates because any unused coordinate can retain its clean score.
The supremum is obtained in the limit as selected scores inside $A$ tend to $+\infty$ and selected scores outside $A$ tend to $-\infty$, leaving only the residual problem of Lemma~\ref{lem:face}.
If a larger score inside $A$ was selected for perturbation and a smaller score was retained in the residual problem, exchange their roles.
Matching coordinate labels in the residual problem shows that only one score inside increases, so the mass inside cannot decrease.
Outside the set, perform the opposite exchange so that the largest scores are removed.
Repeating this process gives the selection in Eq.~\eqref{eq:suppsplit}.
Exchanges of tied scores leave the result unchanged.
\end{proof}

\subsection{Adaptive Bounds for Prefix Optimization}\label{app:adaptive-prefix}
If $j\le m$, all scores inside can be increased, and if $N-j\le m$, all scores outside can be decreased, so $U_m(A_j;s)=F(j)$ in both cases.
We use the following bound for the remaining cases.
For every feasible integer split $a'\in[a,h]$,
\[
 q_j(a')\le q_j(a)+F(h)-F(a).
\]
First, retain the decreased exterior coordinates and expand the set of increased interior coordinates to $a'$.
The limiting mass of the original $a$ coordinates is $F(a)$, and that of the expanded set is $F(a')$.
The mass of the remaining interior coordinates cannot increase.
Restoring the original scores of enough exterior coordinates to leave $m-a'$ decreased scores cannot further increase the mass inside $A_j$.
The budget is relaxed only in the intermediate step of this comparison.

The largest evaluated split value provides a lower bound on the reachable mass supremum $U_m$, and the maximum of the interval-wise bounds provides an upper bound.
Since $A_j\subset A_{j+1}$, bounds at unevaluated ranks follow from the lower bound at the nearest evaluated rank to the left and the upper bound at the nearest evaluated rank to the right.
Taking the smaller of the upper bound and the Combined mass upper bound and substituting it into the summation-by-parts formula gives a margin lower bound.
Conversely, using the mass lower bound gives an upper bound on the certificate itself.
If the two bounds straddle the decision threshold, refine the grid and perform exhaustive computation if needed.
At the computational limit, certification relies on the verified margin lower bound.
By reusing the sorted order, the time for $n_p$ ranks and at most $n_a$ splits per rank is $O(N\log N+N n_p n_a)$, exhaustive computation takes $O(N\log N+N^2(m+1))$, and working space is $O(N)$.

\paragraph{Reference Certification Procedure.}
Algorithm~\ref{alg:sp} evaluates all splits using the candidates $q_j(a)$ from Eq.~\eqref{eq:suppsplit}.

\revtext{Adaptive evaluation can stop as soon as the bounds settle the decision. Upper bounds on the prefix suprema still yield a valid certificate, though the margin bound may be lower than the one in Theorem~\ref{thm:sp-gap} (Appendix~\ref{app:sp-gap}).}

\begin{algorithm}[htbp]
\caption{Class-pair margin lower bound of Sparse Prefix}
\label{alg:sp}
\begin{algorithmic}[1]
\REQUIRE $s,e,b_{yc},m,F$ and positive integer $N$
\STATE Sort evidence in ascending order to construct $A_j,g_j$.
\STATE $w\gets P_F(s)$, $d_0\gets b_{yc}+e_{(N)}$
\FOR{$j=1,\ldots,N-1$}
\STATE $B_j\gets\min\{F(j),w(A_j)+D_F(m)\}$
\STATE $l\gets\max(0,m+j-N)$, $u\gets\min(j,m)$
\STATE $B_j\gets\min\{B_j,\max_{l\le a\le u} q_j(a)\}$
\STATE $d_0\gets d_0-g_j B_j$
\ENDFOR
\STATE \textbf{return} $d_0$
\end{algorithmic}
\end{algorithm}

\paragraph{Adaptive Certification and Timing.}
If $\ell_j\le U_m(A_j;s)\le u_j$,
\[
 b+e_{(N)}-\sum_{j<N}g_j u_j\le\underline d_{\rm SP}\le b+e_{(N)}-\sum_{j<N}g_j\ell_j .
\]
If the right-hand side is nonpositive, this certificate cannot guarantee a positive margin.
A verified attack provides evidence that a prediction change can occur.
\paragraph{Evaluation configuration.} For each predicted class, the measurements in \tabref{tab:timingI} examine competing classes in descending order of their clean logits.
\revtext{For $m=0$, return the clean margin directly. For $m>0$,} if the Combined margin lower bound exceeds $10^{-10}$, a positive margin is certified for that class pair and further search is skipped.
Otherwise, the numbers of prefix grid points and split intervals are increased in the order $(16,4),(64,12),(256,32),(1024,64)$, capped at $N,m$, respectively.
The initial grid $(J,A)$ includes ranks where $\lfloor jJ/N\rfloor$ changes and the last interior rank $N-m-1$, and examines splits $a=\lfloor zm/A\rfloor$ ($z=0,\ldots,A$).
If the decision threshold $10^{-9}$ remains between the bounds, all feasible splits are evaluated and the prefix grid is refined to $128,512,2048,8192,N$.
If the Sparse Prefix margin lower bound exceeds the decision threshold, certification succeeds for the class pair.
\revtext{If the upper bound on the Sparse Prefix certificate is at most $10^{-9}$, the pair cannot pass this stage's numerical threshold, so the search stops for the slide. The true margin may still be positive.}
The timing measurements required a resolved decision, using exhaustive evaluation when necessary.

\revtext{The comparison in \tabref{tab:cert} uses the full evaluation set. As an additional consistency check, we examined class pairs certified by Exact-TV but left uncertified by Combined for initially correct predictions.}
For these pairs, we evaluated Sparse Prefix on the initial grid when $N\min(N,J)\min(m,A)\le3\times10^7$. Above this limit, we evaluated every split with $J=32,128,512,2048,8192,N$.
Here $J,A$ are the two grid sizes.

\subsection{Exact Worst-Case Margin under Uniform Scores}
\noindent\textbf{Theorem S1.}
If all initial scores are equal and $0\le m<N$, then for $t=a+N-m$, $J_a=\{a+1,\ldots,t\}$,
\[
\inf_{\|s'-s\|_0\le m}\bigl[b+e^\top P_F(s')\bigr]
=b+\min_{0\le a\le m}
\left\{\sum_{i\le a}v_i e_{(i)}
+\frac{F(t)-F(a)}{N-m}\sum_{i\in J_a}e_{(i)}
+\sum_{i>t}v_i e_{(i)}\right\}.
\]
For $m=N$, the value is $b+\sum_i v_i e_{(i)}$.
\begin{proof}

The unchanged $N-m$ coordinates have identical mass.
Conversely, choose any feasible distribution $p$ with strictly positive components and common value $\tau>0$ on the fixed coordinates.
If the common initial score is $c$, then $s'_i=c+\log(p_i/\tau)$ preserves the fixed coordinates and realizes $p$ through softmax.
The KL projection is also $p$.
If some coordinates are zero, approximate by mixing infinitesimally with the uniform distribution.
Thus the equal-mass condition characterizes the closure of reachable distributions for a fixed allowed set.
Since all initial scores are equal, permutations of reachable distributions are also reachable.
By the rearrangement inequality, assign the largest masses starting with the smallest evidence.
The fixed coordinates with equal mass can then be grouped into a contiguous interval $J_a$.
Replacing the evidence on this interval by its mean leaves the objective unchanged.
The substituted evidence is still nondecreasing, so the minimum over the entire feasible set is obtained by assigning $v_i$ in order.
Averaging only the middle interval of $v$ over its internal permutations keeps the result feasible and preserves the substituted objective while satisfying the fixed-coordinate condition.
Thus the lower bound is attained in the corresponding closure.
If $m=N$, all scores can be changed independently.
\end{proof}

Storing cumulative sums of $e_{(i)}$ and $v_i e_{(i)}$ after sorting gives total time $O(N\log N+m)$.

Theorem S1 optimizes the entire margin under one perturbation using the condition of equal mass on unchanged coordinates.
Even under uniform initial scores, the lower bound obtained by separately optimizing each prefix need not coincide with this value.

\begingroup\revmark
\paragraph{Exactness of the margin bound.}
Let $\mathcal R$ be the closure of the attention distributions reachable from $s$ under the sparse budget. By Eq.~\eqref{eq:lower}, the gap between the worst-case margin infimum and the Sparse Prefix bound is
\[
 d^*-L_{\mathrm{SP}}=\min_{p\in\mathcal R}
 \sum_{j<N} g_j\bigl[U_m(A_j;s)-p(A_j)\bigr].
\]
The closure is compact, and each summand is nonnegative. Thus the bound is exact if and only if some $p\in\mathcal R$ attains every prefix supremum with $g_j>0$ simultaneously. Equivalently, one sequence of admissible perturbations approaches all these suprema. With two distinct evidence values only one gap is positive, so exactness follows from Theorem~\ref{thm:prefix}. Constant evidence gives a fixed margin.

Even with uniform scores, the prefix suprema can be incompatible. For Coalition with $N=4$, $k=2$, $m=1$, take $s=(0,0,0,0)$, $e=(0,1,2,3)$, and $b=-11/12$. The three prefix suprema are $(1/2,2/3,1)$, so $L_{\mathrm{SP}}=b+3-(1/2+2/3+1)=-1/12$. Both candidates in Theorem S1 give $d^*=b+1=1/12$.
\endgroup

\subsection{Nonuniform Scores and Numerical Validation}\label{app:sp-examples}
Set $N=3,k=2,m=1$, $s=\log(1,2,1)$, $e=(0,1,2)$, and $b_{yc}=-2/5$.
The two prefix maxima are $2/3$ and 1, so the Sparse Prefix lower bound is $-1/15$.
In fact, increasing only the first score yields the lower bound $4/9$ for $p_2+2p_3$ at $(2/3,2/9,1/9)$.
Changing only the second score gives $p_1=p_3$ and hence value 1, while sending only the third score to $-\infty$ yields the lower bound $2/3$ at the limiting distribution $(1/3,2/3,0)$.
The directions of changes to the first and third scores follow from monotonicity of $1-p_1+p_3$.
The true worst-case margin infimum is $2/45>0$.

For 206 small-bag configurations, the supremal reachable mass of one subset was compared with the maximum mass found by enumerating all interior and exterior choices with scores replaced by $\pm100$, and the maximum error was below $4.45\times10^{-16}$.
The closed-form expression for uniform initial scores agreed within absolute error $10^{-14}$ on 150 LPs enumerating perturbation locations and on 150 general envelopes.
Numerical validation was conducted separately from the proofs above to check the implementation.

\begingroup\revmark
\newtheorem{prefixprop}{Proposition}[section]
\newtheorem{prefixcor}{Corollary}[section]

\subsection{Approximation Error of Sparse Prefix}\label{app:sp-gap}
\begin{proof}[Proof of Theorem~\ref{thm:sp-gap}]
Sparse Prefix can underestimate the worst-case margin because different prefixes may require different perturbations. Throughout Appendices~\ref{app:sp-gap}--\ref{app:sp-chain}, we use unbounded score changes and fixed evidence for one class pair. For the approximation bound, relabel the coordinates so $e_1\le\cdots\le e_N$ and $A_j=[j]$. Write $U_j=U_m(A_j;s)$, $D=D_F(m)$, $R_e=e_N-e_1$, and $G=d^*-L_{\rm SP}$. As in Appendix~\ref{app:D}.3, $\mathcal R$ is the closure of the reachable distributions. If $R_e=0$, then $G=0$. Otherwise, the gap identity in Appendix~\ref{app:D}.3 and the feasibility of the clean distribution $w$ give
\[
 0\le G\le \sum_{j<N}g_j[U_j-w(A_j)]\le R_eD,
\]
where the last step uses Theorem~\ref{thm:tv}.

\paragraph{A common perturbation for each budget split.}
For $0\le a\le m$ and $t=N-m+a$, one limit in $\mathcal R$ attains the prefix bounds at both ends of the evidence ordering:
\[
 p^a=\big(v_{1:a},\,Q_{v_{a+1:t}}(s_{a+1:t}),\,v_{t+1:N}\big).
\]
Empty intervals contribute nothing. To obtain this limit, replace the first $a$ scores by $aT,(a-1)T,\ldots,T$ and the last $N-t$ scores by $-T,-2T,\ldots,-(N-t)T$. Leave the other scores fixed. As in Lemma~\ref{lem:face}, the leading linear term exposes a face of $\KF$ \citep[Proposition~4.2(c)]{bach}. Distinct multiples of $T$ fix the order within each selected group, assigning the largest and smallest increments as shown. Ties among increments leave the weights unchanged. The bounded remaining objective selects the unique residual projection, so the projections converge to $p^a$ as $T\to\infty$.

For $j\le a$ or $j\ge t$, $p^a(A_j)=F(j)=U_j$. For $a<j<t$, the first $j-a$ residual coordinates receive at least the sum of the $j-a$ smallest residual increments, $F(t)-F(t-j+a)$. Define
\[
 B_{a,j}=F(j)-F(a)-F(t)+F(t-j+a)
\]
on this interior interval and set $B_{a,j}=0$ elsewhere. Since $U_j\le F(j)$, the gap identity gives
\begin{equation}\label{eq:sp-split-gap}
 0\le G\le\min_{0\le a\le m}\sum_{j<N}g_j[U_j-p^a(A_j)]
 \le\min_{0\le a\le m}\sum_{j<N}g_j B_{a,j}.
\end{equation}
Each split gives a valid upper bound. For uniform initial scores, the residual mass is uniform, so the first inequality bounding $G$ in Eq.~\eqref{eq:sp-split-gap} is tight by Theorem~S1.

\paragraph{Evidence-dependent error.}
For $m<N$, let $h=\lfloor(N-m)/2\rfloor$ and
\[
 \Gamma_a=F(a+h)-F(a)-F(t)+F(t-h).
\]
The values $B_{a,a+\ell}$ are symmetric about $(N-m)/2$ as functions of $\ell$. Their successive differences are $v_{a+\ell+1}-v_{t-\ell}$, so the maximum is $\Gamma_a$. The interior evidence gaps sum to $e_t-e_{a+1}$. Taking $a=m$ gives
\begin{equation}\label{eq:sp-evidence-gap}
 G\le \min_{0\le a\le m}\Gamma_a(e_t-e_{a+1})
 \le (1-F(m))(e_N-e_{m+1})\le R_e(1-F(m)).
\end{equation}
In particular, $G=0$ for $m=N-1$ since $h=0$, and for $m=N$ since all prefixes attain their suprema at $v$ in evidence order.

\paragraph{A bound from nested prefixes alone.}
For $R_e>0$, let $Y_p$ take value $(e_N-e_i)/R_e$ with probability $p_i$ for $p\in\mathcal R$. Sparse Prefix integrates $\max_{p\in\mathcal R}\Pr(Y_p>t)$ over $t\in[0,1]$. This gives the mean of the least upper bound of the laws of $Y_p$ under first-order stochastic dominance \citep[Proposition~1(a)]{mao2025aggregation}.

Let $\Pr(J=j)=g_j/R_e$, $X=U_J$, and $M=\max_{j<N}U_j\Pr(J\ge j)$. The integral equals $\mathbb E X$, so $G/R_e=\mathbb E X-\sup_p\mathbb E Y_p$. By nesting, attaining $U_j$ gives at least that mass to every later prefix, hence $\sup_p\mathbb E Y_p\ge M$. Since $U_j$ is nondecreasing, $M=\sup_{0\le x\le1}x\Pr(X\ge x)$ is the optimal posted-price revenue for valuation $X$. The bound on $\mathbb E X-M$ follows from the minimax pricing result of \citet[Proposition~1]{bergemann2008pricing}. Indeed, integrating $\Pr(X\ge x)\le\min(1,M/x)$ for $x>0$ gives
\[
 G/R_e\le\mathbb E X-M\le -M\log M\le 1/\mathrm e
\]
by continuity at $M=0$. Combining the three bounds proves the theorem.
\end{proof}

\begin{prefixcor}[Exponential rate for Coalition]\label{cor:sp-rate}
For $F=F_C$ and $R_e>0$,
\[
 0\le\frac{G}{R_e}
 \le\min\left\{D,\frac{\binom{N-m}{k}}{\binom Nk}\right\}
 \le(1-m/N)^k\le\exp(-km/N).
\]
For $k=\lceil\rho N\rceil$ and $m=\lceil\eta N\rceil$ with fixed $0<\rho,\eta\le1$, this is at most $\exp(-\rho\eta N)$.
\end{prefixcor}
\begin{proof}
By Eq.~\eqref{eq:cap}, the ratio is $1-F_C(m)$. It vanishes if $N-m<k$. Otherwise each factor $1-m/(N-i)$ for $0\le i<k$ is at most $1-m/N$. The last inequality follows from $1-x\le\exp(-x)$.
\end{proof}

\paragraph{Implications for certification.}
A small approximation error can coexist with a negative worst-case margin. For $m\ge1$, the distribution $p^m$ puts mass $F(m)$ on $A_m$, so $d^*\le b+e_m+R_e(1-F(m))$. For any upper bound $B$ on $G$, $d^*>B$ guarantees a positive Sparse Prefix bound, and $L_{\rm SP}+B<0$ implies that a finite admissible perturbation makes the class-pair margin negative. With a numerical threshold $\tau$, the sufficient condition for certification is $d^*>B+\tau$.

Theorem~\ref{thm:sp-gap} concerns exact prefix suprema. If the adaptive procedure in Appendix~\ref{app:D}.2 uses $\widehat U_j\ge U_j$, the gap for the resulting lower bound increases by $\sum_{j<N}g_j(\widehat U_j-U_j)$. With lower bounds $\ell_j\le U_j$, replacing $U_j$ by $\ell_j$ in this correction gives a valid upper bound. Alternatively, one can use $\widehat U_j$ directly in the middle expression of Eq.~\eqref{eq:sp-split-gap}.

The last inequality in Eq.~\eqref{eq:sp-split-gap} can lose information at interior prefixes. For the evidence family in Theorem~\ref{thm:sp-sharp}, it becomes exact after taking the supremum over clean scores. The only possible jumps are at $m$ and $N-m$, where both prefix suprema reach their envelope values.

\begin{proof}[Proof of Theorem~\ref{thm:sp-sharp}]
For each split $x\in\{0,\ldots,m\}$, write $y=m-x$ and define
\[
 \alpha_x=F(m)-F(x)-L(2y)+L(y),\qquad
 \beta_x=F(2x)-F(x)+L(y)-L(m).
\]
We show that the supremum of $G(s,e_t)=d^*(s,e_t)-L_{\rm SP}(s,e_t)$ is
\[
 g_t=\min_{0\le x\le m}\{t\alpha_x+(1-t)\beta_x\},
\]
where the minimum is over integer splits. Denote the three groups by $Z,M,H$ in ascending evidence order. The bias cancels from the gap. Separate limiting attacks that raise all scores in $Z$ or lower all scores in $H$ give $U_m=F(m)$ and $U_{N-m}=F(N-m)$. With zero bias, $L_{\rm SP}=t[1-F(m)]+(1-t)L(m)$ independently of $s$. Substitution into Eq.~\eqref{eq:sp-split-gap} gives $B_{x,m}=\alpha_x$ and $B_{x,N-m}=\beta_x$, so $G(s,e_t)\le g_t$.

\emph{Converse.} Choose $s=T e_t$ for $T>0$. For any perturbation $\Delta$, pad its support with unchanged indices to obtain a designated set of size $m$. Let $x$ count the nonnegative changes in this set. Sort by decreasing $\Delta$, placing the $x$ designated nonnegative changes first, the $N-m$ undesignated zeros next, and the $y$ negative changes last. Break ties within the middle block by decreasing evidence. Assigning $v$ in this order gives a maximizer $q$ of $\Delta^\top q$ over $\KF$ \citep[Proposition~3.2]{bach}. For $p=P_F(s+\Delta)$, entropy optimality gives
\[
 T e_t^\top(p-q)\ge \Delta^\top(q-p)+\mathcal H(q)-\mathcal H(p)\ge-\log N,
\]
where $\mathcal H$ is Shannon entropy.

Compare the evidence in this order with the reference list $c_x=(0^x,1^x,t^{N-2m},0^y,1^y)$. At any threshold, let $R$ count all entries above it and $h$ count those in the first $x$ positions. At most $y$ of the remaining entries above the threshold can lie after the middle block. Since that block is descending, the count in the first $x+\ell$ positions, $0\le\ell\le N-m$, is at least
\[
 h+\min\{\ell,(R-y-h)_+\}.
\]
This bound is nondecreasing in $h$. The reference list places the $x$ smallest entries first and the $y$ largest last, giving the minimum $h=(R-N+x)_+$ and exactly $\min(R,y)$ entries above threshold in the last $y$ positions. Its middle block is descending, so it attains the bound. For shorter prefixes it starts with the smallest entries, and for longer prefixes the omitted suffix contains the largest entries. Thus the reference list minimizes every prefix count. Summing over evidence jumps and applying summation by parts with $v_i-v_{i+1}\ge0$ gives $e_t^\top q\ge v^\top c_x$.

The reference masses of $Z$ and $H$ are $F(x)+L(2y)-L(y)$ and $F(2x)-F(x)+L(y)$, respectively. Hence $v^\top c_x-L_{\rm SP}=t\alpha_x+(1-t)\beta_x$. Uniformly in $\Delta$, this yields
\[
 0\le g_t-G(T e_t,e_t)\le \frac{\log N}{T}.
\]
Taking $T\to\infty$ at fixed dimension proves the claim.
\end{proof}

\begin{prefixcor}[Sharpness for Coalition]\label{cor:sp-sharp}
Under Theorem~\ref{thm:sp-sharp}, let $F=F_C$, $Q_j=1-F(j)=\binom{N-j}{k}/\binom Nk$ with an infeasible numerator interpreted as zero, and set $A=\alpha_0$, $B=\beta_m$. Then
\[
 \begin{gathered}
 g_t=\min\{tA,(1-t)B\},\qquad
 \sup_{s,\,0\le t\le 1}G(s,e_t)=\frac{AB}{A+B},\\
 \frac{AB}{A+B}\le\mathcal G:=\sup_{s,e:R_e>0}\frac{G(s,e)}{R_e}\le Q_m,
 \end{gathered}
\]
where $0/0=0$. Along sequences with $m/N\le1/2-\delta$ for fixed $\delta>0$, $k\le N-m$ and $km/N\to\infty$, we have $\mathcal G/Q_m\to1$.
\end{prefixcor}
\begin{proof}
The increments $v_i=\binom{N-i}{k-1}/\binom Nk$ have nonincreasing successive ratios on their positive support, since $v_{i+1}/v_i=(N-i-k+1)/(N-i)$. The drops $v_i-v_{i+1}$ are nonincreasing by Pascal's identity, giving $\binom{N-i-1}{k-2}/\binom Nk$ for $k\ge2$ and zero for $k=1$. The reference masses give $\alpha_x,\beta_x\ge0$. If $v_m=0$, then $B=0$ and $g_t=0$ by the last split. Otherwise put $u_x=F(x)/F(m)$.

\textbf{First coefficient.} For $x<m$,
\[
 \frac{L(2y)-L(y)}{F(m)-F(x)}
 \le\frac{\sum_{j=1}^{y}v_{N-m+1-j}}{\sum_{j=1}^{y}v_{m+1-j}}
 \le\frac{L(2m)-L(m)}{F(m)}.
\]
Shifting the numerator ranks earlier cannot decrease their sum. In the second, $v_{N-m+1-j}/v_{m+1-j}$ is nondecreasing in $j$ by log-concavity at fixed shift $N-2m$. Extending the weighted average to $m$ terms gives $\alpha_x\ge(1-u_x)A$, also true at $x=m$.

\textbf{Second coefficient.} Set $b_i=v_{2i-1}+v_{2i}-v_{N-m+i}$. Then $\beta_x=\sum_{i\le x}(b_i-v_i)$. For $i<m$, write $r=v_{i+1}/v_i$. Since $2i\le N-m+i$, nonincreasing drops imply $v_{2i}-v_{2i+2}\ge v_{N-m+i}-v_{N-m+i+1}$. Hence
\[
 b_{i+1}\le v_{2i}+v_{2i+1}-v_{N-m+i}\le r b_i ,
\]
using log-concavity and $r\le1$. Thus $\beta_x/F(x)$ averages the first $x$ terms of the nonincreasing sequence $b_i/v_i-1$ with weights $v_i$. This gives $\beta_x\ge u_x B$, including $x=0$. Every split costs at least $(1-u_x)tA+u_x(1-t)B$. The two endpoints give the stated minimum. For $A+B>0$, maximize at $t=B/(A+B)$. The upper bound follows from Theorem~\ref{thm:sp-gap}.

The equality $\sup_{s,t}G(s,e_t)=AB/(A+B)$ is specific to the three-level family. At fixed $N$ it gives a lower bound on the supremum over all evidence.

\textbf{Limit.} We have $k\to\infty$, $0<Q_m\le e^{-km/N}\to0$ and $Q_{2m}\le Q_m^2$ by comparing factors, with zero on the left if $k>N-2m$. Also $L(2m)\le(2m/N)^k\to0$ and $L(m)/Q_m\le[m/(N-m)]^k\to0$. Therefore $A\to1$ and $B=Q_m-Q_{2m}-L(m)\sim Q_m$. Squeezing proves the claim. For $k>N-m$ the gap vanishes by Theorem~\ref{thm:sp-gap} and a relative statement is undefined.
\end{proof}

\paragraph{An interior split can be necessary.} Take $N=5$, $m=2$, $v=(23,12,11,7,1)/54$ and $t=5/11$. These strictly decreasing increments define an admissible envelope. The three costs in Theorem~\ref{thm:sp-sharp} are $(60,55,60)/594$. The unique minimizing split edits both ends, so concavity alone is insufficient for the endpoint reduction.

\subsection{Comparison with Exact-TV}\label{app:sp-compare}
Exact-TV minimizes the margin over feasible weights in a TV ball, while Sparse Prefix bounds reachable mass for each evidence prefix separately. For $d\ge0$ define
\[
 \mathcal T_d=\{p\in\KF:\TV(p,w)\le d\},\qquad
 L_{\rm ETV}(d)=\min_{p\in\mathcal T_d}(b+e^\top p).
\]
Exact-TV uses $d=D$. Both certificates give lower bounds on $d^*$, so the larger value is tighter. If some $x\in\mathcal T_d$ satisfies $x(A_j)\ge U_j$ for every $j$, Eq.~\eqref{eq:lower} gives $L_{\rm ETV}(d)\le b+e^\top x\le L_{\rm SP}$.

\begin{prefixprop}[Uniform scores]\label{prop:sp-uniform}
For any envelope as in Section~\ref{sec:pooling}, if all clean scores are equal, then
\[
 L_{\rm ETV}(D)\le L_{\rm SP}\le d^*
\]
for every evidence vector. For $2m\le N$, the smallest radius that ensures the first inequality for all evidence vectors is
\[
 D_0=\max_{0\le j\le m}\max\left\{F(j)-\frac jN,\ \frac jN-[1-F(N-j)]\right\}\le D.
\]
\end{prefixprop}
\begin{proof}
Write $D_{\max}=D_F(\lfloor N/2\rfloor)$. If $m\ge\lfloor N/2\rfloor$, then $D=D_{\max}$ is the diameter of $\KF$ in TV, by Theorem~\ref{thm:tv} and the envelope bounds on every subset and its complement. Thus $\mathcal T_D=\KF$ and the vertex $v$ in evidence order attains every $F(j)$. This argument holds for arbitrary scores.

To find the minimum radius for $2m\le N$, we construct a single distribution $x$ that covers all prefix suprema. Uniform scores give $w_i=1/N$. When $2m=N$, take $x=v$ in evidence order. Every prefix then attains its cap, which is also its supremum.

For $2m<N$, average over all permutations of the middle ranks of $v$ in evidence order to obtain
\[
 x=(v_1,\ldots,v_m,\underbrace{c,\ldots,c}_{N-2m},v_{N-m+1},\ldots,v_N),
 \qquad c=\frac{F(N-m)-F(m)}{N-2m}.
\]
This average belongs to $\KF$ by convexity. For $m\le j\le N-m$, all splits in Theorem~\ref{thm:prefix} are feasible and the residual scores are equal. Hence
\[
 U_j=\max_{0\le a\le m}
 \left\{F(a)+(j-a)\frac{F(N-m+a)-F(a)}{N-m}\right\}.
\]
The maximum of these affine functions is convex in $j$. Its endpoint values are $F(m)$ and $F(N-m)$ by the common perturbations in Appendix~\ref{app:sp-gap}. Thus $U_j$ lies below the chord $x(A_j)=F(m)+(j-m)c$. For $j\le m$ or $j\ge N-m$, $x(A_j)=F(j)=U_j$.

In both cases $\TV(x,w)$ is the maximum prefix excess over $j/N$. It is attained at the last rank $q$ with $x_q>1/N$ (or at zero if none). For $2m=N$ the two outer ranges cover all ranks. For $2m<N$ the middle block is constant, so $q\le m$ or $N-q\le m$. The maximum is therefore one of the terms defining $D_0$. Conversely, every term in $D_0$ is a prefix excess of $x$, so $\TV(x,w)=D_0$. Each term is bounded by $D_F(j)\le D$ since $1-F(N-j)\le j/N\le F(j)$.

No smaller radius suffices for every evidence vector. Choose a single unit gap at an outer prefix $A_j$ attaining the maximum excess $D_0=F(j)-j/N$. If $d<D_0$, then every $p\in\mathcal T_d$ satisfies $p(A_j)\le j/N+d<F(j)=U_j$, giving $L_{\rm ETV}(d)>L_{\rm SP}$.
\end{proof}

\paragraph{Strict separation of certification decisions.}
Sparse Prefix can certify a positive margin even when Exact-TV gives a negative bound. Under Coalition, take $N=6$, $k=2$, $m=1$, $s=0$, $e=(0,0,1,1,1,1)$, and $b=-1/2$. Then $v=(5,4,3,2,1,0)/15$, $D=1/3$, and $F(2)=3/5$. Theorem~\ref{thm:prefix} gives $U_2=\max\{7/15,2/5\}=7/15$. The distribution
\[
 z=(1/3,4/15,1/10,1/10,1/10,1/10)
\]
belongs to $\mathcal T_D$ and attains $F(2)$. Only $g_2$ is positive, so Sparse Prefix is exact by Appendix~\ref{app:D}.3. Thus
\[
 L_{\rm ETV}(D)=-1/10<0<1/30=L_{\rm SP}=d^*.
\]
The same separation occurs with $s=\log(1,1,1,1,1,2)$. Now $w=(1,1,1,1,1,2)/7$ and $\TV(z,w)=11/35<1/3$. Raising one score in $A_2$ leaves residual masses $(1,1,1,1,2)/9$, while suppressing the highest score outside $A_2$ leaves five equal masses. Both residual vectors satisfy their rank constraints. Thus $U_2=\max\{4/9,2/5\}=4/9$ and
\[
 L_{\rm ETV}(D)=-1/10<0<1/18=L_{\rm SP}=d^*.
\]
These examples show that Sparse Prefix can strictly improve on Exact-TV even with one score change.

\subsection{A Chain Criterion for General Scores}\label{app:sp-chain}
For fixed $F,s,m$, nested sets determine the smallest TV radius for which Sparse Prefix is at least as tight as Exact-TV for every evidence vector. For $A\subseteq[N]$, let $\delta(A)$ be the largest reachable increase in mass and $h(A)$ the slack in the clean mass constraint.
\[
 U(A)=U_m(A;s),\qquad \delta(A)=U(A)-w(A),\qquad h(A)=F(|A|)-w(A).
\]
The envelope gives $0\le\delta(A)\le h(A)$. Consider a chain
\[
 A_1\subseteq S_1\subseteq A_2\subseteq\cdots\subseteq S_{r-1}\subseteq A_r
\]
and define
\[
 C=\sum_{i=1}^r\delta(A_i)-\sum_{i=1}^{r-1}h(S_i),\qquad
 D_{\rm crit}=\max_{\text{chains}} C .
\]
We call the $A_i$ peaks and the $S_i$ separators. Each peak contributes a gain and each separator incurs a cost equal to its slack. Repeated peaks can be removed without decreasing $C$ since $\delta\le h$. Empty and full endpoint peaks have zero gain, so the maximum is finite.

\begin{prefixprop}[Necessary and sufficient condition]\label{prop:sp-chain}
For any $d\ge0$, the inequality $L_{\rm ETV}(d)\le L_{\rm SP}$ holds for every evidence vector if and only if $D_{\rm crit}\le d$. In particular, the comparison with Exact-TV uses $d=D_F(m)$.
\end{prefixprop}
\begin{proof}
For a chain, set $e=\sum_{i=1}^r\mathbf 1_{A_i^c}$. Then $e^\top p=r-\sum_i p(A_i)$ and $L_{\rm SP}-b=r-\sum_i U(A_i)$, including repeated or trivial sets. By nesting, $\sum_i\mathbf 1_{A_i}-\sum_i\mathbf 1_{S_i}$ is the indicator of a set $I$. For every $p\in\mathcal T_d$,
\[
 \sum_i p(A_i)=\sum_i p(S_i)+p(I)
 \le\sum_i F(|S_i|)+w(I)+d=\sum_i U(A_i)-C+d .
\]
Thus $L_{\rm ETV}(d)-L_{\rm SP}\ge C-d$. In particular, if $C>d$, this evidence gives a strictly larger lower bound under Exact-TV.

For sufficiency, write $A_t=\{i:e_i\le t\}$ for real $t$. Summation by parts and the dual representation in Appendix~\ref{app:C}.3 give
\begin{align*}
 e^\top w-(L_{\rm SP}-b)&=\int_{\mathbb R}\delta(A_t)\,dt,\\
 e^\top w-\min_{p\in\mathcal T_d}e^\top p
 &=\inf_{\lambda\ge0}\left\{\lambda d+
 \int_{\mathbb R}\min_{A_{t-\lambda}\subseteq S\subseteq A_t} h(S)\,dt\right\}.
\end{align*}
At $\lambda=0$, $\delta\le h$ suffices. For $\lambda>0$, write $t=u+i\lambda$ with $0\le u<\lambda$ and $i\in\mathbb Z$. For fixed $u$, each minimizing set lies between consecutive peaks $A_{u+(i-1)\lambda}$ and $A_{u+i\lambda}$. Both integrands vanish outside a bounded interval. Including empty and full endpoint peaks, the sum of the gains minus the separator costs along this progression is at most $D_{\rm crit}$. Integrating over $u$ bounds the difference of the two integrals by $\lambda D_{\rm crit}\le\lambda d$. This holds for every $\lambda$, so taking the infimum proves the claim.
\end{proof}

A single peak cannot give a reversal at $d=D_F(m)$. By Theorem~\ref{thm:tv}, $\delta(A)\le D_F(m)$ because the increase in subset mass is at most the TV distance from the clean weights.

\begin{prefixprop}[Largest possible reversal]\label{prop:sp-reversal}
Let $\operatorname{osc}(e)=\max_i e_i-\min_i e_i$. Restrict the peaks to nonempty proper subsets and let $r$ be their number. Then
\[
 \sup_{\operatorname{osc}(e)\le1}
 \{L_{\rm ETV}(d)-L_{\rm SP}\}
 =\max\left\{0,\max_{\text{chains}}\frac{C-d}{r}\right\}.
\]
For a fixed evidence order the same formula holds with peaks restricted to prefixes of that order. If there are no peaks, the right-hand side is zero.
\end{prefixprop}
\begin{proof}
Let $\gamma$ denote the right-hand side. Dividing the integer evidence in Proposition~\ref{prop:sp-chain} by $r$ gives oscillation one and a difference of at least $(C-d)/r$. Constant evidence gives zero. For the upper bound, use the same progressions in the dual argument. At each $u$, retain only the $r(u)$ nonempty proper peaks and discard the nonnegative boundary separator costs. The sum of gains minus the remaining costs is at most $d+r(u)\gamma$, also for an empty progression. Since
\[
 \int_0^\lambda r(u)\,du
 =\int_{\mathbb R}\mathbf 1\{\varnothing\ne A_t\ne[N]\}\,dt
 =\operatorname{osc}(e),
\]
the gain integral minus the separator integral and $\lambda d$ is at most $\gamma\operatorname{osc}(e)$. At $\lambda=0$ the difference is nonpositive. Taking the supremum over multipliers proves the bound. With a fixed order, all level sets are prefixes and the integer witness respects that order.
\end{proof}

\begin{prefixcor}[Uniform bound on reversals]\label{cor:sp-reversal}
For all scores,
\[
 L_{\rm ETV}(D)-L_{\rm SP}\le\tfrac12 R_e(D_{\max}-D).
\]
For Coalition this is at most $\tfrac12 R_e\exp(-km/N)$.
\end{prefixcor}
\begin{proof}
At $D_{\max}$ the vertex $v$ in evidence order is feasible and attains every prefix cap. Thus $C\le D_{\max}$ by Proposition~\ref{prop:sp-chain}. A positive reversal requires $r\ge2$ because every single peak has $\delta(A)\le D$. Apply Proposition~\ref{prop:sp-reversal} and scale by $R_e$. For $m\le\lfloor N/2\rfloor$,
\[
 D_{\max}-D=\sum_{i=m+1}^{\lfloor N/2\rfloor}(v_i-v_{N-i+1})\le1-F(m).
\]
For larger budgets $D=D_{\max}$, so Exact-TV cannot exceed Sparse Prefix. The exponential bound follows from Corollary~\ref{cor:sp-rate}. A positive upper bound alone does not establish that a reversal occurs.
\end{proof}

\paragraph{Checking a fixed evidence order.}
For a fixed evidence order, the minimum TV radius ensuring dominance can be computed using only prefix peaks. The separators may be any intermediate sets. With $A_0=\varnothing$ and $P_0=0$, the best score ending at $A_j$ satisfies
\[
 P_j=\delta(A_j)+\max_{0\le i<j}
 \left\{P_i-\min_{A_i\subseteq S\subseteq A_j}h(S)\right\}.
\]
The term $i=0$ allows a single peak. For each separator size, the minimum slack is attained by adding the largest clean weights in $A_j\setminus A_i$ first. The radius for this order is $\max_j P_j$.

\endgroup

\begingroup\revmark
\subsection{\revmark Exact Margins near the Decision Boundary}\label{app:boundary}
\paragraph{Uniform initial scores.}
Sparse Prefix agreed with the exact robustness decision in 99.67\% of the 32,256 synthetic cases with uniform initial scores. It missed 105 of the 25,860 robust cases identified by Theorem~S1 (0.41\%) and issued no false certificates. The mean, median, and 95th percentile of the unnormalized margin gap were 0.01436, 0.00528, and 0.06166, respectively.

\paragraph{Synthetic data generation.}
We used NumPy's \texttt{default\_rng} with seed 562027 and set all initial scores to zero. For each bag size and evidence setting in \tabref{tab:gap-design}, we drew 128 bags and reused each bag across all $(k,m)$ pairs. We divided the evidence by its within-bag population standard deviation without centering, then set $b_{yc}=0.5-\bar e$ so the clean margin was 0.5. We used the Coalition envelope and unbounded score changes. A margin or lower bound had to exceed $10^{-9}$ to count as robust or certified, respectively.

\begin{table}[H]\centering\small
\revmark
\caption{\revmark Synthetic configurations for the uniform-score margin experiment. We removed duplicate budgets after rounding. Each of the 42 $(N,k,m)$ combinations was crossed with six evidence settings, giving 252 configurations and 32,256 evaluations of 3,072 distinct bags.}
\label{tab:gap-design}
\begin{tabular}{ll}
\toprule
Parameter & Settings\\
\midrule
Bag size $N$ & $50,100,500,1000$\\
Coalition size $k$ & $2,\lceil0.05N\rceil,\lceil0.12N\rceil$\\
Budget $m$ & $1,\lceil0.01N\rceil,\lceil0.05N\rceil,\lceil0.10N\rceil$\\
Gaussian & Independent $\mathcal N(0,1)$ entries\\
Bimodal & Independent draws from an equal mixture of $\mathcal N(-1,0.2^2)$ and $\mathcal N(1,0.2^2)$\\
Heavy-tailed & Independent Student-$t$ entries with three degrees of freedom\\
Sparse positive & $\lceil pN\rceil$ uniform random positions without replacement, $p\in\{0.01,0.05,0.10\}$\\
 & Independent $\mathcal U(0.5,1.5)$ values there and $\mathcal U(-0.05,0)$ elsewhere\\
\bottomrule
\end{tabular}
\end{table}

\paragraph{Results by evidence distribution.}
Sparse positive evidence accounted for half of the evaluations, and Sparse Prefix certified all of them. The largest miss rate occurred with heavy-tailed evidence, where 64 of 2,896 robust cases remained uncertified (\tabref{tab:gap-distributions}).

\begin{table}[H]\centering\small
\revmark
\caption{\revmark Sparse Prefix decisions on the original synthetic cases. The miss rate is the fraction of robust cases identified by Theorem~S1 that Sparse Prefix did not certify.}
\label{tab:gap-distributions}
\begin{tabular}{lrrrrr}
\toprule
Evidence & Evaluations & Robust & Certified & Missed & Miss rate (\%)\\
\midrule
Gaussian & 5,376 & 3,225 & 3,204 & 21 & 0.65\\
Bimodal & 5,376 & 3,611 & 3,591 & 20 & 0.55\\
Student-$t_3$ & 5,376 & 2,896 & 2,832 & 64 & 2.21\\
Sparse positive & 16,128 & 16,128 & 16,128 & 0 & 0.00\\
\bottomrule
\end{tabular}
\end{table}

\paragraph{Controlled distance to the boundary.}
We vary the intercept to isolate the effect of proximity to the decision boundary on certification recall. For a fixed binary class pair with $R_e=\max_i e_i-\min_i e_i>0$, changing only the intercept translates the exact worst-case margin $d^*$ and the Sparse Prefix bound $L_{\mathrm{SP}}$ equally. We shift the intercept by $tR_e-d^*$ to target a normalized worst-case margin $t$. With $G=(d^*-L_{\mathrm{SP}})/R_e$, the shifted bound equals $R_e(t-G)$. For $t>0$, the strict positivity test requires $G<t$. With the numerical threshold $10^{-9}$, certification recall is the fraction of eligible cases with $G<t-10^{-9}/R_e$.

Certification recall rose from 54.93\% at $t=0.001$ to 100\% at every tested target $t\ge 0.05$ (\figref{fig:boundary}). It reached 82.98\% at $t=0.005$, 94.30\% at $t=0.01$, and 99.99\% at $t=0.025$ (32,253 cases).

Of 354,816 bias settings derived from the same 32,256 cases, 54,452 changed the clean prediction and were excluded. Each positive target retained all 32,256 cases. The negative targets retained 74,572 cases in total, with no false certificates. No evidence range was zero, and no shifted margin or Sparse Prefix bound fell within $10^{-9}$ of zero.
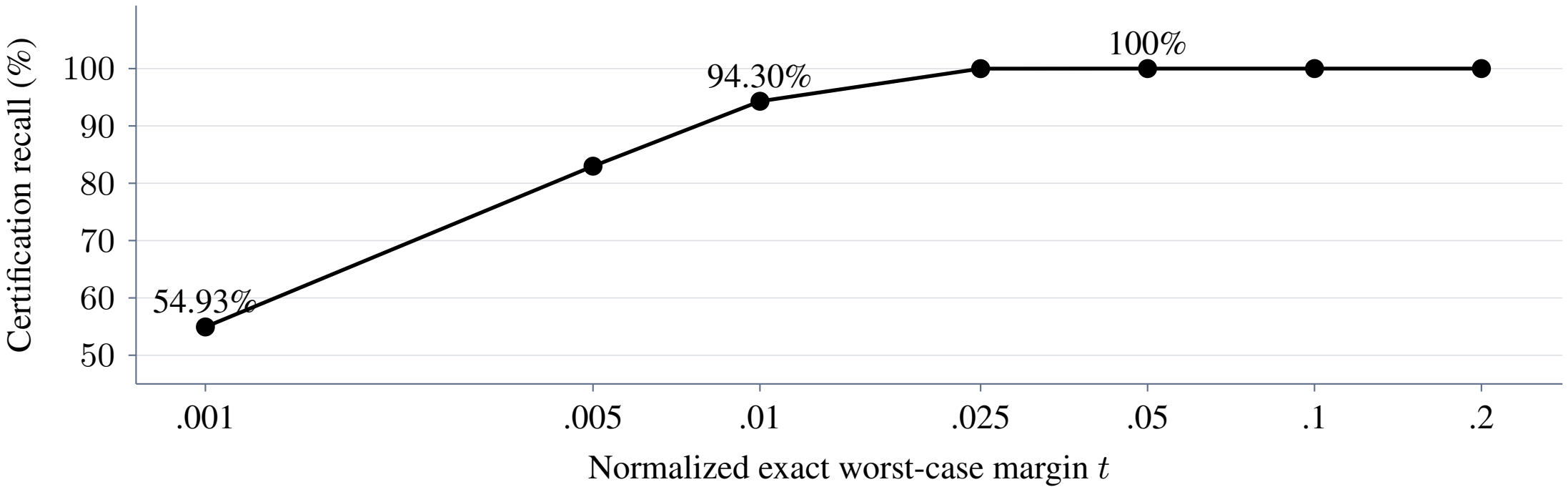
\begin{figure}[!htbp]\centering
\ifshowchanges\colorlet{recallcurve}{red}\else\colorlet{recallcurve}{black}\fi
\begin{tikzpicture}[text=recallcurve]
\begin{axis}[paper,width=.77\linewidth,height=3.5cm,xmode=log,log basis x=10,
    xmin=.00075,xmax=.28,ymin=45,ymax=111,ytick={50,60,70,80,90,100},
    xtick={.001,.005,.01,.025,.05,.1,.2},xticklabels={.001,.005,.01,.025,.05,.1,.2},
    minor x tick num=0,xlabel={Normalized exact worst-case margin $t$},
    ylabel={Certification recall (\%)},label style={text=recallcurve},tick label style={text=recallcurve}]
\addplot[recallcurve,mark=*,mark size=2pt]
coordinates {(.001,54.9324) (.005,82.9768) (.01,94.3018) (.025,99.9907) (.05,100) (.1,100) (.2,100)};
\node[above,font=\footnotesize] at (axis cs:.001,54.9324) {54.93\%};
\node[above,font=\footnotesize] at (axis cs:.01,94.3018) {94.30\%};
\node[above,font=\footnotesize] at (axis cs:.05,100) {100\%};
\end{axis}
\end{tikzpicture}
\caption{\revmark Sparse Prefix recall among robust cases at each tested positive target. Each point uses the same 32,256 evaluations from \tabref{tab:gap-design}. Lines connect the tested targets.}
\label{fig:boundary}
\end{figure}
\endgroup

\begingroup\revmark
\subsection{\revmark Nonuniform Scores from Test Slides}\label{app:subbags}
\paragraph{Prediction invariance on sub-bags.}
Each sub-bag serves as a separate input, with its own clean prediction as the reference for certification. The original moderate coefficients would give uniform pooling ($k=1$) on 90.71\% of test sub-bags, so we used $k=N/8$ for this comparison. We sampled 60 sub-bags from each of 287 test slides (100 PANDA, 100 CAM17, 87 BRACS), yielding 17,220 sub-bags. We weighted the three datasets equally and excluded the 13 additional BRACS validation slides.

In each PANDA fold we sampled 20 slides with at least 64 patches. Each CAM17 and BRACS slide was assigned to one of five SOE checkpoints by random permutation and round-robin allocation. For each $N\in\{16,32,64\}$ we drew ten uniform sub-bags without replacement and ten that included the highest-scoring patch with the remaining patches drawn uniformly. The slide sampling seed was 292720 and patch sampling seeds started at 302720. The unbounded score budget $m=\lceil0.05N\rceil$ gave $m=1,2,4$ respectively, or 6.25\% of each sub-bag.

For each competitor we searched for a finite perturbation, testing score extremes 50 units beyond the clean minimum and maximum. We enumerated supports and signs for $N=16$. For larger bags we used evidence, weighted centered evidence, and score rankings, followed by single-coordinate exchanges. We refined the chosen support with up to two coordinate sweeps. We checked each candidate witness against the budget and recomputed its minimum margin over competitors. The smallest of these margins gives $U$.

\paragraph{Decision status and margin uncertainty.}
We use the same attacks for all four certificates to isolate differences in their margin lower bounds. For a common margin objective with infimum $d^*$, certified lower bound $L$ and feasible attack value $U$,
\[
 0\le d^*-L\le U-L .
\]
The interval width bounds the certification gap from above. It can also reflect limitations of the attack search.
For each method, $L$ is the minimum of its class-pair lower bounds. We divide $U-L$ by the evidence range of the competitor attaining that minimum, using the first index for ties. This denominator can differ across methods. A zero range would exclude that width from the mean, but none occurred. We counted a certificate for $L>10^{-9}$ and a verified reversal for $U<-10^{-9}$.

\begin{table}[!htbp]\centering
\revmark
\caption{\revmark Certification of sub-bag predictions under nonuniform scores. Percentages and mean normalized widths give equal weight to each dataset.}\label{tab:subbags}
\begin{tabular}{lrrr}
\toprule
Method & Certified (\%) & Unresolved (\%) & Mean normalized width\\
\midrule
TV & 27.13 & 29.93 & 0.14887\\
Combined & 41.05 & 16.01 & 0.06370\\
Exact-TV & 41.24 & 15.82 & 0.06303\\
Sparse Prefix & 52.06 & 5.00 & 0.01885\\
\bottomrule
\end{tabular}
\end{table}
Sparse Prefix increased the certified fraction by 10.82~pp over Exact-TV (95\% CI $[9.58,11.95]$~pp, Holm-adjusted $p=0.0012$). The same attacks overturned 42.94\% of clean predictions on average for both certificates. The gain in certification therefore reduced the unresolved fraction by 10.82~pp. Resampling original slides alone, while retaining PANDA folds and all 60 sub-bags per slide, gave the same gain with a 95\% CI of $[9.80,11.83]$~pp.

The mean normalized width fell by 70.1\% with Sparse Prefix. Using the largest evidence range across competitors as a common denominator for each sub-bag gave a 70.4\% reduction.
\endgroup

\section{Certification under Bounded Score Perturbations}\label{app:E}
Bounded score perturbations constrain both the number of changes and the range of each modified score. We derive an exact robustness decision for Softmax and tighten the margin lower bound for CAP under these constraints (\figref{fig:ranges}).
Here $e_i$ denotes the evidence of patch $i$ for a class pair, excluding the intercept, and $z_i=b+e_i$.

\subsection{Bounded Threat Models}
The number of changed coordinates is at most $m$, and each coordinate may retain its original value.
The architecture-bounded range for the gated scorer in Appendix~\ref{app:A} is $[L,U]=[b_{\rm out}-\|u\|_1,b_{\rm out}+\|u\|_1]$, since each product in the scorer has absolute value at most one.
This range may include scores that no actual patch can produce.
The training-quantile condition sets $L',U'$ to the 0.1st and 99.9th percentiles of the clean training scores, weighting each training slide equally, and permits $\{s_i\}\cup[L',U']$.
Unchanged outliers are thus retained.
Under the additive condition, the allowed scores at coordinate $i$ lie in $[L,U]\cap[s_i-\epsilon,s_i+\epsilon]$.
For $B$ training slides, we use $\sigma_{\rm within}^2=B^{-1}\sum_{j=1}^B\operatorname{Var}_{i}(s_{ji})$, where each variance is computed over all patches of the corresponding slide.
Under every condition, denote the minimum and maximum allowed values by $l_i,h_i$.
Under the training-quantile condition, both endpoints are attainable, but some intervening values may be inadmissible.

\subsection{Exact Robust Decision for Softmax}
Let $x_i=\exp(s_i)$, $x_i^-=\exp(l_i)$, and $x_i^+=\exp(h_i)$.
Since the denominator is positive, determining the margin sign requires minimizing only the numerator.
The maximum decrease attainable at one coordinate is
\begin{equation}
 a_i=\begin{cases}
 z_i(x_i-x_i^-),& z_i\ge0,\\
 -z_i(x_i^+-x_i),& z_i<0.
 \end{cases}
 \qquad Q_m(z)=\sum_i z_i x_i-\sum_{j=1}^{m}a_{[j]},
\label{eq:sign}
\end{equation}
Here brackets indicate descending order.
Since each decrease is nonnegative and independently attainable, the sum of the largest $m$ decreases is optimal.
This connects to the standard selection principle for budgeted linear objectives \citep{bertsimas}.
It is also related to Softmax optimization and relaxation over independent boxes \citep{wei,vertexsoftmax}.
If $Q_m>0$, the margin of the corresponding class pair is strictly positive under every allowed perturbation.
If $Q_m<0$, a negative margin can be realized by replacing the selected coordinates with endpoints of their allowed ranges.
At $Q_m=0$, the tie-breaking priority must be applied.
If ties are broken in favor of the smaller class index, strict positivity is required against competitors whose indices are smaller than the correct class index, and a nonnegative margin is sufficient against the others.
Checking every competing class separately is sufficient to verify robustness against every allowed perturbation.
The sorting cost is $O(N\log N)$ per class pair.
The numerical value of the worst-case numerator itself is not interpreted as the worst-case margin.

\paragraph{Softmax Subset Mass.}
To the original sum inside $A$, add the largest $a$ values of $x_i^+-x_i$, and from the original sum outside $A$, subtract the largest $m-a$ values of $x_i-x_i^-$.
Larger interior sums and smaller exterior sums yield larger normalized interior mass.
Thus the maximum over all feasible splits is the exact maximum Softmax mass of $A$, denoted by $V_m(A)$.

\subsection{Bounded Prefix Certification}
Let $w=P_F(s)$ and $P=w(A)$.
If all allowed changes lie in $[-\alpha,\beta]$, the vector $t$ obtained by increasing scores inside $A$ by $\beta$ and decreasing scores outside by $\alpha$ gives an upper bound on subset mass (Lemma~\ref{lem:mono}).
Here we relax sparsity and the individual ranges.
With $q=P_F(t)$ and $Q=q(A)$, substituting the two optima into each other's first-order conditions and summing gives
\[
 (Q-P)\bigl(\operatorname{logit}Q-\operatorname{logit}P\bigr)
 \le \KL(q\Vert w)+\KL(w\Vert q)
 \le (q-w)^\top(t-s)=(\alpha+\beta)(Q-P).
\]
The first inequality follows by applying the log-sum inequality on the set and its complement separately.
For finite scores and nontrivial $A$, we have $0<P\le Q<1$.
Dividing when $Q>P$ and comparing directly when $Q=P$ yields $Q\le Pe^{\alpha+\beta}/(1-P+Pe^{\alpha+\beta})$.
The masses of the empty set and the full set are zero and one, respectively.
Under the additive condition, use $\alpha=\beta=\epsilon$.
Taking the minimum of this upper bound and each Sparse Prefix upper bound remains valid, and the clean margin is recovered at $\epsilon=0$.

For a common replacement interval $[l,h]$, set the lowest $a$ scores inside to $\max(s_i,h)$ and the $m-a$ largest scores outside to $\min(s_i,l)$.
If $s_i\le s_j$ inside the subset and only $j$ is increased, the sorted pair of modified values is $(s_i,\max(s_j,h))$.
Increasing $i$ instead leaves the maximum of the pair unchanged and does not decrease the minimum.
By permutation invariance within the subset and monotonicity, the new mass cannot decrease.
Outside the subset, the direction of the inequalities is reversed.
Since retaining original values is allowed, specifying $m$ coordinates may result in fewer actual changes.
The maximum over recomputed finite projections across all splits is the exact upper bound for the subset.

\begingroup\revmark
\paragraph{Counterexamples for Additive Intervals.}
The full clean score ranking alone cannot identify which coordinate to change to maximize subset mass. Consider Coalition with $N=4$, $k=2$, $A=\{1,2\}$, $m=1$, and $\epsilon=\log 2$. The score range $[0,\log 36]$ allows all endpoint changes below without clipping. Both inputs have $s_2>s_1>s_3>s_4$ and feasible clean Softmax weights. By Lemma~\ref{lem:mono}, it suffices to double one $z_i=\exp(s_i)$ inside $A$ or halve one outside it. The resulting masses on $A$ are
\[
\begin{array}{c|c|cccc}
z & \text{Clean} & 2z_1 & 2z_2 & z_3/2 & z_4/2\\ \hline
(8,10,6,5) & 18/29 & 26/37 & \mathbf{27/38} & 9/13 & 36/53\\
(8,18,6,5) & 26/37 & \mathbf{34/45} & 27/38 & 3/4 & 49/66
\end{array}
\]
Doubling $z_2$ caps its weight at $1/2$ in both cases and distributes the remaining mass in the ratio $8:6:5$. Despite the identical rankings, the unique optimal coordinate changes from 2 to 1.
\endgroup

\subsection{Hull and Tangent Certificates}
\paragraph{Sorted Softmax Mass.}
For any allowed $s'$, set $a=\sm(s')$ and $q=P_F(s')$.
If $S_t$ denotes the first $t$ coordinates in descending original score order, $X(t)=V_m(S_t)$ upper-bounds attainable Softmax mass over all sets of size $t$.
To see this, exchange a low original score inside with a high original score outside while assigning the operation at each position (retain, increase, decrease) to the new coordinate at that position.
Since the result of each operation is a nondecreasing function of the original score, the interior sum of exponentials does not decrease and the exterior sum does not increase.
The number of operations is preserved, so repeating this reaches $S_t$.
This argument also holds for the additive condition clipped to the architecture-bounded range.
For the combination of $2\sigma$ and 5\%, clipping to the architecture-bounded range was relaxed when computing $X$, yielding a larger valid upper bound.

\paragraph{Common Convex Minorant.}
Let $H$ be the greatest convex minorant of the points $(0,0)$ and $(X(t),F(t))$, $1\le t\le N$.
When horizontal coordinates coincide, retain the smaller vertical coordinate.
Since $H$ is above the zero function and $H(0)=0$, it is nondecreasing.
Let $A_t,Q_t$ denote the cumulative sums of $a,q$, respectively, in descending order of $a$. PAV from Appendix~\ref{app:A} implies that $q_i/a_i$ is nondecreasing and $Q_t=F(t)$ at the boundaries where the ratio changes.
Thus at the boundaries and both endpoints, $H(A_t)\le H(X(t))\le Q_t$.
Between boundaries, $(A_t,Q_t)$ are connected linearly, so convexity preserves the same inequality.
Among fractional selections of fixed $a$ mass, the one minimizing $q$ mass fills the coordinates in ascending order of $q_i/a_i$.
This follows from an exchange argument transferring mass allocated to a higher ratio to a lower ratio and corresponds to the construction of the relative Lorenz curve \citep{renes}.
Thus for any subset $B$,
\[
 q(B)\ge H(a(B)),\qquad q(A_j)\le \min\{F(j),1-H(1-V_m(A_j))\}.
\]

\paragraph{Tangent Bound with Shared Perturbation Support.}
Here the support is the set of coordinates assigned values different from their original scores.
We call the complement of each evidence prefix a tail.
Let $T_j=A_j^c$.
For each $j$, choose a supporting line $r_j x+t_j\le H(x)$ valid over the entire interval $[0,1]$.
Since $g_j\ge0$,
\[
 b+e^\top q=b+e_{(1)}+\sum_{j<N}g_j q(T_j)\ge\sum_i a_i\tilde z_i,\qquad
 \tilde z_{(i)}=b+e_{(1)}+\sum_{j<N}g_j t_j+\sum_{j<i}g_j r_j .
\]
Because the same $a$ is used for every tail, we can determine whether the right-hand side is positive under every allowed perturbation by computing $Q_m(\tilde z)$ over a common perturbation support.
For the numerical lower bound, use this numerator divided by $\sum_i x_i^+$ if nonnegative and by $\sum_i x_i^-$ if negative.
For each tail, select the first supporting line at its clean Softmax mass and subsequent lines at its mass under the preceding numerator-minimizing solution.
Take the largest lower bound over at most three iterations.
Since each line is independently valid, convergence of the iterations is unnecessary.
This procedure does not guarantee the optimum of the complete CAP margin.

\subsection{Certification Procedure}
\begin{lemma}[Upper bound over a finite split interval]\label{lem:finite-grid}
For a common replacement interval $[l,u]$, let $q_j^{\mathrm{fin}}(a)$ be the maximum subset mass obtained with the split in Appendix E.3 \revtext{that selects $a$ interior scores for possible increase and $m-a$ exterior scores for possible decrease.}
For an interval $[a,h]$ of feasible integer splits, let $\bar s$ be the vector obtained by replacing the lowest $h$ scores inside $A_j$ with $\max(s_i,u)$, replacing the highest $m-a$ scores outside with $\min(s_i,l)$, and leaving the rest unchanged.
Then
\[
\max_{a\le a'\le h}q_j^{\mathrm{fin}}(a')\le P_F(\bar s)(A_j).
\]
\end{lemma}
\begin{proof}
For every feasible integer $a'\in[a,h]$, we have $a'\le h$ and $m-a'\le m-a$.
With a consistent ordering of ties, \revtext{the sets selected for possible increases and decreases in the relaxed vector} contain the respective sets selected for that split.
Thus, coordinatewise, $\bar s$ is at least as large as the scores for that split inside $A_j$ and at most as large outside $A_j$.
By monotonicity from Lemma~\ref{lem:mono} and conservation of total mass, the mass of $A_j$ cannot decrease.
This inequality holds for every split.
\end{proof}
The relaxed vector permits a total of $m+h-a$ coordinate changes, relaxing the original sparse budget.
In grid search, the masses of evaluated splits are used as lower bounds, and the maximum of the upper bounds from Lemma~\ref{lem:finite-grid} across intervals is used as an upper bound.
In adaptive search, intervals whose upper bounds are at most the current maximum attained mass are discarded, and valid upper bounds of remaining intervals are retained if the computational limit is reached.

\paragraph{Certification Pipeline.}
\begin{enumerate}
\item Define the allowed set as in E.1, including retention of the original scores.
For Softmax, determine robustness using Eq.~\eqref{eq:sign} and the tie-breaking rule.
\item For CAP, substitute into Eq.~\eqref{eq:lower} the minimum of the Combined, Sparse Prefix, and logit mass upper bounds valid for the same prefix.
For common replacement ranges, also include the interval upper bound of Lemma~\ref{lem:finite-grid}.
The initial (rank, split) grids are $(12,1),(32,3),(96,6),(256,16),(N,m+1)$ in order.
After the first stage, stop if the cost, the product of grid sizes times $N$, exceeds $6\times10^6$.
During refinement, subdivide intervals in descending order of the product of the gap between the mass bounds and the sum of the evidence gaps.
Detailed refinement settings are summarized below.
\item For remaining cases under bounded perturbations, compute the margin lower bound using the Hull prefix upper bound.
Compare it with the margin lower bound obtained at each Tangent iteration and use the largest value.
For $2\sigma$ additive perturbations with a 5\% budget, we reused $X$ precomputed over a common additive interval.
The computation uses an allowed set with relaxed clipping to the architecture-bounded range, yielding an upper bound valid for the original threat model.
The architecture-bounded range was applied to evidence-ordered $V_m$ and actual attacks.
\item Reuse certificates using threat set inclusion.
Certificates for unbounded perturbations also hold for the architecture-bounded output range, and certificates for the architecture-bounded range apply to the training-quantile range and the nested additive ranges $4,2,1,0.5\sigma$.
Existing certificates remain valid when reducing the perturbation budget under the same threat.
Attack candidates may be reused under a wider threat set or larger budget, and their validity is verified by checking the number of changed coordinates against the budget and checking their replacement ranges.
\end{enumerate}

\paragraph{Refinement Settings.}
Under unbounded perturbations, evaluating all splits yields the exact supremum of prefix mass, and under a common replacement interval, it yields the exact maximum.
For coordinate-specific additive perturbations, exhaustive enumeration of split counts alone does not guarantee exactness.
For each threat, when valid upper and lower bounds coincide, the corresponding extremum is established.

Under the moderate constraint and a 5\% perturbation budget, cases that remained unresolved after initial certification were reevaluated using the following settings.
\begin{center}\small
\begin{tabular}{llr}\toprule
Threat or stage & Refinement condition & Observations\\\midrule
Architecture-bounded output range & Maximum grid cost $1.8\times10^8$ & 298\\
Training-quantile range & Maximum grid cost $1.8\times10^8$ & 610\\
Remaining cases in both ranges & Pairwise adaptive search limit of 65,000 evaluations & 200\\
$2\sigma$ additive perturbations & Unbounded Sparse Prefix: all splits, rank grids $64,256,1024,4096,N$ & 38\\\bottomrule
\end{tabular}
\end{center}
Adaptive search stops subdividing new intervals once the number of evaluations reaches or exceeds 65,000.
In the $2\sigma$ reevaluation, we refined the per-split upper bounds of unbounded Sparse Prefix and combined them with existing subset mass, TV, and bounded logit upper bounds.
We did not exhaustively search over possible sets of changed coordinates under the additive perturbation model.

\subsection{Attack Generation and Verification}
For inputs that were correctly classified before perturbation but remained uncertified, the two endpoints for unbounded attacks were set to $\min_i s_i-50$, $\max_i s_i+50$.
For bounded perturbation conditions, use the endpoints of the coordinate-specific allowed ranges defined in E.1.
First, for budget $m$ and smaller budgets, increase the scores of the corresponding number of coordinates in ascending order of the patch logit difference between the two classes with the highest clean Softmax bag logits.
The budgets used for attack candidate generation are 1, 5, 10, 20, 50, 100, 200 coordinates and 0.01, 0.05, 0.1, 0.5, 1, 2.5, 5\%, attempted in descending order after deduplication.
Next, examine all competitors in clean logit order for each pooling method.
For $a=m,0,\lfloor m/2\rfloor,\lfloor m/4\rfloor,\lfloor3m/4\rfloor$, increase the scores of the $a$ coordinates with the lowest evidence and decrease the scores of the $m-a$ coordinates with the highest evidence.

If no prediction change is verified among initial candidates, perform at most 30 updates per competitor from each of three initializations. These use the original scores, upper endpoints at the $m$ coordinates with the lowest evidence, and independently sampled lower or upper endpoints with equal probability at $m$ randomly selected coordinates.
\revtext{Let $g_i^s$ be the gradient of the current margin with respect to score $i$ under the backward rule in Appendix~\ref{app:A}.3. Choose $t_i=h_i$ if $g_i^s<0$ and $t_i=l_i$ otherwise.}
At each update, start from the original scores and set the $m$ coordinates with the largest $g_i^s(s_i-t_i)$ to $t_i$. Stop when a state repeats.
Perform at most six rounds of coordinate exchanges from each of the three starting points (the evidence-based initialization, the first gradient candidate, and the random initialization).
For $r=1,\ldots,6$, randomly exchange $\max(1,\lfloor m/2^r\rfloor)$ coordinates, subject to the number of available coordinates.
Increase the score of a newly selected coordinate if its evidence is below the current weighted average, and decrease the score otherwise.
Retain only exchanges that decrease the margin.

\revtext{We use the same candidate generation rules, search limits, and seed $64000+113i+m$ for all pooling methods in each matched comparison. Here $i$ is the zero-based slide index within a run.}
\revtext{We evaluate each distinct candidate once and stop at the first verified reversal. The number of candidates therefore depends on which predictions remain uncertified and how soon an attack succeeds.}
For unresolved cases at $2\sigma$ with a 5\% budget, candidates minimizing the Softmax numerator and the Tangent numerator were also reprojected through CAP.
\revtext{Under unbounded perturbations at 5\%, the search covered 209,356 candidates for moderate Coalition and 94,041, 107,760, and 115,074 for Individual matched by cap, ESS, and TV, respectively. These counts include reused evaluations.}

\paragraph{Verification of Attack Witnesses.}
After applying stored changes to the original scores, verify that the number of modified scores respects the budget, all scores are finite, and modified scores lie within the allowed ranges for that condition.
Under the training-quantile condition, only changed coordinates need to fall within the quantile interval.
Recompute the projection and all class logits for each candidate, counting success only when the correct prediction becomes incorrect.
Failure of a limited attack does not constitute certification.

\subsection{Numerical Validation}
The protocol designated cases in which the absolute value of the Softmax numerator normalized by $\sum_i x_i^+$ was below $10^{-10}$ as unresolved boundary cases, and no such case occurred.
The positivity decision threshold in the CAP strengthening stage is $10^{-9}$.
A numerical slack of $10^{-12}$ was added to the Hull horizontal-coordinate upper bounds, which were capped at one, and supporting lines with slope exceeding $10^4$ were replaced by the zero function.
The first numerical validation examined 4,046,400 supports across 10,080 configurations. The maximum absolute error in the optimum for a common replacement interval was $1.50\times10^{-15}$ or less, and the maximum positive violation of the logit inequality was $7.78\times10^{-16}$ or less.
Additionally, for 900 small-bag configurations across bounded conditions, one random endpoint combination for each of 15,895 supports was checked, and the maximum violation of the sorted-mass, Hull, and Tangent bounds was below $6.7\times10^{-16}$.
This is numerical validation of the FP64 implementation, and formal verification accounting for all rounding errors was not performed.

\section{Data, Training, and Operating Points}\label{app:F}
\revtext{The classification benchmark uses common data splits, features, and training budgets. Inference-time comparisons hold the trained checkpoint fixed.}
This section presents the common training settings, the determination of constraint strengths, and the matching procedure used to construct the Individual controls.

\subsection{Datasets and Feature Extraction}
\revised{PANDA has six prostate grading categories, CAM17 has four lymph node metastasis categories, and BRACS has three breast tissue categories.}
For PANDA \citep{panda}, we performed an internal five-fold evaluation on 10,615 slides with corresponding features and grades.
Of the 10,616 original TIFF files, we excluded one without corresponding HDF5 features.
In each grade-stratified fold, we further stratified the 80\% of slides outside the test set by grade, assigning one eighth of them to validation (seed 42).
Each slide appears once in the test set, and patient-level independence cannot be verified.
For CAMELYON17 (CAM17) \citep{cam}, we trained and validated on centers 0--2 and evaluated 40 challenge groups from centers 3--4 (five lymph node slides per group).
For BRACS \citep{bracs}, we excluded three training slides to eliminate patient overlap in the official splits.
The resulting training, validation, and test splits contain 132, 26, and 31 patients, respectively.
The fixed data splits for CAM17 and BRACS use the same evaluation cases across seeds 42--46.
\tabref{tab:splitsF} summarizes the slide counts and bag sizes for each split.

\begin{table}[htbp]\centering
\caption{%
Slide counts per split and test bag sizes.
PANDA counts are per fold, and the statistics of $N$ are computed over unique test slides in each dataset.
}\label{tab:splitsF}
\begin{tabular}{lrrrrrrr}\toprule
Dataset & Class & Train & Validation & Test & Min $N$ & Median $N$ & Max $N$\\\midrule
PANDA & 6 & 7,430 & 1,062 & 2,123 & 21 & 530 & 2,770\\
CAM17 & 4 & 270 & 30 & 200 & 2,440 & 13,062 & 31,105\\
BRACS & 3 & 392 & 65 & 87 & 2,639 & 13,059 & 26,243\\\bottomrule
\end{tabular}\end{table}%

\begin{samepage}
\paragraph{WSI Preprocessing and Bag Construction.}
For CAM17 and BRACS, we used the HEST tissue mask from TRIDENT 0.3.2 (threshold 0.5).
Patches were extracted at $20\times$ with a size of $256\times256$ pixels and a stride of 256.
The minimum tissue proportion was set to zero, and no additional artifact, pen mark, or hole removal was applied.
We used the \texttt{uni\_v2} encoder, whose implementation resizes and center-crops the patches to $224\times224$ pixels.
For the primary PANDA experiments, we used the provided UNI2-h features extracted from level-0 $256\times256$ patches.
The magnification, stride, tissue quality control, exact weight revision, and pooling token for these provided UNI2-h features cannot be established from the stored records alone.
Each UNI2-h bag contains all patch feature vectors (1,536 dimensions each), in the same row order as the coordinates in the HDF5 file, without patch resampling.
\par\end{samepage}

\subsection{Controlled Training Protocol}
In the primary experiments, we applied Linear(512), GELU, and Linear(512) in sequence to the 1,536-dimensional frozen UNI2-h features.
The two gated branches have width 128, and classification uses a single linear classifier.
We trained on one slide at a time in FP32, using identical initialization and slide ordering across compared methods.
Adam used an initial learning rate of $10^{-4}$ and zero weight decay.
We accumulated gradients over eight bags per optimizer update.
We scaled each bag loss by $1/8$ even when the final accumulation group contained fewer than eight bags.
We applied a 50-epoch cosine schedule, validated every epoch, and selected the first checkpoint attaining the maximum $J$.
In the fixed comparison, both AEM and SOE used a gated scorer of width 128, identical initialization and bag ordering, and a constant entropy coefficient $\lambda_E=0.1$ from the first epoch.
The cosine schedule was applied only to the learning rate.
The AEM paper describes Cosine Weight Annealing (CWA) to reduce the entropy coefficient \citep{aem}, but the \href{https://github.com/dazhangyu123/AEM/blob/b0027cfccd07a1c9b5e3c79b43008a8b8a3b2b80/main.py#L193-L238}{authors' public code (\texttt{b0027cf})} uses a fixed coefficient.
Our comparison used the fixed-coefficient approach of the public code, and we did not evaluate the effect of CWA.
\revtext{Softmax with full-gradient entropy matched the AEM reference outputs exactly in all 15 runs.}

\subsection{Calibration of Constraint Strength}
The CAP coefficient shared across datasets was determined using the mean training bag size of PANDA Fold 1.
We set $\rho_0=64\times7430/3944725\simeq0.120546$ to obtain $k\approx64$ for a bag of average size.
Since we round up for individual bags, the actual mean $k$ may differ.
We compute $k=\lceil\rho N\rceil$ using rational arithmetic.
An \emph{active intervention} occurs when $V_{\mathrm{proj}}=\TV(p,\sm(s))>10^{-7}$. An \emph{effective intervention} requires $V_{\mathrm{proj}}\ge0.01$ and $k>1$.
At $k=1$, the attention distribution is uniform and the classification gradient with respect to the scores vanishes.

We reapplied each candidate constraint to validation scores saved at epochs 10, 25, and 50 of SOE training.
The target effective intervention rates were 10, 30, and 60\% for weak, moderate, and strong constraints.
We set a tolerance of 10~pp for each target, a minimum effective intervention rate of 5\% for the weak constraint, a minimum gap of 10~pp between adjacent effective intervention rates, and a maximum of 5\% of bags with $k=1$.
We minimized the sum of absolute errors and broke ties by preferring larger $\rho$, starting with the weak constraint.
The 19 candidates comprise $\rho_0$ and
\[
\begin{gathered}
0.0001,\ 0.00025,\ 0.0005,\ 0.001,\ 0.0025,\ 0.005,\ 0.0075,\ 0.01,\ 0.015,\\
0.025,\ 0.035,\ 0.05,\ 0.075,\ 0.10,\ 0.15,\ 0.20,\ 0.30,\ 1.
\end{gathered}
\]
The initial candidates for BRACS did not meet the target effective intervention rate for the strong constraint, so we examined 11 points from 0.000250 to 0.000500 in increments of 0.000025 and selected 0.000300.
We selected strengths individually by fold for PANDA and jointly across five seeds for the other datasets.
Section~\ref{sec:enc-cal} compares this schedule with recalibration at the checkpoint selected by validation $J$.
\revtext{We calibrated all three strengths on validation data. As noted in Section~5.1, we chose to highlight the moderate setting after reviewing test results. We treat strength-specific comparisons as exploratory.}

\begin{table}[htbp]\centering
\caption{%
(a) Intervention rates for Coalition applied to validation scores from models trained with Softmax and SOE.
The denominator is the number of bag evaluations.
(b) Median [first quartile, third quartile] of $k$ and the subset mass bounds at $m=\lceil .05N\rceil$ for validation and test bags under moderate constraints.
Each bag is counted once per run in (b).
The weak, moderate, and strong values of $\rho$ are .035/.015/.0075 for PANDA Fold 1, .05/.025/.01 for Fold 2, .05/.025/.0075 for Folds 3--4, and .035/.025/.0075 for Fold 5.
They are .025/.0075/.001 for CAM17 and .0025/.001/.0003 for BRACS.
}\label{tab:activationF}
\begin{tabular}{llrrrr}\toprule
(a) Dataset & Strength & Active(\%) & Effective(\%) & Mean $V_{\mathrm{proj}}$ & $k=1$(\%)\\\midrule
PANDA & Fixed & 0.33 & 0.24 & .000242 & 0.00\\
PANDA & Weak & 14.36 & 10.58 & .006670 & 0.04\\
PANDA & Moderate & 35.54 & 28.04 & .028608 & 0.28\\
PANDA & Strong & 75.03 & 59.38 & .107869 & 2.62\\
CAM17 & Fixed & 0.00 & 0.00 & .000000 & 0.00\\
CAM17 & Weak & 10.44 & 8.89 & .011015 & 0.00\\
CAM17 & Moderate & 36.00 & 26.67 & .049359 & 0.00\\
CAM17 & Strong & 89.11 & 59.33 & .174149 & 0.00\\
BRACS & Fixed & 0.00 & 0.00 & .000000 & 0.00\\
BRACS & Weak & 25.13 & 7.28 & .005530 & 1.54\\
BRACS & Moderate & 63.18 & 31.38 & .024409 & 1.54\\
BRACS & Strong & 95.18 & 59.79 & .079046 & 4.62\\
\bottomrule\end{tabular}\par\smallskip
\small
\begin{tabular}{llrrr}\toprule
(b) Dataset & Split & $k$ & $F_C(m)$ & $F_I(m)$\\\midrule
PANDA & Val & 12 [9, 16] & .476 [.378, .570] & .622 [.458, .812]\\
& Test & 12 [9, 16] & .479 [.380, .570] & .626 [.461, .812]\\
CAM17 & Val & 85 [53, 132] & .987 [.935, .999] & 1 [1, 1]\\
& Test & 98.5 [63, 140.25] & .994 [.961, .999] & 1 [1, 1]\\
BRACS & Val & 15 [8, 20] & .537 [.337, .642] & .750 [.401, 1]\\
& Test & 14 [9, 21] & .513 [.370, .660] & .700 [.451, 1]\\\bottomrule
\end{tabular}
\end{table}%

Strength calibration controls the frequency of effective intervention in the unperturbed attention distribution.
Even at similar frequencies, the upper bound on worst-case subset mass can vary with bag size and $k$.
Indeed, under the moderate constraint, the median $F_C(m)$ across test bags was 0.479, 0.994, and 0.513 on PANDA, CAM17, and BRACS, respectively (\tabref{tab:activationF}(b)).
Mass constraints can still act on smaller sets in CAM17.
At representative values $N=13{,}062$ and $k=98$, the mass upper bound for 134 patches is 1 for Individual and approximately 0.637 for Coalition.
Thus, even when the upper bound for an $m$-element set is close to 1, the mass of smaller sets examined by Sparse Prefix can be constrained.

\revtext{Fixed CAP rarely changed the attention distribution on the sampled training slides.}
From each repetition's training split, we sampled 32 slides without replacement (seed 58042) and reevaluated them at checkpoints from all 50 epochs.
Across $32\times50\times5=8{,}000$ evaluations per dataset, the active intervention rates were 0.0875\%, 0.2125\%, and 0\% for PANDA, CAM17, and BRACS, respectively.
These estimates of active intervention rates during training and the post-hoc projection results in \tabref{tab:activationF}(a) were obtained from different models and evaluation samples.

\subsection{Hyperparameter Selection}
Using training statistics, we set $\rho_D=64/\overline N_{\rm train}$. From a separate checkpoint obtained after one epoch of CE-only training under the fixed setting, we computed an entropy coefficient using the gradient norms with respect to the scorer parameters $\phi$,
\[
\lambda_D(\rho)=0.1\,\frac{\mathbb E_{\rm train}\|\nabla_\phi\mathcal L_{\rm CE}\|_2}
{\mathbb E_{\rm train}\|\nabla_\phi[-H(P_{F_\rho}(s))]\|_2}.
\]
The expectations above are averages over 512 slides sampled without replacement per fold with random seed 42 for PANDA and over the entire training splits of 270 and 392 slides for CAM17 and BRACS, respectively.
\revtext{We estimated the coefficient separately for each $\rho$ and used the same initial weights for both training conditions.}
For CAM17 and BRACS, $\rho_D$ was 0.004792 and 0.004752, respectively. The corresponding ranges of $\lambda_D(\rho_D)$ were 0.33863--0.94962 and 0.17676--0.39171.

\begingroup\revmark
We compared two validation searches for classification. The equal-budget search considered the same five entropy coefficients for AEM, SOE, and CoCoMIL, with CAP fixed at moderate strength for CoCoMIL. A separate CoCoMIL sensitivity analysis crossed those coefficients with four constraint strengths, giving 20 candidates. The coefficients were 0.01, 0.025, 0.04673, 0.10, and 0.20 (rounded to five decimal places where needed).

We chose the moderate strength for the equal-budget search using validation results from PANDA Fold~1 and seed~42 on CAM17 and BRACS. For each method, we selected the coefficient maximizing validation $J$ within each PANDA outer fold and at seed~42 for CAM17 and BRACS. Ties favored the fixed setting, then the smaller coefficient at a given strength. We applied the selected settings to the test runs. Appendix~\ref{app:H}.4 separately considers inference-time CRA under a validation $J$-loss budget.
\endgroup

In \tabref{tab:calibrationF}, the common fixed setting achieved the highest mean classification metric ($\bar J=0.79957$).
With the validation-selected setting, $\bar J$ decreased to 0.78537, while CRA increased from 0.58\% to 7.57\% and CBA from 0.49\% to 6.67\%.
This shows that the balance between classification performance and certified robustness varies with coefficient selection.
Across PANDA and BRACS, the difference in $\bar J$ between the fixed setting and automatic $\rho$ was $-0.136$~pp (95\% CI $[-0.474,0.193]$).
The effectiveness of calibrating constraint strength using mean training bag size varied across datasets.

\begin{table}[htbp]\centering
\caption{%
Test results for different coefficient selection procedures in CoCoMIL.
CRA and CBA are percentages under unbounded score perturbations with a 5\% budget.
$p$ denotes the Holm-adjusted $p$-value for each of the four comparisons of $J$ against the fixed configuration.
}\label{tab:calibrationF}
\begin{tabular}{lrrrr}\toprule
Selection & $J$ & CRA & CBA & $p$\\\midrule
Fixed & .79957 & .58 & .49 & ---\\
Auto $\rho$ & .76281 & 3.13 & 2.64 & .00020\\
Auto $\lambda_E$ & .76286 & .13 & .11 & .00045\\
Auto $\rho,\lambda_E$ & .76053 & 2.03 & 1.75 & .00045\\
Validation-selected & .78537 & 7.57 & 6.67 & .00910\\\bottomrule
\end{tabular}\end{table}%

\subsection{Matching Individual Constraints}
We matched Individual to Coalition on one validation statistic at a time. Matching a dataset mean allows the two methods to differ on individual slides. We used either the mean normalized effective sample size $\mathrm{ESS}/N=1/(N\sum_i p_i^2)$ or the mean projection TV $V_{\mathrm{proj}}$. For each run, we searched over $\rho=t/10^{12}$ by binary search and chose the bracketing integer $t$ with the smaller absolute difference between validation means.

The mean absolute residuals on validation and test data were 0.000065 and 0.000772 for ESS$/N$ and 0.000022 and 0.001035 for TV at moderate strength. At strong strength, the corresponding pairs were 0.000129 and 0.002361 for ESS$/N$ and 0.000059 and 0.003073 for TV.

We use the exact integers in \tabref{tab:rhoF} to compute $k=\lfloor(tN+10^{12}-1)/10^{12}\rfloor$. Rounding $\rho$ can change the cap. For example, at $N=149$, the integers $13{,}422{,}818{,}791$ and $13{,}422{,}818{,}792$ give $k=2$ and $3$, respectively, although both coefficients round to 0.013422819.

\begin{table}[!ht]\centering
\caption{%
Exact integers $t$ for the validation-matched Individual coefficients $\rho=t/10^{12}$ in each test run.
}\label{tab:rhoF}
\begin{tabular}{lrrrr}\toprule
Run & Moderate ESS & Moderate TV & Strong ESS & Strong TV\\\midrule
PANDA Fold 1 & 13422818792 & 13157894737 & 6441223833 & 6557377049\\
PANDA Fold 2 & 23195876288 & 22448979591 & 8752735229 & 8787346222\\
PANDA Fold 3 & 23255813954 & 22624434390 & 6441223833 & 6578947369\\
PANDA Fold 4 & 23121387283 & 22801302931 & 6349206349 & 6550218340\\
PANDA Fold 5 & 23411371237 & 22792022792 & 6465517241 & 6510416667\\
CAM17 Seed 42 & 7136485280 & 5757881100 & 866050808 & 834968480\\
CAM17 Seed 43 & 7197351374 & 5830570481 & 866050808 & 843271894\\
CAM17 Seed 44 & 7217090070 & 6002057848 & 857436835 & 843271894\\
CAM17 Seed 45 & 7197351374 & 6062355658 & 857436836 & 834968480\\
CAM17 Seed 46 & 7079646017 & 6045775155 & 863682164 & 820232400\\
BRACS Seed 42 & 945894816 & 922859780 & 261073884 & 261073884\\
BRACS Seed 43 & 939702428 & 922859780 & 264812976 & 262352426\\
BRACS Seed 44 & 939702428 & 922859779 & 260184360 & 252379579\\
BRACS Seed 45 & 939702428 & 922859779 & 261073884 & 260837812\\
BRACS Seed 46 & 939702428 & 922859780 & 259453850 & 252379579\\
\bottomrule\end{tabular}\end{table}%

\section{Evaluation Metrics and Statistical Inference}\label{app:G}
The certified lower bound and attack-based upper bound use the same evaluation samples. We quantify sampling uncertainty in their endpoints and differences with paired bootstrap intervals.

\subsection{Evaluation Metrics and Denominators}
The implementation breaks prediction ties by selecting the smallest class index, and the general certifier treats a margin lower bound of 0 as insufficient for certification.
We compute both bounds on the same slides and at the same budgets.
$J$ is the average of one-vs-rest Macro-AUROC and Macro-F1.
For each of the $n$ slides, let $a_i$, $c_i$, and $h_i$ indicate a correct clean prediction, certification against all competing classes, and a verified attack that changes the prediction, respectively.
The certified lower bound on robust accuracy is $L=n^{-1}\sum_i a_i c_i$, and the attack-based upper bound is $U=n^{-1}\sum_i a_i(1-h_i)$.
The two endpoints for class-balanced robust accuracy are obtained by applying the same formulas to each class and taking their arithmetic means.
We average the five repetitions per dataset and give the three datasets equal weight.
The 12,050 slide--checkpoint evaluations span 10,902 unique slides.

The difference between the two CRA values is $L_C-L_I$.
The lower bound $L_C-U_I$ on the difference in worst-case robust accuracy is smaller by $U_I-L_I$.
The CIs in \tabref{tab:endG} represent the resampling variability of the lower bound on the difference.
For each model, $[L,U]$ contains its worst-case robust accuracy on the fixed evaluation sample, with width $U-L$ representing the fraction of all evaluations that are correctly classified before perturbation but whose robustness remains unresolved.

\begingroup\revmark
The paired counts in Appendix~\ref{app:I}.2 pool slide--checkpoint evaluations. In Appendix~\ref{app:subbags}, each sub-bag's own clean prediction is the reference, and each dataset receives equal weight.
\endgroup

\subsection{Attack Validity and Unresolved Cases}
Fixed-count budgets are capped by the number of patches in the bag, and patch counts for percentage budgets are rounded up.
We lower the attack-based upper bound only for attacks that satisfy the modification-count and score-range constraints and change the recomputed prediction.
We also retain successful attacks found at smaller budgets.
\revtext{For the two weaker strengths in H.4, the attack-based upper bounds use direct searches at the 5\% budget. They may be looser than bounds that also include attacks verified under nested threats or smaller budgets.}

\textbf{Uncertified} means that the certificate did not establish prediction invariance.
For initially correct predictions, we count a \textbf{verified attack success} when a valid perturbation changes the prediction.
An initially correct prediction is \textbf{unresolved} if neither certification nor attack settles its robustness. These cases make up a fraction $U-L$ of the full sample.

\textbf{Computation limit reached} indicates that the search did not finish.
These evaluations are also included in the denominator.
The maximum possible CRA if all such searches were to yield certificates is distinct from the attack-based upper bound $U$.

\subsection{Statistical Inference}\label{app:statisticalTests}
We performed 20,000 paired bootstrap repetitions with fixed checkpoints.
We resampled slides within folds for PANDA, challenge groups for CAM17, and patients for BRACS, with replacement.
The same sampling weights were used across all seeds and controls on fixed splits.
For each resample, we recomputed class denominators and the endpoints of both models.
Individual 95\% CIs use the 2.5th and 97.5th percentiles.
For $T=L_C-U_I$, the centered two-sided test uses
\[
p=\frac{1+\sum_{b=1}^{20000}\mathbf1\{|T_b-T|\ge |T|\}}{20001}.
\]
We allowed a tolerance of $10^{-14}$ for numerical ties.
We adjusted the comparisons with the three Individual controls within each threat and constraint strength, and also report adjusted $p$ values across six comparisons combining the two metrics.
For Softmax comparisons, each test family comprises 12 tests for a given endpoint and metric, combining six finite perturbation conditions with two constraint strengths (moderate and strong).
These analyses do not include simultaneous guarantees across different threats or variability from retraining.

\paragraph{Resampling and Multiple Testing.}
For classification comparisons, we excluded resamples with missing classes and computed Macro-AUROC and Macro-F1 on common valid resamples.
H.2 used seed 47.
For \tabref{tab:calibrationF}, \tabref{tab:endG}, H.5, and I.3--4, we used seeds 53100--53104 for the PANDA folds in order, and seeds 53106 and 53107 for CAM17 and BRACS, respectively.
For CBA, we verified that every class denominator was positive.
All 20,000 resamples were valid for the main comparisons.
Differences were computed at full precision before display.

Holm correction was applied separately to four $\bar J$ comparisons against the fixed setting in \tabref{tab:calibrationF}, lower bounds on differences for each threat in \tabref{tab:endG}, six CRA differences across two strengths and three controls for matched attention statistics in H.4, and six interactions across two strengths and three pairs of training methods in H.5.
In the Softmax comparisons in I.4, we applied Holm correction separately to tests of $L_C-\mathrm{RA}^*_{\rm Softmax}$ and $U_C-\mathrm{RA}^*_{\rm Softmax}$.

For the matched validation loss budget comparison in H.4, we separately analyzed per-dataset results and the equally weighted mean across three datasets.
Within each threat, we denote the Holm-corrected value over five budgets per metric by $p_5$ and the value corrected jointly over nine metrics and five budgets by $p_{45}$.
The nine metrics are $\Delta J$ and $L_C-L_I$, $U_C-U_I$, $L_C-U_I$, and $U_C-L_I$ for both standard and class-balanced robust accuracy.
The estimate of $\Delta J$ and the two corrected values coincide across the two threats and are reported once.
Confidence intervals are conditional on the fixed models and validation selection, and individual percentile intervals and corrected results of centered tests may differ.

For feature perturbation comparisons across budgets, we applied Holm correction across four budgets (0.1, 0.5, 1, and 5\%) for each dataset, validation quantile (Q50, Q90), and metric (CRA, CBA, protected fraction).
The two-sided tests used 20,000 paired resamples generated in the same manner.
For the PANDA encoder analysis, we used the same paired resampling of slides within folds with fixed checkpoints. For each endpoint, we applied Holm correction across 72 robustness comparisons (three encoders, two calibration protocols, two threats, three Individual controls, and two metrics). The clean classification analysis used a separate family of 27 comparisons (Appendix~\ref{app:encoder}).

\begingroup\revmark
For \tabref{tab:subbags}, each of 20,000 paired bootstrap replicates assigned all sub-bags from one source slide the same weight. We resampled slides within PANDA folds, CAM17 challenge groups, and BRACS patients, then recomputed the equal-dataset average. As a sensitivity check, we resampled individual slides on CAM17 and BRACS, keeping all 60 sub-bags per slide together, and repeated the paired bootstrap 20,000 times. Holm correction covered 24 comparisons of Sparse Prefix against TV, Combined, and Exact-TV for certification rate and mean normalized width, separately by dataset and for the overall mean.
\endgroup

\begingroup\revmark
For the paired attacks in Appendix~\ref{app:I}.2, we resampled the verified separations within the same dataset and fold strata, keeping evaluations in each cluster together. We recomputed ranks in each of 20,000 replicates. Holm correction covered 16 correlations (Pearson and Spearman, two threats, and three datasets plus the pooled sample).
\endgroup

\clearpage
\begin{table}[!ht]\centering
\caption{%
Lower bounds on worst-case robust accuracy differences and their confidence intervals for moderate Coalition and Individual applied at inference to shared Softmax + SOE checkpoints.
The two threats permit unbounded changes and changes within the architecture-bounded output range, respectively.
CRA and CBA denote certified lower bounds on standard and class-balanced robust accuracy, respectively.
The lower panel reports per-dataset results for unbounded score perturbations with a 5\% budget.
$L_C$ and $U_I$ are in percent, and differences and intervals are in pp.
Holm(3) in the lower panel adjusts for the three matching comparisons per dataset.
}\label{tab:endG}
\small\begin{tabular}{lllrrrrr}\toprule
Threat & Comparator & Metric & $L_C-U_I$ & 95\% CI & $p$ & Holm(3) & Holm(6)\\\midrule
Unbounded & Matched cap & CRA & 4.58 & [2.73, 6.55] & .00010 & .00030 & .00060\\
Unbounded & Matched cap & CBA & 3.37 & [1.75, 5.00] & .00015 & .00045 & .00075\\
Unbounded & Matched ESS & CRA & 3.64 & [1.83, 5.55] & .00030 & .00060 & .00120\\
Unbounded & Matched ESS & CBA & 2.61 & [1.00, 4.21] & .00145 & .00290 & .00435\\
Unbounded & Matched TV & CRA & 2.92 & [1.21, 4.73] & .00190 & .00190 & .00435\\
Unbounded & Matched TV & CBA & 2.14 & [0.62, 3.69] & .00635 & .00635 & .00635\\
Architecture-bounded & Matched cap & CRA & 3.55 & [1.97, 5.15] & .00010 & .00030 & .00060\\
Architecture-bounded & Matched cap & CBA & 2.54 & [1.19, 3.83] & .00020 & .00060 & .00100\\
Architecture-bounded & Matched ESS & CRA & 2.61 & [1.08, 4.13] & .00070 & .00140 & .00280\\
Architecture-bounded & Matched ESS & CBA & 1.77 & [0.44, 2.96] & .00450 & .00900 & .01350\\
Architecture-bounded & Matched TV & CRA & 2.02 & [0.54, 3.52] & .00560 & .00560 & .01350\\
Architecture-bounded & Matched TV & CBA & 1.35 & [0.06, 2.54] & .03350 & .03350 & .03350\\
\bottomrule\end{tabular}\par\smallskip
\begin{tabular}{llrrrrr}\toprule
Dataset & Matching & $L_C$ & $U_I$ & $L_C-U_I$ & Individual 95\% CI & Holm(3)\\\midrule
PANDA & Cap & 10.47 & 9.02 & $+1.44$ & $[1.08,1.80]$ & .00015\\
& ESS & 10.47 & 10.62 & $-0.15$ & $[-0.49,0.20]$ & .40663\\
& TV & 10.47 & 11.11 & $-0.64$ & $[-0.97,-0.30]$ & .00070\\\midrule
CAM17 & Cap & 6.60 & 3.50 & $+3.10$ & $[1.70,4.80]$ & .00120\\
& ESS & 6.60 & 3.80 & $+2.80$ & $[1.40,4.50]$ & .00200\\
& TV & 6.60 & 4.80 & $+1.80$ & $[0.90,2.90]$ & .00200\\\midrule
BRACS & Cap & 29.89 & 20.69 & $+9.20$ & $[3.83,14.94]$ & .00615\\
& ESS & 29.89 & 21.61 & $+8.28$ & $[3.00,13.81]$ & .00630\\
& TV & 29.89 & 22.30 & $+7.59$ & $[2.53,12.97]$ & .00630\\\bottomrule
\end{tabular}
\end{table}%

\tabref{tab:endG} reports lower bounds on robust accuracy differences between Coalition and the three Individual controls and corrected test results under unbounded and architecture-bounded score ranges.
The condition $L_C-U_I>0$ is stronger than $L_C-L_I>0$.
With matched individual caps, the certified counts for Coalition on PANDA, CAM17, and BRACS are $1{,}111/10{,}615$, $66/1{,}000$, and $130/435$, respectively, with the latter two denominators including repeated evaluations from five seeds.
With matched individual caps, all three datasets had positive lower bounds on the difference, which remained significant after Holm correction within each dataset.
With matched ESS or TV, positive lower bounds persisted for CAM17 and BRACS, whereas the two robust accuracy intervals overlapped for PANDA.
A negative lower bound on the difference alone cannot establish the ordering of the two methods in worst-case robust accuracy.

\clearpage
\section{Benchmark Details and Ablations}\label{app:H}
We examine how training, inference-time pooling, and the envelope shape affect clean classification and robustness.
\subsection{Benchmark Settings and Variability}
\paragraph{Benchmark protocol.}
All models use the same features, splits, and training budgets (\tabref{tab:modelSettingsH}). We report the classification benchmark in \tabref{tab:benchmark}, per-dataset ablations in \tabref{tab:ablation}, and variation across runs for all 13 models in \tabref{tab:stdH}.

\paragraph{Comparison methods.}
ABMIL and Gated ABMIL provide pooling baselines \citep{ilse}. ACMIL uses masking and MHIM-MIL mines hard instances to diversify the evidence \citep{acmil,mhim}. AEM regularizes attention entropy and ASMIL stabilizes attention with anchors \citep{aem,asmil}. CIA-MIL and CAR-MIL use counterfactual contributions and attention redistribution, respectively \citep{cia,car}.
\paragraph{Classification results.}
In \tabref{tab:benchmark}, CoCoMIL achieves the highest Macro-AUROC and Macro-F1 on both PANDA and CAM17, while ACMIL leads on BRACS.
CoCoMIL improves the Joint score relative to AEM by approximately 0.39, 1.01, and 1.98~pp on PANDA, CAM17, and BRACS, respectively.
\begin{table}[!ht]
\centering\small
\setlength{\tabcolsep}{2pt}
\caption{%
Classification performance of existing MIL methods and CoCoMIL.
We report mean Macro-AUROC and Macro-F1 for each dataset and the equally weighted mean Joint score across datasets ($\bar J$).
The best and second-best values of each metric are bold and underlined, respectively.
}\label{tab:benchmark}
\begin{tabular*}{0.85\linewidth}{@{\extracolsep{\fill}}lcccc@{}}
\toprule
Model & PANDA & CAM17 & BRACS & $\bar J\uparrow$\\\midrule
ABMIL & .935/.700 & .864/.572 & .894/.658 & .77057\\
Gated ABMIL (256) & .934/.689 & \underline{.869}/.580 & \underline{.895}/.628 & .76592\\
ACMIL & .949/.738 & .832/.535 & \textbf{.912}/\textbf{.725} & .78182\\
AEM & \underline{.953}/\underline{.748} & .867/\underline{.622} & .883/.658 & \underline{.78831}\\
ASMIL & .932/.716 & .858/.548 & .861/.686 & .76673\\
MHIM-MIL & .941/.730 & .853/.599 & .885/.678 & .78102\\
CIA-MIL & .934/.694 & .815/.527 & .859/.675 & .75061\\
CAR-MIL & .938/.704 & .823/.467 & .868/.684 & .74739\\
CoCoMIL (Ours) & \textbf{.954}/\textbf{.754} & \textbf{.870}/\textbf{.639} & .887/\underline{.693} & \textbf{.79957}\\
\bottomrule
\end{tabular*}
\end{table}

\begin{table}[htbp]\centering
\caption{%
Each cell reports mean $J$ with its sample standard deviation, followed by mean accuracy (\%).
Variation is across folds for PANDA and across seeds on the same test split for the other datasets.
}\label{tab:stdH}
\small\begin{tabular}{lccc}\toprule
Model & PANDA & CAM17 & BRACS\\\midrule
\multicolumn{4}{l}{\textit{Existing MIL methods}}\\
ABMIL & .8178$\pm$.004 / 74.55 & .7178$\pm$.045 / 69.80 & .7762$\pm$.011 / 71.03\\
Gated ABMIL (256) & .8115$\pm$.005 / 73.49 & .7247$\pm$.022 / 75.30 & .7615$\pm$.018 / 70.11\\
ACMIL & .8436$\pm$.004 / 77.06 & .6833$\pm$.028 / 75.50 & .8185$\pm$.040 / 75.17\\
AEM & .8504$\pm$.011 / 78.31 & .7443$\pm$.017 / 73.60 & .7703$\pm$.020 / 71.03\\
ASMIL & .8239$\pm$.008 / 75.66 & .7028$\pm$.010 / 66.60 & .7735$\pm$.038 / 71.95\\
MHIM-MIL & .8358$\pm$.011 / 75.08 & .7258$\pm$.022 / 72.50 & .7814$\pm$.041 / 72.64\\
CIA-MIL & .8137$\pm$.005 / 74.18 & .6712$\pm$.026 / 73.50 & .7669$\pm$.029 / 70.80\\
CAR-MIL & .8209$\pm$.005 / 74.72 & .6450$\pm$.013 / 51.30 & .7762$\pm$.021 / 72.87\\
\midrule \multicolumn{4}{l}{\textit{Controlled backbone comparison}}\\
Gated ABMIL (128) & .8158$\pm$.003 / 74.24 & .7287$\pm$.031 / 70.80 & .7846$\pm$.044 / 72.64\\
CAP & .8335$\pm$.003 / 76.21 & .7147$\pm$.035 / 67.60 & .7846$\pm$.044 / 72.64\\
CAP + Entropy & .8510$\pm$.011 / 78.28 & .7421$\pm$.017 / 73.50 & .7703$\pm$.020 / 71.03\\
SOE & .8531$\pm$.006 / 78.78 & .7540$\pm$.011 / 79.90 & .7901$\pm$.030 / 73.10\\
CoCoMIL (Ours) & .8543$\pm$.006 / 79.00 & .7544$\pm$.011 / 80.00 & .7901$\pm$.030 / 73.10\\
\bottomrule\end{tabular}\end{table}%

\begin{table}[htbp]\centering
\caption{%
Run configurations of the comparison models.
All models use 1,536-dimensional inputs, a 512-dimensional adapter, a learning rate of $10^{-4}$, gradient accumulation over eight bags, and 50 epochs.
For each run, we select the checkpoint from the first epoch attaining the maximum validation $J$.
}\label{tab:modelSettingsH}
\begin{tabular}{ll}\toprule
Model & Settings\\\midrule
ABMIL & hidden 128\\
Gated ABMIL & Benchmark 256, matched architecture ablation and post-hoc comparison 128\\
ACMIL & hidden 128, 5 tokens, 10 masking candidates, drop .6\\
AEM & hidden 128, entropy coefficient .1\\
ASMIL & 8 tokens, 4 dropped, 8 heads, dropout .1\\
MHIM-MIL & Nystr\"om, dropout .1, input dropout .25\\
CIA-MIL & effect coefficient .2\\
CAR-MIL & effect and attention coefficients .2 each, cosine distance\\\bottomrule
\end{tabular}\end{table}%

\subsection{Component Ablation}
SOE accounts for most of the clean classification gain at fixed coefficients. CoCoMIL exceeded AEM by 1.126~pp in $\bar J$ (95\% CI $[0.447,1.688]$). The controlled comparison uses a scorer of width 128 and the same pooling during training and inference (\tabref{tab:ablation}). AEM uses Softmax with full-gradient entropy regularization. Appendix~\ref{app:F}.2 explains how the fixed-coefficient setting differs from AEM with CWA.
\begin{table}[!ht]
\centering\small
\setlength{\tabcolsep}{2pt}
\caption{%
Ablation of CAP and SOE with scorer width 128 and the same pooling during training and inference.
We report mean Macro-AUROC and Macro-F1 for each dataset and the equally weighted mean Joint score across datasets ($\bar J$).
CAP + Entropy combines CAP with full-gradient entropy regularization.
The best $\bar J$ is bold and the second-best value is underlined.
}\label{tab:ablation}
\begin{tabular*}{0.85\linewidth}{@{\extracolsep{\fill}}lcccc@{}}
\toprule
Model & PANDA & CAM17 & BRACS & $\bar J\uparrow$\\\midrule
Gated ABMIL (128) & .937/.695 & .876/.582 & .897/.672 & .77640\\
AEM & .953/.748 & .867/.622 & .883/.658 & .78831\\
CAP & .946/.721 & .869/.560 & .897/.672 & .77761\\
CAP + Entropy & .953/.749 & .868/.616 & .883/.658 & .78781\\
SOE & .954/.752 & .870/.638 & .887/.693 & \underline{.79907}\\
CoCoMIL (Ours) & .954/.754 & .870/.639 & .887/.693 & \textbf{.79957}\\
\bottomrule
\end{tabular*}
\end{table}

Switching from full-gradient entropy regularization to SOE improved $\bar J$ by 1.075~pp with Softmax and 1.176~pp with fixed CAP. Adding fixed CAP to SOE yielded a further 0.050~pp gain. The simultaneous intervals were $[0.135,1.797]$, $[0.229,1.929]$, and $[-0.030,0.131]$~pp, respectively, with Bonferroni correction over five secondary comparisons. The other two comparisons measured the effect of fixed CAP without entropy regularization and with full-gradient entropy regularization.

The gain from SOE also persisted after tuning the entropy coefficient. Selecting from five values per method on validation data yielded $\bar J=0.77986$ for Softmax with full-gradient entropy regularization and $0.79237$ for Softmax with SOE (\tabref{tab:tunedH}). To isolate the effect of pooling at inference, we applied each constraint to the same Softmax + SOE checkpoints (\tabref{tab:training}).
\begin{table}[!ht]
\caption{Inference-time pooling on shared Softmax + SOE checkpoints. Accuracy, CRA, and CBA are percentages. CRA and CBA use a 5\% unbounded score budget.}\label{tab:training}
\centering\small
\begin{tabular*}{0.8\textwidth}{@{\extracolsep{\fill}}lrrrr@{}}
\toprule
Pooling & $J$ & Accuracy & CRA & CBA\\\midrule
Softmax & \textbf{.79907} & 77.26 & 0.08 & 0.07\\
Fixed CAP & .79906 & 77.26 & 0.58 & 0.49\\
Weak CAP & .79591 & 76.99 & 5.39 & 4.58\\
Moderate CAP & .77927 & 75.41 & 15.65 & 12.54\\
Strong CAP & .72448 & 70.16 & \textbf{37.81} & \textbf{28.02}\\\bottomrule
\end{tabular*}
\end{table}%

\begin{samepage}
\paragraph{Uniform pooling.}
At $k=1$, both constraints give uniform weights and predictions are invariant to score changes. Replacing attention at inference on SOE checkpoints gave $\bar J=.58627$. We separately trained 15 mean-pooling models with cross-entropy, using the same features, adapter, linear head, splits, schedule, and validation $J$ selection (Appendix~\ref{app:F}.2). Moderate Coalition on SOE checkpoints reached $\bar J=.77927$ versus $.67690$ for trained Mean, a difference of 10.24~pp (paired 95\% CI $[6.86,13.16]$~pp). The gap ranged from 0.47~pp on PANDA to 22.36~pp on CAM17. Under unbounded score changes, trained Mean exceeded the attack upper bounds of moderate and strong Coalition for both accuracy and balanced accuracy on PANDA from one patch onward and on all three datasets at 5\%. On CAM17 at 0.5\%, strong Coalition certified higher values on both metrics.

\par\end{samepage}
\subsection{Training--Inference Cross-Evaluation}
With strong constraints and a 5\% budget, switching from Individual to Coalition at inference increased CRA by about 4.79~pp under either training condition (\tabref{tab:indH}). At a budget of five patches, neither condition showed a gain. We trained the two models at each strength with identical initialization, training order, and SOE coefficient. Each checkpoint was evaluated with both pooling rules.

\begin{table}[!ht]\centering\small
\caption{Cross-evaluation of independently trained models. CRA (\%) uses a 5\% unbounded score budget. The dagger marks the estimate that treats unfinished computations as uncertified. Counting all of them as successes would give 12.34\%.}\label{tab:indH}
\begin{tabular}{lllrr}\toprule
Strength & Training & Inference & Clean $J$ & CRA (\%)\\\midrule
Moderate & Individual & Individual & .76944 & 8.07\\
 & Individual & Coalition & .77457 & 12.27\\
 & Coalition & Individual & .76161 & 8.17\\
 & Coalition & Coalition & .76644 & 12.19$^{\dagger}$\\
\midrule
Strong & Individual & Individual & .75401 & 28.39\\
 & Individual & Coalition & .75118 & 33.19\\
 & Coalition & Individual & .75100 & 28.13\\
 & Coalition & Coalition & .75080 & 32.92\\
\bottomrule\end{tabular}\end{table}%

\subsection{Hyperparameter Sensitivity and Operating Points}\label{app:budgets}
\revised{At a 2~pp validation $J$-loss budget, Coalition achieves higher worst-case robust accuracy than Individual at comparable clean performance under unbounded score perturbations.}
\revised{We first compare training configurations selected on validation data (F.4, \tabref{tab:tunedH}), then vary inference-time constraints on fixed SOE checkpoints.}
\begin{table}[!ht]\centering
\caption{%
Test $J$ of validation-selected configurations.
AEM and SOE each compare five values of $\lambda_E$, and CAP without entropy compares four values of $\rho$.
The penultimate row searches all combinations of four constraint strengths and five entropy coefficients. The last row searches the five coefficients at moderate constraint strength.
}\label{tab:tunedH}
\begin{tabular}{lrrrr}\toprule
Method & PANDA & CAM17 & BRACS & Mean\\\midrule
AEM & .85127 & .71805 & .77026 & .77986\\
SOE & .85284 & .72499 & .79926 & .79237\\
CAP & .85236 & .71470 & .78991 & .78565\\
CoCoMIL & .85741 & .71250 & .78620 & .78537\\
CoCoMIL (Moderate) & .85632 & .67064 & .77237 & .76644\\
\bottomrule\end{tabular}\end{table}%

\paragraph{Post-hoc operating point selection.}

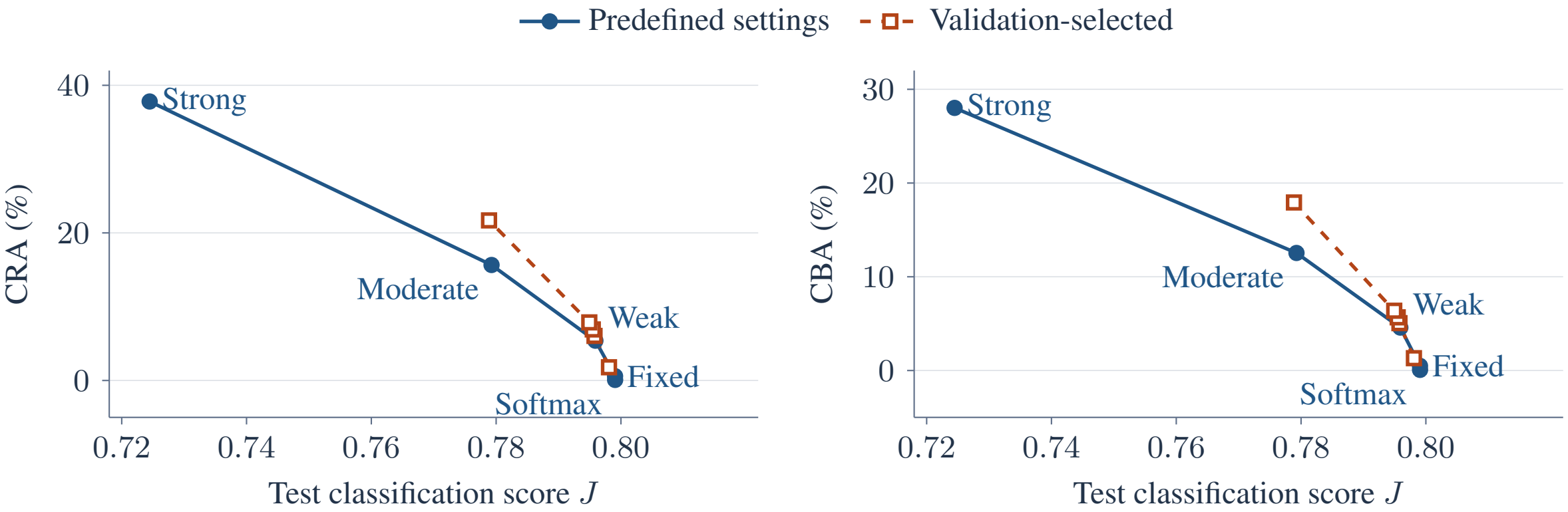
\begin{figure}[htbp]\centering
\begin{tikzpicture}
\newcommand{\tradepanel}[4]{%
\begin{axis}[twin,at={(#1cm,0)},xmin=.718,xmax=.822,ymin=-5,ymax=#3,
 xtick={.72,.74,.76,.78,.80},xticklabel style={/pgf/number format/fixed,/pgf/number format/precision=2,/pgf/number format/fixed zerofill},
 xlabel={Test classification score $J$},ylabel={#4 (\%)},legend columns=2,legend style={at={(1.14,1.06)},anchor=south}]
\addplot[bluecap,mark=*] table[x=joint,y=#2]{figures/data/fixed.dat};
\addplot[rust,dashed,mark=square*,mark options={solid,fill=white}] table[x=joint,y=#2]{figures/data/selected.dat};
\ifnum#1=0\legend{Predefined settings,Validation-selected}\fi
\pgfplotstableread{figures/data/fixed.dat}\fixedcoords
\foreach \idx/\pos/\lab in {0/north east/Softmax,1/west/Fixed,2/south west/Weak,3/north east/Moderate,4/west/Strong}{
 \pgfplotstablegetelem{\idx}{joint}\of\fixedcoords\edef\xx{\pgfplotsretval}
 \pgfplotstablegetelem{\idx}{#2}\of\fixedcoords\edef\yy{\pgfplotsretval}
 \edef\place{\noexpand\node[bluecap,font=\noexpand\footnotesize,anchor=\pos] at (axis cs:\xx,\yy) {\lab};}\place
}
\end{axis}}
\tradepanel{0}{cra}{42}{CRA}
\tradepanel{8}{cba}{32}{CBA}
\end{tikzpicture}
\caption{
Comparison of predefined Coalition constraints with those selected on validation data for each allowable classification loss, using shared SOE checkpoints.
The left panel shows CRA at the 5\% budget under unbounded perturbations and the right panel shows CBA.
Softmax is the unconstrained reference point.
The validation selection curve connects $J$ loss tolerances of 0.25, 0.5, 1, 2, and 5~pp in order.
}\label{fig:tradeH}
\end{figure}

We fixed 15 SOE checkpoints and independently selected inference settings for Coalition ($C$) and Individual ($I$).
For each method, we considered Softmax and four constraint strengths. Among candidates within the allowable validation $J$ loss relative to Softmax, we selected the one with the highest validation CRA under unbounded score perturbations with a 5\% budget.
Ties were broken in favor of higher $J$ and then weaker constraints.
Selection was performed per fold for PANDA and based on the mean across five seeds for CAM17 and BRACS.
We applied the same selections to the architecture-bounded threat without reselection on test data.
\figref{fig:tradeH} compares validation-selected Coalition settings with the fixed-strength settings.
\paragraph{Matched attention statistics.}
Matching ESS or TV reduced the CRA advantage of Coalition more under strong constraints than under moderate constraints.
Under the strong constraint, the 5\% CRA differences between Coalition and Individual were $+3.057,+0.546,+0.367$~pp for matched cap, ESS, and TV, respectively.
For these three strong-constraint comparisons, the Holm-adjusted $p$ values across the six comparisons at moderate and strong strengths were 0.00030, 0.07310, and 0.09570, respectively.
Under moderate constraints, Coalition had higher CRA than all three Individual controls.

Under the moderate constraint, Coalition's clean $J$ point estimates exceeded those of all three controls, but no noninferiority test was performed.
\paragraph{Matched validation loss budgets.}
The two methods achieved similar clean scores at a 2~pp validation budget. We give each dataset equal weight.
Budgets, losses, and differences are measured in pp, with differences computed as $C-I$.
Brackets indicate individual 95\% confidence intervals for each estimate.
$p_5$ and $p_{45}$ are Holm-corrected values across five budgets per metric and all 45 comparisons per threat, respectively (G.3).
\tabref{tab:matchedBudgets} reports the complete budget comparisons.
\begin{table}[!htbp]
\caption{Matched validation $J$-loss budgets for Coalition ($C$) and Individual ($I$). Budgets, losses, and differences ($C-I$) are in pp, with paired 95\% CIs in brackets. The correction families are defined in Appendix G.3.}
\label{tab:matchedBudgets}
\centering
\footnotesize
\setlength{\tabcolsep}{4pt}
\textbf{(a) Test $J$ loss from Softmax and runs meeting the budget}\\[2pt]
\begin{tabular}{rrrrrrrr}\toprule
Budget & Loss $C$ & Loss $I$ & Met $C$ & Met $I$ & $\Delta J$ [95\% CI] & $p_5$ & $p_{45}$\\\midrule
0.25 & 0.098 & 0.309 & 14/15 & 11/15 & $ +0.21\,[0.02,0.50]$ & .39173 & .94015\\
0.5 & 0.330 & 0.341 & 11/15 & 11/15 & $ +0.01\,[-0.03,0.05]$ & 1.00000 & 1.00000\\
1 & 0.358 & 0.341 & 13/15 & 13/15 & $ -0.02\,[-0.04,0.01]$ & .78116 & 1.00000\\
2 & 0.414 & 0.397 & 15/15 & 15/15 & $ -0.02\,[-0.05,0.01]$ & .78116 & 1.00000\\
5 & 2.020 & 1.970 & 14/15 & 14/15 & $ -0.05\,[-0.42,0.42]$ & 1.00000 & 1.00000\\
\bottomrule\end{tabular}\par\medskip
\textbf{(b) Differences in certified robust and balanced accuracy}\\[2pt]
\begin{tabular}{lrrrrrrr}\toprule
Threat & Budget & $\Delta\mathrm{CRA}$ [95\% CI] & $p_5$ & $p_{45}$ & $\Delta\mathrm{CBA}$ [95\% CI] & $p_5$ & $p_{45}$\\\midrule
Unbounded & 0.25 & $ -2.11\,[-3.98,-0.54]$ & .02020 & .27359 & $ -2.07\,[-4.54,-0.58]$ & .05470 & .76576\\
 & 0.5 & $ +1.37\,[0.60,2.43]$ & .02020 & .20199 & $ +1.10\,[0.45,2.16]$ & .04510 & .36078\\
 & 1 & $ +2.24\,[1.48,3.31]$ & .00150 & .01350 & $ +1.72\,[1.07,2.78]$ & .00780 & .06240\\
 & 2 & $ +2.46\,[1.70,3.52]$ & .00120 & .00870 & $ +1.88\,[1.24,2.95]$ & .00560 & .03640\\
 & 5 & $ +4.51\,[2.77,6.44]$ & .00050 & .00310 & $ +3.92\,[2.38,5.50]$ & .00025 & .00225\\
\midrule
Arch.-bounded & 0.25 & $ -0.27\,[-1.57,0.78]$ & .66052 & 1.00000 & $ -0.39\,[-2.06,0.55]$ & .53402 & 1.00000\\
 & 0.5 & $ +1.30\,[0.49,2.38]$ & .02790 & .32083 & $ +1.03\,[0.36,2.12]$ & .06150 & .64572\\
 & 1 & $ +2.18\,[1.37,3.28]$ & .00225 & .02025 & $ +1.66\,[0.98,2.74]$ & .01230 & .09840\\
 & 2 & $ +2.40\,[1.59,3.49]$ & .00120 & .00900 & $ +1.82\,[1.15,2.91]$ & .00780 & .05070\\
 & 5 & $ +3.91\,[2.29,5.54]$ & .00025 & .00225 & $ +3.37\,[1.98,4.70]$ & .00025 & .00225\\
\bottomrule\end{tabular}\par\medskip
\textbf{(c) Bounds on the difference in worst-case robust accuracy}\\[2pt]
\begin{tabular}{lrrrrrrr}\toprule
Threat & Budget & $L_C-U_I$ [95\% CI] & $p_5$ & $p_{45}$ & $U_C-L_I$ [95\% CI] & $p_5$ & $p_{45}$\\\midrule
Unbounded & 0.25 & $ -2.45\,[-4.30,-0.88]$ & .01975 & .11129 & $ -0.35\,[-1.99,1.10]$ & .65272 & 1.00000\\
 & 0.5 & $ +0.81\,[0.07,1.88]$ & .14049 & .91320 & $ +3.70\,[2.50,5.01]$ & .00025 & .00225\\
 & 1 & $ +1.69\,[0.94,2.76]$ & .01975 & .09085 & $ +4.93\,[3.73,6.24]$ & .00025 & .00225\\
 & 2 & $ +1.65\,[0.90,2.72]$ & .01975 & .09085 & $ +5.43\,[4.22,6.74]$ & .00025 & .00225\\
 & 5 & $ +1.18\,[-0.63,3.12]$ & .20849 & 1.00000 & $ +9.87\,[7.61,12.28]$ & .00025 & .00225\\
\midrule
Arch.-bounded & 0.25 & $ -1.31\,[-2.45,-0.42]$ & .07400 & .32558 & $ +0.96\,[-0.41,2.15]$ & .14149 & 1.00000\\
 & 0.5 & $ +0.04\,[-0.83,1.21]$ & 1.00000 & 1.00000 & $ +3.94\,[2.75,5.28]$ & .00025 & .00225\\
 & 1 & $ +0.93\,[0.05,2.10]$ & .27599 & 1.00000 & $ +5.17\,[3.97,6.50]$ & .00025 & .00225\\
 & 2 & $ +0.89\,[0.01,2.06]$ & .27599 & 1.00000 & $ +5.68\,[4.47,7.01]$ & .00025 & .00225\\
 & 5 & $ +0.16\,[-1.36,1.72]$ & 1.00000 & 1.00000 & $ +9.20\,[7.02,11.42]$ & .00025 & .00225\\
\bottomrule\end{tabular}
\end{table}

The 2~pp budget was the only one for which both methods met the test $J$-loss limit in all 15 runs.
Mean test $J$ losses were 0.414~pp for $C$ and 0.397~pp for $I$.
The test Joint scores differed by just 0.017~pp.
At the 2~pp budget, Individual and Coalition had test $\bar J$ of 0.79510 and 0.79493, CRA at the 5\% budget under unbounded perturbations of 5.41\% and 7.87\%, and attack-based upper bounds of 6.22\% and 10.84\%, respectively.
On the evaluated samples, the worst-case robust accuracy difference lay in $[+1.65,+5.43]$~pp. The CRA difference was significant under both Holm corrections.
At 0.25~pp, the mean loss for $I$ exceeded the budget, and the unbounded CRA of $C$ was 2.11~pp lower.
On the fixed sample, the interval bounding the worst-case robust accuracy difference $C-I$ is $[-2.45,-0.35]$~pp, establishing a negative difference for that sample, although the individual 95\% CI for the upper bound on the difference, $[-1.99,1.10]$~pp, includes zero.
At 0.5~pp, the mean loss on BRACS exceeded the budget for both methods.
Selection under the same validation budget alone cannot establish equivalence in test $J$.

Under unbounded score perturbations, the lower bound on Coalition's robust accuracy advantage was 1.69~pp at a 1~pp validation budget and 1.65~pp at 2~pp.
For both budgets the lower bound was significant after Holm correction across five budgets ($p_5=0.01975$), but not across all 45 comparisons ($p_{45}=0.09085$).
At 5~pp, the CRA difference was largest, but the confidence interval for the lower bound included zero.
Under the architecture-bounded threat, no budget yielded a significantly positive lower bound under both corrections.
For the two weaker constraints, the 5\% search used only a subset of successful attacks from other budgets and threats. This can leave $U$ above the tightest available upper bound.
\subsection{Applicability across MIL Training Methods}
We define the inference effect for each training method $M$ as $\Delta_M=\mathrm{CRA}_{C,M}-\mathrm{CRA}_{I,M}$.
In \tabref{tab:transferH}(b), the two pooling methods share the same checkpoint and individual cap.
Gated ABMIL here is the control with hidden dimension 128, distinct from the benchmark model with hidden dimension 256 in \tabref{tab:modelSettingsH}.
\par
\begin{table}[!ht]\centering
\caption{%
Effect of varying inference-time constraints on fixed trained models.
(a) Each Coalition cell reports test $J$ / CRA / CBA under unbounded score perturbations with a 5\% budget, with CRA and CBA in percent.
(b) CRA (\%) of Individual (I) and Coalition (C) with the same $k$ under unbounded score perturbations with a 5\% budget, and the difference $\Delta=C-I$ (pp).
Gated ABMIL uses width 128.
}\label{tab:transferH}
\small\begin{tabular}{lcccc}\toprule
(a) Train & Fixed & Weak & Moderate & Strong\\\midrule
ABMIL & .7677 / 10.72 / 7.25 & .7243 / 20.58 / 14.80 & .6900 / 27.60 / 19.82 & .6064 / 40.68 / 27.93\\
Gated ABMIL (128) & .7762 / 9.46 / 6.35 & .7458 / 15.36 / 11.36 & .7182 / 22.09 / 16.96 & .6265 / 35.15 / 26.03\\
AEM & .7884 / 0.92 / 0.77 & .7810 / 6.21 / 5.10 & .7626 / 16.49 / 13.44 & .7186 / 35.79 / 27.46\\
SOE & .7991 / 0.58 / 0.49 & .7959 / 5.39 / 4.58 & .7793 / 15.65 / 12.54 & .7245 / 37.81 / 28.02\\
\bottomrule\end{tabular}\par\medskip
\begin{tabular*}{.9\linewidth}{@{\extracolsep{\fill}}lrrrrrr@{}}\toprule
(b) Train & \multicolumn{3}{c}{Moderate} & \multicolumn{3}{c}{Strong}\\
\cmidrule(lr){2-4}\cmidrule(lr){5-7}
& I & C & $\Delta$ & I & C & $\Delta$\\\midrule
ABMIL & 24.42 & 27.60 & +3.185 & 38.96 & 40.68 & +1.723\\
Gated ABMIL (128) & 17.94 & 22.09 & +4.147 & 34.10 & 35.15 & +1.050\\
AEM & 10.13 & 16.49 & +6.362 & 33.46 & 35.79 & +2.327\\
SOE & 9.88 & 15.65 & +5.772 & 34.75 & 37.81 & +3.057\\
\bottomrule\end{tabular*}\end{table}%

\par
Under the moderate constraint, Coalition had a higher CRA than Individual with the same individual cap for all four training methods.
Thus, the effect of set constraints was observed across training methods.
The largest difference was observed for AEM ($+6.362$~pp), and the smallest for ABMIL ($+3.185$~pp).
The strong constraint increased Coalition's CRA for all four training methods, but the additional gains over Individual at the same strength were smaller than under the moderate constraint.

Among predictions certified to remain correct for ABMIL under the strong constraint, the proportions in the lowest-grade or negative categories were 79.91\% for PANDA (ISUP 0), 96.45\% for CAM17 (Negative), and 81.38\% for BRACS (benign tissue group, BT).
Among CAM17 ITC and micrometastasis evaluations correctly classified by both pooling methods, no cases were certified for any of the four training methods under either moderate or strong constraints.
For ABMIL under the strong constraint, the conditional proportion for micrometastasis is undefined because no slides were correctly classified by both pooling methods.

\paragraph{Interaction between Training and Pooling.}
Under the strong constraint, $\Delta_{\rm AEM}-\Delta_{\rm Gated}$ and $\Delta_{\rm SOE}-\Delta_{\rm Gated}$ were $+1.28$ and $+2.01$~pp, respectively.
Both Holm-adjusted $p$ values were 0.0012, with correction across six tests (three pairs of training methods at each of two strengths).
At the same strength, $\Delta_{\rm SOE}-\Delta_{\rm AEM}$ was $+0.73$~pp ($p=0.1076$), making it difficult to establish an additional effect specific to SOE.

\begingroup\revmark
\subsection{\revmark Envelope Shape and Class-Specific Coverage}\label{app:envelopes}
\paragraph{Holding the individual cap fixed.}
The envelope shape affects which classes receive certificates even at similar clean accuracy. We evaluated five envelopes on the same 12,050 slide--checkpoint pairs, matching $F(1)=k/N$ within each pair. All results below use unbounded score changes at a nominal 5\% budget. With $c=k/N$ and $1<k<N$, the exponential envelope is $(1-e^{-rj})/(1-e^{-rN})$, with $r>0$ chosen numerically to give $F(1)=c$. The power law is $(j/N)^{-\log c/\log N}$. The piecewise-linear envelope follows $jc$ to $j_0=\lceil N/(2k)\rceil$, then joins $(j_0,j_0c)$ to $(N,1)$ by a straight line. At $k=1$ or $k=N$ all five envelopes coincide.

Positive CRA uses all evaluations with a nonzero label as the denominator within each run. These labels are ISUP 1--5 on PANDA, ITC, micro- and macrometastasis on CAM17, and atypical and malignant on BRACS. We average over runs within datasets and then equally across datasets.
\begin{table}[!htbp]\centering
\revmark
\caption{\revmark Envelope comparison at matched individual caps on shared SOE checkpoints.}\label{tab:envelopes}
\begin{tabular}{lrrrrr}
\toprule
Envelope & $\bar J$ & CRA (\%) & CBA (\%) & Attack upper (\%) & Positive CRA (\%)\\
\midrule
Individual & .77536 & 9.88 & 8.12 & 11.07 & 4.50\\
Hypergeometric & .77927 & 15.65 & 12.54 & 19.97 & 7.98\\
Exponential & .77922 & 15.88 & 12.69 & 20.61 & 8.07\\
Piecewise linear & .77911 & 19.20 & 12.91 & 20.17 & 2.83\\
Power law & .67894 & 45.59 & 32.60 & 49.72 & 17.39\\
\bottomrule
\end{tabular}
\end{table}
The piecewise-linear envelope increased mean CRA by 3.55~pp over the hypergeometric envelope, while positive-class CRA fell by 5.15~pp. CRA changed by $-1.95$~pp on PANDA, $+17.90$~pp on CAM17, and $-5.29$~pp on BRACS. On CAM17, the piecewise-linear envelope retained all 66 certificates and added 179, all for the Negative class. CBA increased by only 0.37~pp on average. The power-law envelope achieved the highest CRA at a cost of 10.03~pp in $\bar J$ relative to the hypergeometric envelope.

\paragraph{Robust accuracy and a common validation budget.}
At matched individual caps, verified separations favored both the hypergeometric and piecewise-linear envelopes on different slides. Among evaluations that both envelopes classified correctly before perturbation, the hypergeometric envelope certified the prediction and a valid attack overturned the piecewise-linear prediction in 241 evaluations (211 unique slides). The reverse occurred in 150 evaluations (79 unique slides). The two sets of slides were disjoint. \revtext{Proposition~\ref{prop:bidirectional} establishes the analogous result for Individual and Coalition.}

The robust accuracy intervals overlap at matched individual caps and at a 2~pp validation budget. By Eq.~\eqref{eq:gap}, the worst-case robust accuracy difference (piecewise linear minus hypergeometric) lies in $[-0.77,4.52]$~pp on the evaluated samples. With each envelope selected to maximize validation CRA within the 2~pp $J$-loss budget, the interval was $[-1.72,1.62]$~pp. Both envelopes kept the test $J$ loss within 2~pp in all 15 runs. Mean test $\bar J$ losses were 0.409~pp for piecewise linear and 0.414~pp for hypergeometric. \tabref{tab:envelope-budgets} gives the 2~pp operating points.

The relative robustness of the two envelopes depended on the validation budget. At 0.5 and 1~pp, the piecewise-linear envelope had higher CRA (6.76\% vs.\ 6.04\% and 7.60\% vs.\ 6.92\%), but the robust accuracy intervals overlapped. At 5~pp, the hypergeometric CRA of 21.69\% exceeded the piecewise-linear attack-based upper bound of 21.34\% (CRA 19.44\%).

For each budget, we considered Softmax and the four constraint strengths in Appendix~\ref{app:H}.4. We selected settings separately for each PANDA fold. For CAM17 and BRACS, we used the mean across seeds within each dataset. Softmax was always eligible. Ties in validation CRA favored higher $J$, then the weaker constraint.

The upper bounds for Individual and moderate hypergeometric pooling include valid attacks from smaller budgets. For the three additional envelopes we used Appendix~\ref{app:E}.6 with the corresponding projection, checking the support, feasibility, and prediction change for all 50,783 successful attacks.

\revtext{Using only direct searches at 5\% for all five envelopes gives a difference interval of $[-0.87,4.52]$~pp for piecewise linear minus hypergeometric. The hypergeometric advantage over Individual remains at least 4.57~pp.}

\begin{table}[H]\centering\small
\revmark
\caption{Test performance at a 2~pp validation $J$-loss budget. Loss is the test $\bar J$ decrease relative to Softmax in pp. CRA and the attack-based upper bound delimit the robust accuracy interval.}
\label{tab:envelope-budgets}
\begin{tabular}{lrrrrr}\toprule
Envelope & Loss (pp) & CRA (\%) & Upper (\%) & CBA (\%) & Positive CRA (\%)\\
\midrule
Individual & 0.40 & 5.41 & 6.22 & 4.50 & 0.98\\
Hypergeometric & 0.41 & 7.87 & 10.84 & 6.38 & 2.04\\
Exponential & 0.42 & 8.12 & 11.22 & 6.57 & 2.25\\
Piecewise linear & 0.41 & 9.12 & 9.50 & 7.80 & 2.23\\
Power law & 0.30 & 10.25 & 18.12 & 8.25 & 3.53\\
\bottomrule
\end{tabular}
\end{table}
\endgroup

\section{Certificate Tightness and Computational Cost}\label{app:I}
We examine how the perturbation budget and score range affect the tightness of the robust accuracy bounds.
We hold pooling and clean predictions fixed within each checkpoint when comparing certificates.
We also measure certification time on real WSIs and synthetic bags.
\subsection{Robustness across Perturbation Budgets}
\begin{figure}[htbp]
\centering\begin{tikzpicture}
\newcommand{\budpanel}[3]{%
\begin{semilogxaxis}[paper,at={(#1cm,0)},width=3.03cm,height=2.55cm,
xmin=.075,xmax=6.5,ymin=0,ymax=75,xtick={.1,.5,1,5},xticklabels={.1,.5,1,5},
ytick={0,20,40,60},minor x tick num=0,title={\textbf{#3}},
legend columns=2,legend style={at={(1.12,1.31)},anchor=south}]
\addplot[rust,dashed,mark=square*,mark options={solid,fill=white}] table[x=p,y=i#2]{figures/data/budgets.dat};
\addplot[tealcap,mark=*] table[x=p,y=c#2]{figures/data/budgets.dat};
\ifnum#2=3\legend{Individual,Coalition}\fi
\end{semilogxaxis}}
\budpanel{0}{3}{Moderate}\budpanel{3.78}{4}{Strong}
\node[rotate=90,font=\footnotesize] at (-.84,1.27){CRA (\%)};
\node[font=\footnotesize] at (3.4,-.75){Patch perturbation budget (\%, log scale)};
\end{tikzpicture}
\caption{
Certified robust accuracy across score perturbation budgets on shared SOE checkpoints, with matching $k$ for Individual and Coalition at each constraint strength.
Under the moderate constraint, the CRA difference between Coalition and Individual increased from 0.59~pp at the 0.1\% budget to 5.77~pp at the 5\% budget.
}\label{fig:budgets}
\end{figure}
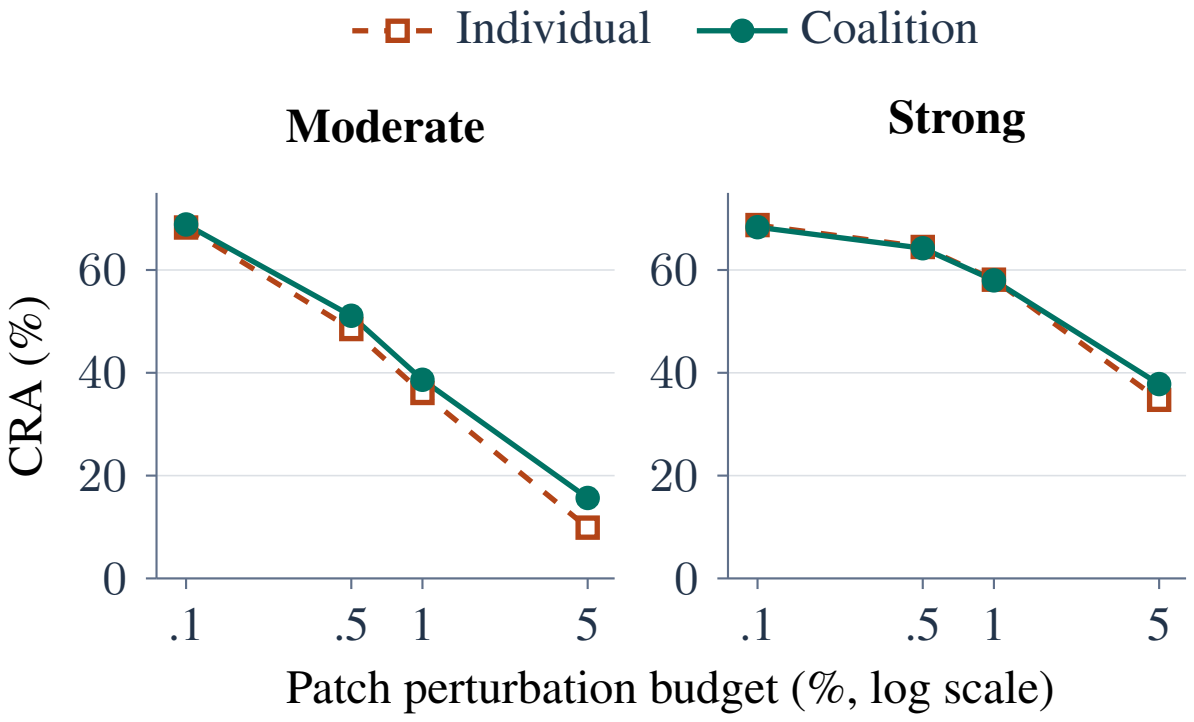

\tabref{tab:curveI} gives CRA and CBA across budgets under unbounded score perturbations, and \figref{fig:budgets} shows how CRA varies with the proportion of modifiable patches.
\tabref{tab:rangeI} compares intervals of standard and class-balanced robust accuracy at the 5\% budget, including conditions restricting score changes.
\begin{table}[H]\centering
\caption{%
Certified robustness of SOE-trained models under unbounded score perturbations across budgets.
Each cell reports CRA and CBA (\%).
Individual is evaluated with matched individual caps.
}\label{tab:curveI}
\begin{tabular}{lrrrr}\toprule
Budget & \multicolumn{2}{c}{Moderate} & \multicolumn{2}{c}{Strong}\\
 & Individual & Coalition & Individual & Coalition\\\midrule
1 patch & 72.71 / 63.23 & 72.71 / 63.29 & 69.63 / 59.39 & 69.08 / 58.55\\
5 patches & 63.33 / 52.85 & 63.93 / 53.59 & 66.28 / 55.37 & 65.72 / 54.54\\
0.1\% & 68.27 / 58.55 & 68.86 / 59.22 & 68.74 / 57.83 & 68.33 / 57.15\\
0.5\% & 48.51 / 40.89 & 51.10 / 42.74 & 64.48 / 53.21 & 64.23 / 52.91\\
1\% & 36.08 / 30.26 & 38.64 / 31.87 & 58.12 / 47.64 & 57.98 / 47.21\\
5\% & 9.88 / 8.12 & 15.65 / 12.54 & 34.75 / 26.08 & 37.81 / 28.02\\
\bottomrule\end{tabular}\end{table}%

\begin{table}[H]\centering
\caption{%
Worst-case robust accuracy / class-balanced robust accuracy (\%) of SOE-trained models at the 5\% budget.
Each interval extends from the certified lower bound to the attack-based upper bound.
The observed endpoints of the unbounded Softmax row coincide. For bounded perturbations, Eq.~\eqref{eq:sign} gives exact Softmax decisions.
Replacement ranges are unbounded, architecture-bounded, or determined by training-score quantiles.
}\label{tab:rangeI}
\small\begin{tabular}{lccc}\toprule
Threat & Coalition (Moderate) & Coalition (Strong) & Softmax\\\midrule
Unbounded & [15.65, 19.97] / [12.54, 15.65] & [37.81, 42.63] / [28.02, 32.70] & 0.08 / 0.07\\
Architecture-bounded & [17.02, 21.26] / [13.98, 17.06] & [38.37, 43.24] / [28.63, 33.36] & 4.71 / 4.33\\
Training-quantile range & [22.44, 26.89] / [20.12, 23.35] & [41.19, 46.68] / [31.71, 37.03] & 16.28 / 15.70\\
$0.5\sigma$ & [63.12, 70.57] / [52.85, 60.97] & [57.80, 67.29] / [45.80, 56.49] & 69.90 / 60.74\\
$1\sigma$ & [54.72, 65.09] / [43.72, 55.14] & [51.48, 64.59] / [39.54, 53.57] & 62.04 / 52.02\\
$2\sigma$ & [40.93, 52.94] / [31.22, 43.51] & [45.00, 58.81] / [34.13, 48.35] & 46.59 / 36.75\\
$4\sigma$ & [26.60, 35.39] / [21.29, 28.86] & [41.17, 50.45] / [31.74, 40.90] & 26.12 / 21.08\\
\bottomrule\end{tabular}\end{table}%

Under the moderate constraint, the CRA differences between Coalition and Individual with a matched individual cap were 2.59, 2.56, and 5.77~pp at budgets of 0.5\%, 1\%, and 5\%, respectively, based on displayed values.
Under the strong constraint, the differences at the same budgets were $-0.25$, $-0.14$, and $+3.06$~pp, respectively.
Certification gains from set constraints can become more pronounced as the perturbation budget increases and were not consistently observed at small budgets under the strong constraint.

\paragraph{Unresolved cases.}
The SOE robustness evaluation applied nine inference settings (Softmax and three Individual controls plus Coalition at each of two strengths), six budgets (one patch, five patches, 0.1, 0.5, 1, and 5\%), and seven threats (unbounded, architecture-bounded, training-quantile, and four additive threats) to 12,050 evaluations.
\revtext{Across all 4,554,900 decisions, no verified attack contradicted a certificate, and the decisions respected the nesting of the threat sets.}
\begingroup\revmark
An unresolved case can arise even when certification runs to completion. At $2\sigma$ and a 5\% budget, the four moderate settings had 8,477 unresolved evaluations despite completing all certification computations. Across all settings, 219,213 evaluations remained unresolved and contributed only to $U$. Of the 12,474 evaluations that reached a computational limit during certification, 8,526 remained unresolved after refinement and attack search.
\endgroup

\subsection{Tightness of Attack-Based Upper Bounds}
\begingroup\revmark
Searching for attacks against each competing class tightened the upper bounds across all four moderate settings. Under unbounded perturbations with a 5\% budget, adding score increases and decreases for each competing class yielded 358, 420, 429, and 556 additional verified reversals for matched-cap, ESS-matched, TV-matched Individual, and Coalition, respectively. These counts include repeated evaluations across seeds.

For matched-cap Individual, the upper bound fell from 14.03\% to 11.07\%. With Coalition's certified lower bound fixed at 15.65\%, the lower bound on the robust accuracy advantage rose from 1.62 to 4.58~pp.
\endgroup
The gap between the certified lower bound and the attack-based upper bound for moderate Coalition is 4.32~pp under the unbounded threat and 12.01~pp at $2\sigma$.
\paragraph{Paired Robustness Separation.}
In a verified separation, both methods correctly classify the clean slide, one certifies its prediction, and a valid attack overturns the other.
Since the same slide can meet the condition across multiple seeds, \tabref{tab:separationI} also provides counts of unique slides.
Across the six comparisons, every verified separation favored Coalition.
Unresolved cases may still favor Individual.
\begin{table}[htbp]\centering
\caption{%
Counts of slide--checkpoint evaluations and unique slides on which both methods predict correctly before perturbation, moderate Coalition certifies the prediction, and a valid attack changes the Individual prediction (5\% budget).
Overlap among the three comparison groups is allowed.
}\label{tab:separationI}
\begin{tabular}{lrrr}\toprule
Range & Matched cap & Matched ESS & Matched TV\\\midrule
Unbounded & 339 / 304 & 233 / 202 & 193 / 167\\
Architecture-bounded & 329 / 307 & 223 / 204 & 186 / 170\\\bottomrule
\end{tabular}\end{table}%

\begingroup\revmark
\paragraph{Clean agreement under matched caps.}
Clean attention weights, logits, and true-class margins agreed within $10^{-8}$ in 94.69\% of verified matched-cap separations under unbounded perturbations and 94.22\% under architecture-bounded perturbations. The PANDA example in \figref{fig:example} is among the 321 unbounded cases with clean agreement.

The 668 separations span 311 unique slides across threats and seeds. We applied each attack to both pooling rules with shared evidence. Under unbounded perturbations, the median minimum true-class margin after attack was $-0.715$ for Individual and $+1.150$ for Coalition.
\begin{table}[!htbp]\centering
\revmark
\caption{\revmark Matched-cap separations at a nominal 5\% budget.}\label{tab:clean-separation}
\begin{tabular}{lrr}
\toprule
Quantity & Unbounded & Architecture-bounded\\
\midrule
Verified separations (evaluations) & 339 & 329\\
Unique slides among these evaluations & 304 & 307\\
Clean agreement among separations & 321/339 (94.69\%) & 310/329 (94.22\%)\\
Original softmax feasible among separations & 301 & 290\\
Separations among clean-agreeing, jointly correct pairs & 321/6,939 (4.63\%) & 310/6,939 (4.47\%)\\
\bottomrule
\end{tabular}
\end{table}
For \tabref{tab:clean-separation}, we matched evaluations by dataset, fold or seed, and slide ID. For clean agreement we required all four differences to be at most $10^{-8}$: the attention $\ell_\infty$ distance and TV, the logit $\ell_\infty$ distance, and the maximum absolute difference in true-class margins over competitors. The agreement counts were unchanged at $10^{-12}$. We screened the original Softmax by its largest excess over $F_C(j)$ for $1\le j<N$, treating values within $16N$ times FP64 machine epsilon of zero as boundary cases. None of the separations fell in this band. In each threat, 20 clean-agreeing evaluations had infeasible Softmax weights, but the Individual projection capped exactly one weight and satisfied all Coalition constraints (Appendix~\ref{app:A}.2). The two threats shared these 20 evaluations, representing 15 distinct slides. Their maximum clean TV distance between projections was $1.23\times10^{-14}$. The last row of \tabref{tab:clean-separation} uses all jointly correct evaluations with clean agreement as its denominator. Additional separations may remain unresolved.
\begin{figure}[!htbp]\centering
\input{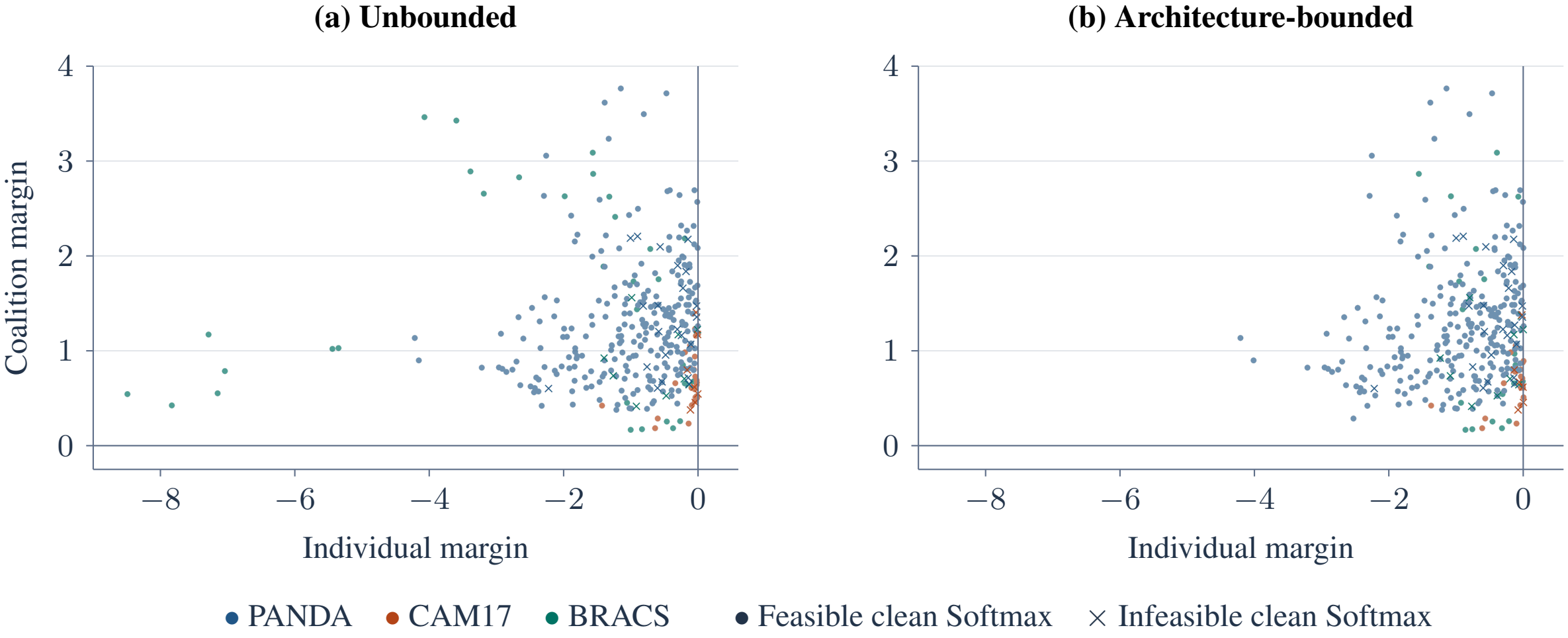}
\caption{\revmark Minimum true-class margins under the same score perturbation for matched-cap Individual and Coalition. Each point is a slide--checkpoint evaluation selected because both methods were initially correct, Coalition certified the prediction, and the attack overturned Individual. The panels show 339 unbounded and 329 architecture-bounded evaluations at the 5\% budget. Marker shape indicates whether the clean Softmax weights satisfied the Coalition constraints.}
\label{fig:cross-attack}
\end{figure}

\paragraph{Constraint violations under shared attacks.}
In all 668 paired evaluations, the attack drove Individual's minimum true-class margin below zero while Coalition's remained positive (\figref{fig:cross-attack}). By \revtext{Proposition~\ref{prop:projection-equivalence}}, the difference in predictions implies that Individual violated a Coalition constraint. The largest excess over $F_C$ in descending score order matched the TV distance between projections to within $3.15\times10^{-14}$. Coalition's largest excess was at most $1.68\times10^{-14}$, below the $10^{-8}$ tolerance. For all 668 attacks, the class-pair inequality in Appendix~\ref{app:A}.2 held for Individual's highest-scoring competitor after perturbation.

\begin{table}[!htbp]\centering\small
\revmark
\caption{\revmark Individual's maximum excess mass $V$ over the Coalition envelope after a shared attack. The rank $j$ is the first maximizing prefix size. Spearman correlation relates $V$ to the difference in attacked minimum true-class margins, Coalition minus Individual. Intervals are paired cluster-bootstrap 95\% CIs.}
\label{tab:attack-excess}
\begin{tabular}{lrrrrl}
\toprule
Threat & Median $V$ & Max. $V$ & Median $j$ & $j=m$ & Spearman $\rho$ [95\% CI]\\
\midrule
Unbounded & 0.1621 & 0.3594 & 28 & 306/339 (90.3\%) & $0.349\ [0.160,0.528]$\\
Architecture-bounded & 0.1467 & 0.3471 & 27 & 298/329 (90.6\%) & $0.342\ [0.152,0.516]$\\
\bottomrule
\end{tabular}
\end{table}

The maximum excess mass usually occurred at $j=m$ (\tabref{tab:attack-excess}). This identifies the size of the maximizing subset, whose membership depends on the perturbed scores. Larger violations were associated with larger margin differences in both threats (Holm-adjusted $p=0.0021$ and $0.0008$, respectively). The association was positive on PANDA and CAM17, whereas the BRACS confidence intervals included zero. These correlations describe the selected separations.

\paragraph{Correlates of certification.}
Only on PANDA was the gap $F_I(m)-F_C(m)$ consistently larger for Coalition-only certificates than for jointly certified predictions across all three bag-size strata. At 5\% under unbounded changes, both methods certified 849 correct predictions and only Coalition certified another 458. Individual alone certified none. Neither method certified a correct prediction in the remaining 10,743 evaluations. Both models were initially correct in all 458 Coalition-only cases. Attacks overturned Individual in 339 of these cases, leaving 119 unresolved.

The pooled standardized mean difference between Coalition-only and jointly certified cases decreased from 1.167 (95\% CI $[1.002,1.347]$) to 0.998 $[0.862,1.163]$ after stratification by dataset and bag-size tertile. The stratified difference was 1.109 $[0.971,1.261]$ on PANDA, $-0.355$ $[-1.047,0.161]$ on CAM17, and 0.862 $[-0.227,2.422]$ on BRACS. At a fixed budget, the gap depends only on $(N,k)$. It was therefore identical within each shared $(N,k)$ group across 306 evaluations.

We weighted the within-stratum differences in means and the group variances by $n_1n_2/(n_1+n_2)$ for group sizes $n_1,n_2$. We divided the weighted mean difference by the square root of the average weighted variance. The stratified intervals are exploratory because only 14,104 of 20,000 paired bootstrap replicates were valid overall (PANDA 20,000, CAM17 18,615, BRACS 15,150). We excluded replicates with fewer than two observations in either group or zero pooled variance in any required stratum (Appendix~\ref{app:G}.3).

\endgroup

\subsection{Tightness of Bounded Certificates}
Under $2\sigma$ additive perturbations and a 5\% budget, CRA using common finite logit and Sparse Prefix upper bounds was 16.81\% for Softmax and 25.48\% for moderate Coalition.
Softmax CRA was 42.51\% with finite prefix optimization and 46.59\% with exact robustness decisions.
For Coalition, CRA increased to 25.50\% when architecture-bounded certificates were included, to 38.98\% with Hull, and to 40.93\% with Tangent.
For Coalition, the attack-based upper bound is 52.94\%, so the interval between the certified lower and attack-based upper bounds contains the exact robust accuracy of Softmax.

\begin{table}[!ht]
\caption{%
Certificate tightness under moderate constraints, $2\sigma$ additive perturbations and a 5\% budget.
The baseline uses Combined, Sparse Prefix, the finite-logit mass bound in E.5, and certificates obtained under the broader architecture-bounded threat.
We report CRA after successively adding Convex Hull and Tangent, along with the attack-based upper bound $U$ (all in percent).
}\label{tab:boundedCertI}
\centering\small
\begin{tabular*}{0.8\textwidth}{@{\extracolsep{\fill}}lrrrr@{}}
\toprule
Pooling & Baseline & \shortstack{+Convex\\Hull} & +Tangent & $U$\\\midrule
Matched cap & 22.71 & 38.58 & 40.57 & 52.02\\
Matched ESS & 23.28 & 38.65 & 40.74 & 52.50\\
Matched TV & 23.74 & 38.73 & 40.73 & 52.76\\
Coalition & 25.50 & 38.98 & 40.93 & 52.94\\\bottomrule
\end{tabular*}
\end{table}%

\begin{samepage}
The CRA difference between moderate Coalition and matched-cap Individual decreased from $+2.78$ to $+0.37$~pp (final individual 95\% CI $[-0.29,1.04]$~pp).
The interval for the worst-case robust accuracy difference obtained from Eq.~\eqref{eq:gap} and the unrounded values in Table~\ref{tab:boundedCertI} is $[-11.09,12.37]$~pp, leaving the ordering unresolved.
\par\end{samepage}

\subsection{Robust Accuracy across Score Ranges}
Under the architecture-bounded output range in \figref{fig:ranges}, the exact worst-case robust accuracy for Softmax was 4.71\%, and the certified lower bounds for moderate and strong Coalition were 17.02\% and 38.37\%, respectively.
Under the training-quantile range, the certified lower bounds for moderate and strong Coalition (22.44\%, 41.19\%) also exceeded the worst-case robust accuracy of Softmax (16.28\%).
The lower bounds on the worst-case robust accuracy difference for moderate Coalition relative to Softmax in the two conditions were $+12.30$ and $+6.16$~pp, respectively, using unrounded values.
The Holm-adjusted $p$ value for the lower bound on the difference relative to Softmax was $p=0.00060$ in all four comparisons across the two threats and two constraint strengths.
At $4\sigma$, the lower bound on the difference for moderate Coalition was $+0.48$~pp, with a 95\% CI of $[-1.51,2.58]$~pp (Holm $p=0.6443$).

At $0.5\sigma$, the exact robust accuracy of Softmax (69.90\%) exceeded the Coalition attack-based upper bound of 67.29\% under the strong constraint.
The upper bound on the difference was $-2.61$~pp (individual 95\% CI $[-5.29,-0.17]$~pp).
The individual CI excludes zero, but the Holm-adjusted $p$ value across 12 comparisons is 0.0923.
Unperturbed accuracies were also 77.26\% and 70.16\%, respectively, making it difficult to attribute this difference solely to score sensitivity.
At $1\sigma$ and $2\sigma$, the intervals overlapped at both strengths.
\subsection{Computational Efficiency}
\begin{table}[htbp]\centering
\caption{%
Runtime of Coalition certification for unbounded score perturbations with a 5\% budget.
Mean, median, and P95 are in milliseconds, and maximum is in seconds.
The exhaustive search column counts full split searches, and RSS denotes peak resident memory per worker (MiB).
}\label{tab:timingI}
\small\begin{tabular}{llrrrrrrr}\toprule
Strength & Unit & Count & Mean & Median & P95 & Max & Exhaustive & RSS\\\midrule
Moderate & Class pair & 17644 & 5.376 & 0.353 & 7.952 & 11.417 & 4 & 537.6\\
Strong & Class pair & 30748 & 11.475 & 0.055 & 4.124 & 98.462 & 12 & 532.4\\
Moderate & Slide & 12050 & 8.184 & 0.527 & 12.408 & 11.489 & 4 & 537.6\\
Strong & Slide & 12050 & 29.621 & 0.587 & 18.167 & 98.463 & 12 & 532.4\\
\bottomrule\end{tabular}\end{table}%

\begin{figure}[H]\centering
\begin{tikzpicture}
\begin{loglogaxis}[twin,xmin=.1,xmax=150000,ymin=.005,ymax=150,
 xtick={.1,1,10,100,1000,10000,100000},ytick={.01,.1,1,10,100},
 xlabel={Time per slide (ms)},ylabel={Slides exceeding threshold (\%)},
 legend columns=2,legend style={at={(.5,1.04)},anchor=south}]
\addplot[tealcap,no marks] table[x=ms,y=survival]{figures/data/timeR3.dat};
\addplot[rust,dashed,no marks] table[x=ms,y=survival]{figures/data/timeR4.dat};
\legend{Moderate,Strong}
\end{loglogaxis}
\begin{loglogaxis}[twin,at={(8.25cm,0)},xmin=70,xmax=150000,ymin=.025,ymax=500,
 xtick={100,1000,10000,100000},ytick={.1,1,10,100},
 xlabel={Synthetic bag size},ylabel={Time per pair (ms)},
 legend columns=2,legend style={at={(.5,1.04)},anchor=south,font=\footnotesize}]
\addplot[bluecap,mark=*] table[x=n,y=combined_ms]{figures/data/scale.dat};
\addplot[rust,mark=square*,dashed] table[x=n,y=exact_ms]{figures/data/scale.dat};
\addplot[tealcap,mark=triangle*,dashdotted] table[x=n,y=prefix_extra_ms]{figures/data/scale.dat};
\legend{Combined,Exact-TV,Additional prefix-search time}
\end{loglogaxis}
\end{tikzpicture}
\caption{
The left panel shows the fraction of real WSIs whose certification time meets or exceeds each time threshold.
The right panel shows the mean time per class pair for synthetic bags.
Additional prefix-search time measures the extra cost of the restricted search stage and is therefore not directly comparable with the times on the left, which include refined search.
}\label{fig:costI}
\end{figure}
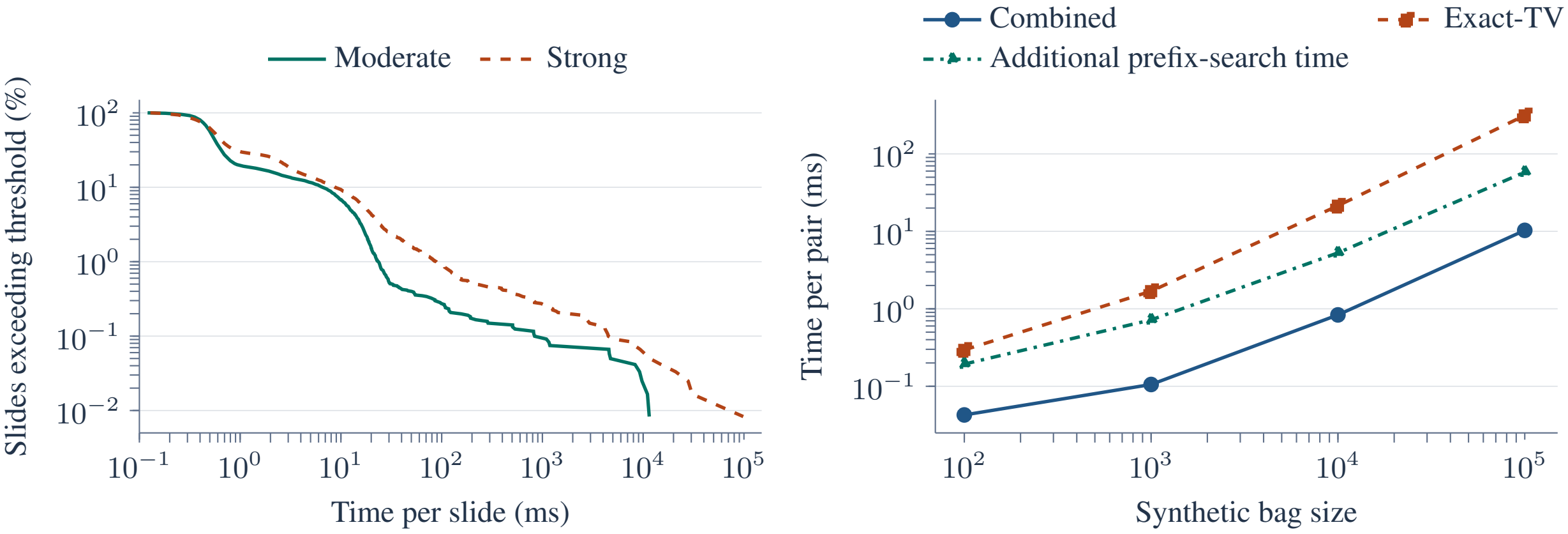

The timing measurements in \tabref{tab:timingI} include projection and certification from cached scores and patch logits.
We exclude file reading and inference through the encoder and scorer.
Class-pair times cover only the competitors examined. Slide times include early termination.
Exhaustive partition search occurred 16 times across both strengths.
The longest-running case was from BRACS, with 12,122 patches.
\figref{fig:costI} shows the runtime distribution for real slides and certification runtime as a function of synthetic bag size.
\paragraph{Timing Protocol.}
Real bags were evaluated in FP64 using 15 CPU workers.
Each job was warmed up once on a length-40 example, followed by one measurement per slide.
We examined competing classes in descending order of clean logits (Appendix~\ref{app:D}.2).
RSS is the peak resident set size recorded over the lifetime of each worker process.
\revtext{Both prefix kernels were compiled with GCC 9.4.0.}
\revtext{The CPU model, thread count per worker, and optimization flags are unavailable.}

For synthetic bags, we set the seed to $N$ in a separate process for each $N=10^2,10^3,10^4,10^5$ and sampled scores and evidence independently from standard normal distributions.
For six pairs with $k=8$ and $m=N/20$, the first measurement was used for warm-up, and we computed the arithmetic mean runtime over the remaining five measurements.
Following projection, we separately measured the additional computation for Combined, Exact-TV, and the restricted prefix grid $(16,4)$.
Both timing experiments used the unbounded score condition and excluded Hull and Tangent costs.

\paragraph{Training time.}
Across the six training conditions, median training times per run were 89.0, 15.3, and 20.1 minutes for PANDA, CAM17, and BRACS, respectively.
These elapsed times include the effects of other jobs running concurrently.

\begingroup\revmark
\paragraph{Scaling under controlled scores.}
At $N=50{,}000$, the maximum absolute discrepancy between the global TV bound and its limiting value across the five regimes in Appendix~\ref{app:scaling} was 0.00294. The scaling experiment covered 108 configurations with 128 bags each, for 13,824 evaluations.

We used NumPy's \texttt{default\_rng} with seed 505. For each $N\in\{100,500,1000,5000,10000,50000\}$, we crossed
\[
 k\in\{4,\lceil\sqrt N\rceil,\lceil0.2N\rceil\},
 \qquad m\in\{1,\lceil\sqrt N\rceil,\lceil0.15N\rceil\}
\]
with two score patterns. All scores were zero in the uniform case. In the second case, one uniformly chosen coordinate had score $\log 32$ and all others were zero. We drew evidence $e_i=z_i+u$ with independent $z_i\sim\mathcal N(0,1)$ and a shared $u\sim\mathcal U(0,2)$ drawn independently for each bag. We reused each bag and spike position across settings at the same $N$.

We set the classifier bias to zero and evaluated robustness of the positive class under unbounded score perturbations. We counted a case as robust if its exact worst-case margin exceeded $10^{-9}$, and as certified if the corresponding lower bound exceeded that threshold. All bags entered the denominator, including those misclassified before perturbation. We computed exact margins only for uniform scores.
\begin{table}[H]\centering
\revmark
\caption{\revmark Selected uniform-score configurations at $N=50{,}000$ (percent).}\label{tab:scaling}
\begin{tabular}{rrrrrr}
\toprule
$k$ & $m$ & TV & Combined & Sparse Prefix & Exact robust fraction\\
\midrule
4 & 7,500 & 0 & 48.44 & 63.28 & 67.97\\
224 & 224 & 0 & 0 & 6.25 & 6.25\\
10,000 & 224 & 0 & 0 & 0 & 0\\
\bottomrule
\end{tabular}
\end{table}
For $k=m=224$, Sparse Prefix certified every robust case in this sample, while TV and Combined certified none. For $k=10{,}000$ and $m=224$, the exact solver found no robust cases. \revtext{In this last setting, Theorem~\ref{thm:sp-gap} bounds the normalized approximation error by $\exp(-44.8)\approx3.50\times10^{-20}$. A nearly exact margin bound can therefore coexist with zero robust accuracy.}

At $N=50{,}000$, median CPU times for the specialized Sparse Prefix solver ranged from 5.42 to 27.79~ms across uniform and single-spike score settings. These times include sorting and one prefix curve setup per bag, excluding envelope construction and synthetic data generation.
\endgroup

\clearpage
\section{Rare Classes and Tissue Replacement}\label{app:J}
Sparse score perturbations can change the predicted grade and whether the model predicts Negative or non-Negative.
We first examine these limitations by comparing class-specific certificates with lesion annotations.
We then analyze how changes in scores and evidence from tissue patch replacement affect predictions.

\subsection{Rare Classes and Lesion Annotations}
\begin{figure}[htbp]\centering
\begin{tikzpicture}
\begin{semilogxaxis}[twin,at={(0cm,0)},xmin=.008,xmax=6.4,ymin=-5,ymax=105,
 title={\textbf{Moderate constraint}},xtick={.01,.05,.1,.25,.5,1,2,5},xticklabels={.01,.05,.1,.25,.5,1,2,5},minor x tick num=0,
 ytick={0,25,50,75,100},xlabel={Fraction of perturbed patches (\%)},ylabel={Certified / clean correct (\%)},
 legend columns=4,legend style={at={(1.14,1.23)},anchor=south}]
\addplot[bluecap,mark=*] table[x index=0,y=neg]{figures/data/rareR3.dat};
\addplot[rust,mark=square*,dashed,mark options={solid,fill=white},mark size=2.3pt] table[x index=0,y=itc]{figures/data/rareR3.dat};
\addplot[tealcap,mark=triangle*,dashdotted,mark options={solid}] table[x index=0,y=micro]{figures/data/rareR3.dat};
\addplot[ink,mark=diamond*,dotted,mark options={solid},mark size=1.6pt] table[x index=0,y=macro]{figures/data/rareR3.dat};
\legend{Negative,ITC,Micrometastasis,Macrometastasis}
\end{semilogxaxis}
\begin{semilogxaxis}[twin,at={(8cm,0)},xmin=.008,xmax=6.4,ymin=-5,ymax=105,
 title={\textbf{Strong constraint}},xtick={.01,.05,.1,.25,.5,1,2,5},xticklabels={.01,.05,.1,.25,.5,1,2,5},minor x tick num=0,
 ytick={0,25,50,75,100},xlabel={Fraction of perturbed patches (\%)},ylabel={Certified / clean correct (\%)},
 legend columns=4,legend style={at={(1.14,1.23)},anchor=south}]
\addplot[bluecap,mark=*] table[x index=0,y=neg]{figures/data/rareR4.dat};
\addplot[rust,mark=square*,dashed,mark options={solid,fill=white},mark size=2.3pt] table[x index=0,y=itc]{figures/data/rareR4.dat};
\addplot[tealcap,mark=triangle*,dashdotted,mark options={solid}] table[x index=0,y=micro]{figures/data/rareR4.dat};
\addplot[ink,mark=diamond*,dotted,mark options={solid},mark size=1.6pt] table[x index=0,y=macro]{figures/data/rareR4.dat};

\end{semilogxaxis}
\end{tikzpicture}
\caption{
Fraction of unperturbed correct predictions certified by class in CAM17.
Under unbounded score changes, only the number of allowed patches was varied.
For ITC and micrometastasis, certification at small budgets did not persist to 5\%.
}\label{fig:rareJ}
\end{figure}
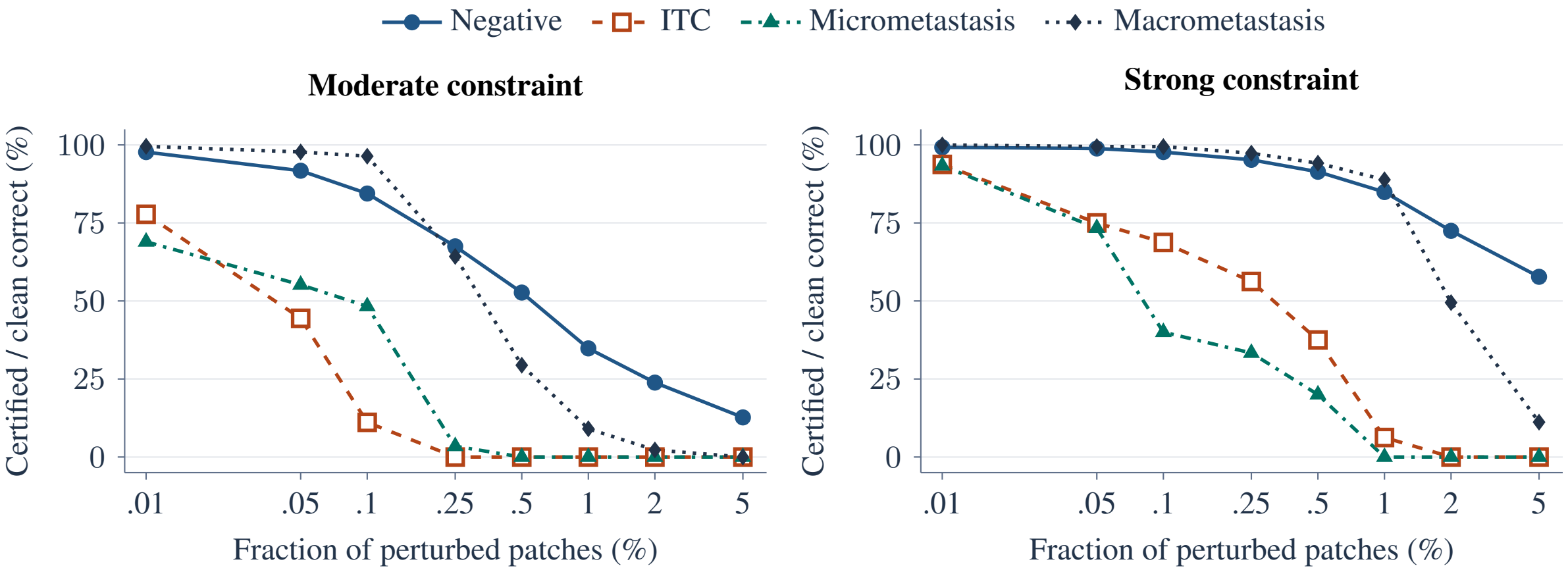

\revised{On CAM17, all 66 predictions that moderate Coalition certified as correct under unbounded score perturbations at a 5\% budget belonged to the Negative class.}
\revised{\figref{fig:rareJ} shows the fraction of initially correct predictions certified to retain their grade across budgets. The 788 correct predictions across five seeds correspond to 174 unique slides.}
The ITC and micrometastasis evaluation sets contain 16 and 18 slides, respectively, of which 7 and 8 were correctly classified at least once.

\paragraph{Distinguishing grade from the non-Negative category.}
We encoded Negative as 0 and grouped the predictions from the original four classes into Negative and non-Negative categories.
This analysis concerns preservation of the model's binary prediction (Negative or non-Negative).
For non-Negative evaluations, including ITC, if $\max_{c\ne0}\underline d_{c,0}>0$, at least one non-Negative class outranks Negative under any perturbation.
For Negative, we require $\underline d_{0,c}>0$ for all $c\ne0$.
At 0.25\%, all 221 macrometastasis evaluations were certified to remain non-Negative.
The 79 cases for which grade certification failed cannot all be interpreted as actual prediction changes.
\begin{table}[htbp]\centering\small
\caption{%
Unbounded score perturbations on CAM17 with Coalition applied at inference to models trained with Softmax and SOE.
The budgets are 5\% in (a) and 0.25\% and 5\% in (b).
All counts except those of unique slides include evaluations across all five seeds.
Negative indicates no metastasis, ITC indicates isolated tumor cells, and Micrometastasis and Macrometastasis indicate micro- and macrometastases.
In (a), the counts of certified, successfully attacked, and unresolved evaluations sum to the number of samples correctly classified before perturbation.
The final column of panel (a) counts cases satisfying the sufficient condition for suppressing positive evidence.
}\label{tab:rareJ}
(a) Grade retention and suppression of positive evidence\\\begin{tabular}{llrrrrrrr}\toprule
Strength & Class & Unique slides & Correct & Recall(\%) & Certified & Attack & Unresolved & Sufficient\\\midrule
Moderate & Negative & 121 & 520 & 85.95 & 66 & 401 & 53 & 0\\
Moderate & ITC & 16 & 18 & 22.50 & 0 & 18 & 0 & 0\\
Moderate & Micrometastasis & 18 & 29 & 32.22 & 0 & 29 & 0 & 4\\
Moderate & Macrometastasis & 45 & 221 & 98.22 & 0 & 221 & 0 & 20\\
Strong & Negative & 121 & 523 & 86.45 & 302 & 206 & 15 & 0\\
Strong & ITC & 16 & 16 & 20.00 & 0 & 16 & 0 & 0\\
Strong & Micrometastasis & 18 & 15 & 16.67 & 0 & 15 & 0 & 1\\
Strong & Macrometastasis & 45 & 188 & 83.56 & 21 & 164 & 3 & 0\\
\bottomrule\end{tabular}\\[5pt]
(b) Certification and successful attacks by prediction target under moderate constraints\\
\begin{tabular}{llrrrrrr}\toprule
Budget & Class & Correct & Grade cert. & Non-Neg. cert. & Grade flip & To neg. & Incl. targeted\\\midrule
0.25\% & ITC & 18 & 0 & 0 & 18 & 17 & 18\\
& Micro & 29 & 1 & 8 & 12 & 0 & 12\\
& Macro & 221 & 142 & 221 & 75 & 0 & 0\\\midrule
5\% & ITC & 18 & 0 & 0 & 18 & 17 & 18\\
& Micro & 29 & 0 & 0 & 29 & 13 & 29\\
& Macro & 221 & 0 & 0 & 221 & 0 & 219\\
\bottomrule\end{tabular}\\
Grade flips and transitions to Negative are obtained from the original attacks, and the final column counts transitions to Negative including the additional targeted search.
\end{table}%

\paragraph{Search for transitions to Negative.}
At 5\%, verified attacks changed the grade predictions of all 268 non-Negative evaluations classified correctly before perturbation, but the existing attacks found only 30 Negative predictions, with 238 predictions of other non-Negative grades.
For uncertified evaluations without a verified transition to Negative, we defined $v_i$ as the difference between the correct-class logit (or the maximum non-Negative logit) and the Negative logit for patch $i$.
We raised the $a$ scores with the smallest $v_i$ to 50 above the original maximum and lowered the $m-a$ with the largest $w_i v_i$ to 50 below the original minimum.
We prioritized increases for overlapping candidates and tried $a=m,0,\lfloor m/2\rfloor,\lfloor m/4\rfloor,\lfloor3m/4\rfloor$ in sequence.
We counted additional successes only if the actual Negative logit exceeded every other class logit by more than $10^{-9}$ and reused successes from smaller budgets.
We verified transitions to Negative in a total of 266 evaluations (60 unique slides).
The remaining two unresolved evaluations came from the same macrometastasis slide evaluated with different seeds.

For the 9 ITC, 5 micrometastasis, and 6 macrometastasis slides with XML lesion location annotations, the median proportions of level-0 patch rectangles with a positive-area overlap with the Tumor region (after subtracting the Exclusion region) were 0.041, 0.249, and 6.423\%, respectively.
Under the moderate constraint, the median proportions of patches with positive evidence ($e_i+b_{yc}>0$) for the correct class against the highest-scoring competing class were 27.38, 5.63, and 11.65\%, respectively.
The XML-based fraction measures anatomical overlap, whereas positive evidence measures the model output for the corresponding class pair.
Lesion size therefore cannot substitute for the number of patches that support the correct prediction.

\begingroup\revmark
\paragraph{Paired comparisons.}

Even when a perturbation changes the predicted metastasis grade, the model may still detect a lesion. We therefore compare certificates for the exact grade and for non-Negative status. Under unbounded changes at 5\%, moderate Coalition certified 66 of the 605 Negative evaluations, compared with 32 for matched-cap Individual. Neither method certified a correct positive grade at this budget.
\begin{table}[!htbp]\centering
\revmark
\caption{\revmark CAM17 outcomes under unbounded score changes.}\label{tab:paired-rare}
\begin{tabular}{llrr}
\toprule
Budget & Outcome and reference set & Individual & Coalition\\
\midrule
5\% & Certified grade, all Negative evaluations & 32/605 & 66/605\\
5\% & Verified flip to Negative, jointly correct positive grades & 262/262 & 260/262\\
0.25\% & Certified non-Negative, jointly correct Macro & 221/221 & 221/221\\
0.25\% & Certified grade, jointly correct Macro & 119/221 & 142/221\\
0.25\% & Certified non-Negative, jointly correct Micro & 5/23 & 4/23\\
\bottomrule
\end{tabular}
\end{table}
At 0.25\%, both methods certified a non-Negative prediction in all 221 jointly correct macrometastasis evaluations. Coalition certified the exact grade in 142 cases and Individual in 119, a difference of 10.41~pp. Only 23 micrometastasis evaluations met the joint correctness criterion.

For the paired comparison, we matched evaluations by slide, checkpoint, budget, and prediction target. The 262 jointly correct positive evaluations exclude six graded correctly only by Coalition and two graded correctly only by Individual. The analysis conditional on Coalition correctness includes all 268 positive evaluations that Coalition graded correctly. A non-Negative certificate follows from a certified positive grade or a certified positive margin for any positive class over Negative.
\endgroup

\subsection{Sufficient Condition for Prediction Reversal}
For each originally correct prediction, we check the sufficient condition in \tabref{tab:rareJ} against all competing classes and count the evaluation once if the condition holds for at least one class.
Let $u_i=e_i+b_{yc}$ include the intercept once, and define $S=\{i:u_i>0\}$.
Suppose $0<r=|S|<N$ and $r\le m$.
Let $U_+,U_-$ be the maxima of $u_i$ over $S,S^c$, respectively.
With $L=1-F(N-r)$, a finite score change can reverse the prediction if $B=LU_++(1-L)U_-<0$.

Indeed, comparing $p_T=P_F(s-T\mathbf1_S)$ to a solution attaining mass $L$ gives
\[
 0\le T[p_T(S)-L]\le\log N+\max s-\min s .
\]
The range of the original entropy-regularized objective is bounded by the right-hand side, and assigning the $r$ smallest rank increments to $S$ attains $L$.
Hence $u^\top p_T\le B+(U_+-U_-)(\log N+\max s-\min s)/T$, which is negative for sufficiently large $T$.
For Coalition, $L=\binom rk/\binom Nk$, so $r<k$ and strictly negative intercept-adjusted evidence $u_i$ outside the set suffice.
This condition did not explain the ITC prediction changes in Table~\ref{tab:rareJ}.

\subsection{Tissue Replacement Protocol}
We call the slide supplying replacement patches the donor and the slide undergoing replacement the recipient.
\paragraph{PANDA and BRACS.}
For PANDA, we used different slides from the same institution within each test fold (same-provider cross-slide contamination).
Donors were restricted to ISUP grade group 0.
We checked for identical files among the 10,616 original TIFF files by comparing file sizes and hashes of files with matching sizes.
We excluded identical IDs and identical feature arrays, but patient overlap and similar tissue sections cannot be verified.
For BRACS, among the seven slides with an official Normal diagnosis, we used only slides from other patients.

For both datasets, we retained only donors with at least $\lceil.05N\rceil$ distinct patches to meet the maximum budget.
We used replacement rates of 0.01, 0.05, 0.1, 0.25, 0.5, 1, 2, and 5\%, rounding the corresponding patch counts up to integers.
We used three random repetitions per slide, and the two replacement methods shared donors within each repetition.
Random replacement samples without replacement from both slides.
Spatially clustered replacement selects a random center in each slide and pairs patches in order of Euclidean distance from their respective centers.
Ties in distance were broken by storage order.
For each budget, we constructed the set of replacement coordinates from a prefix of the same patch-pairing permutation so that replacement sets at smaller budgets were contained in those at larger budgets.
We fixed the random seed using recipient slide ID and repetition number and shared locations and donors across all models and the three interventions.
For BRACS, the five seeds used the same replacement plans.
We retained the original labels for aggregation, although lesions may disappear.

\paragraph{CAM17.}
We select a donor meeting the maximum budget from Negative slides of different patients at the same center.
The five seeds share three repetitions and the eight budgets above.
The recipient index $i$ and repetition index $r$ both start at zero. The random seed is $570500+1000r+i$.
For the XML-protected condition, we removed patches with a positive-area overlap with lesions from the random recipient permutation and then selected the required number from the beginning of the filtered sequence.
The donor order is the same as in the random condition.

The separate stress test of cross-class lesion insertion included 155 target slides assigned macrometastasis donors.
We excluded this stress test from the accuracy comparisons because inserting lesions can change the ground-truth label.

\subsection{Effects of Score and Evidence Replacement}
Under tissue replacement, Coalition showed slightly lower retention on PANDA and nearly identical retention on BRACS. Among predictions initially correct under both methods, Coalition trailed Individual on PANDA by 0.093~pp with random placement and 0.097~pp with clustered placement. The respective 95\% CIs were $[-0.154,-0.036]$ and $[-0.158,-0.040]$~pp. On BRACS, both differences rounded to 0.000~pp. We used 20,000 bootstrap replicates of recipient slides or patients with fixed donor plans.

To separate the effects of scores and evidence, we replaced each alone and then both together using the same patch correspondences. The upper panel of \tabref{tab:tissueJ} reports accuracy over all evaluations and retention differences for the jointly correct subset.

\begin{samepage}
On CAM17, accuracy changed little under 5\% replacement. Moderate Coalition achieved 78.80\% before replacement, 78.57\% after random replacement, and 78.97\% after clustered replacement.
On the 20 slides with XML-protected regions, all 141 initially correct predictions remained correct. This subset comprised 300 evaluations across five seeds and three replacement trials.
\par\end{samepage}

\paragraph{Magnitude of Score Changes.}
A replacement satisfies the additive score threat only if every changed score stays within the allowed range. Let $\Delta s_i$ be the difference between the original and donor scores of patch $i$.
We summarize $R_i=|\Delta s_i|/\sigma_{\rm within}$ by slide in the lower panel of \tabref{tab:tissueJ}.

For random replacement on BRACS, 92.48\% of replaced patches were within $2\sigma$ on average, but only 15.94\% of trials met this condition at every changed patch.

\begin{table}[H]\centering
\caption{Five-percent tissue replacement with moderate Coalition on SOE checkpoints. The upper panel reports accuracy over all evaluations with scores alone, evidence alone, or both replaced. Retention differences (Coalition minus matched-cap Individual, pp) use jointly correct evaluations. Patch and All give the mean percentage of replaced patches with $R_i\le2$ and the percentage of trials meeting this condition at every replaced patch.}\label{tab:tissueJ}
\small\setlength{\tabcolsep}{4pt}\begin{tabular}{llrrrrr}\toprule
Dataset & Placement & Clean (\%) & Score (\%) & Evidence (\%) & Both (\%) & $\Delta$ retention\\\midrule
PANDA & Random & 78.25 & 78.16 & 78.03 & 78.06 & $-.093$\\
PANDA & Clustered & 78.25 & 77.97 & 77.66 & 77.85 & $-.097$\\
BRACS & Random & 69.20 & 69.66 & 69.35 & 69.58 & .000\\
BRACS & Clustered & 69.20 & 69.20 & 68.81 & 69.12 & .000\\\bottomrule
\end{tabular}
\par\smallskip
\begin{tabular}{llrrrr}\toprule
Dataset & Placement & Mean count & Mean $R_i$ & Patch (\%) & All (\%)\\\midrule
PANDA & Random & 27.05 & .870 & 82.86 & 34.10\\
PANDA & Clustered & 27.05 & .898 & 81.89 & 52.92\\
BRACS & Random & 707.61 & .636 & 92.48 & 15.94\\
BRACS & Clustered & 707.61 & .667 & 91.80 & 46.13\\\bottomrule
\end{tabular}\end{table}%

Every score-only replacement within the allowed range preserved the certified prediction. We compared certificates and predictions in 3,617,114 eligible cases on PANDA and BRACS at replacement rates of 0.1, 0.5, 1, and 5\%.

\subsection{Scope of Score-Based Certification}
We applied three repetitions each of random and clustered replacement to 1,111 PANDA slides certified under unbounded score perturbations with a 5\% budget.
All 6,666 score-only replacements preserved the correct predictions.
The five prediction changes under joint score and evidence replacement occurred on the three slides in \tabref{tab:casesJ}.
All three slides had $k=1$, so attention was uniform and TV for score-only replacement was zero.
The realized replacement rates after rounding up were 8.33--9.52\%, and evidence-only replacement produced the same incorrect predictions.

\begin{table}[!ht]\centering
\caption{%
Five feature-level tissue replacements that change PANDA predictions previously certified under moderate Coalition constraints. The original certificates cover score perturbations.
All three slides have $k=1$ and $m=2$.
The four prediction columns report ISUP grades.
$r_*$ is the exact radius in adapter-output space at which the class logits tie, and $r_{\rm obs}$ is the larger displacement of the two replaced patches.
The three distinct donors for A correspond to two random replacements and one clustered replacement, in that order.
}\label{tab:casesJ}
\small\setlength{\tabcolsep}{4pt}
\begin{tabular}{lrrlrrrrrl}\toprule
 & $N$ & Rate & Mode & Clean & Score only & Evidence only & Joint & $r_*$ & $r_{\rm obs}$\\\midrule
A & 22 & 9.09\% & 2 random, 1 clustered & 5 & 5 & 4 & 4 & 2.858 & 58.706, 89.126, 99.831\\
B & 21 & 9.52\% & 1 clustered & 4 & 4 & 3 & 3 & 12.390 & 76.710\\
C & 24 & 8.33\% & 1 random & 5 & 5 & 4 & 4 & 6.921 & 43.230\\\bottomrule
\end{tabular}\end{table}%

\figref{fig:wsiTissue} shows a separate example with $k=7$.
The prediction was preserved under the particular score replacement in the figure, but certification against all allowed score perturbations was not obtained.
Across PANDA, under 5\% clustered replacement with the moderate Coalition constraint, 1.02\%, 1.97\%, and 1.56\% of unperturbed correct predictions became incorrect under score-only, evidence-only, and joint replacement, respectively.

Score certification relies on the assumption that patch-level discriminative evidence remains unchanged.
Relaxing this assumption for feature-level tissue replacement requires jointly bounding the effects of replaced features on scores and discriminative evidence.

\subsection{Certificates in Adapter Feature Space}\label{app:features}
We fix the model and the number and locations of patches on a slide, and replace the 512-dimensional adapter output $h_i$ with $h_i+\delta_i$.
Let $S$ be the shared set of perturbed patches, with $|S|\le m\le N$, $\delta_i=0$ for $i\notin S$, and $\|\delta_i\|_2\le r$ for $i\in S$.
A change in one patch does not alter the scorer inputs or evidence of other patches.
The resulting certificates do not cover perturbations to images or encoder inputs.

\paragraph{Free scores.}
For the correct class $y$ and competing class $c$, define $a=W_y-W_c$ and $x_i=b_{yc}+a^\top h_i$, and denote the original and perturbed attention distributions by $p,q$, respectively.
The patch logit difference $x_i$ already includes the intercept.
Let $L_{yc}^{\rm free}(m)$ denote the margin lower bound for fixed $x$ when scores in $S$ can be changed to arbitrary finite values.
The Cauchy--Schwarz inequality and the set constraint give
\[
 d'_{yc}=\sum_iq_i x_i+\sum_{i\in S}q_i a^\top\delta_i
 \ge L_{yc}^{\rm free}(m)-r\|a\|_2 q(S)
 \ge L_{yc}^{\rm free}(m)-r\|a\|_2 F(m).
\]
If $L_{yc}^{\rm free}(m)>0$ for every competing class $c$, correctness is guaranteed for $r<\min_{c\ne y}L_{yc}^{\rm free}(m)/(\|a\|_2 F(m))$.
A positive numerator divided by zero is interpreted as $+\infty$.
The ordering of $F(m)$ alone cannot establish the ordering of certified radii, which also depend on $L_{yc}^{\rm free}(m)$.

\paragraph{Feature-induced scores.}
The actual scorer computes scores from the same $h_i+\delta_i$.
Let $g(h)=u^\top[\tanh(Vh+b_{\rm tanh})\odot\operatorname{sigmoid}(Uh+b_{\rm sig})]+b_{\rm out}$.
The absolute values of both activations are at most 1, and their Lipschitz constants are 1 and $1/4$, respectively.
Decomposing the difference of the two products by changing one factor at a time and applying the triangle inequality to each term gives
\[
 |\Delta s_i|\le\varepsilon=Gr,\qquad
 G=\|u\|_2\bigl(\|V\|_{\rm op}+\tfrac14\|U\|_{\rm op}\bigr).
\]
Here, the spectral norm of a matrix is its largest singular value.
For each modified coordinate, we use the intersection of $[s_i-\varepsilon,s_i+\varepsilon]$ and the architecture-bounded range $[b_{\rm out}-\|u\|_1,b_{\rm out}+\|u\|_1]$.

\paragraph{Mass on the perturbed set.}
Let $H_t(z)=ze^t/(1-z+ze^t)$.
If the score increases inside set $A$ are at most $\alpha$ and decreases outside it are at most $\beta$, then $q(A)\le H_{\alpha+\beta}(p(A))$.
Indeed, by Lemma~\ref{lem:mono} and mass conservation, the solution $v$ obtained by increasing all scores in $A$ by $\alpha$ and decreasing those outside $A$ by $\beta$ maximizes $v(A)$.
Summing the optimality inequalities of the two projections gives
\[
 \mathrm{KL}(p\|v)+\mathrm{KL}(v\|p)
 \le (\alpha+\beta)\{v(A)-p(A)\}.
\]
The left-hand side is at least the symmetrized KL divergence between the Bernoulli distributions obtained by grouping the coordinates into $A$ and $A^c$.
This symmetrized KL divergence is the product of the increase in mass and the increase in log odds.
If the mass increases, we divide both sides by the increase and apply the inverse transformation.
The inequality holds immediately if the mass is unchanged or if $A$ is empty or contains all coordinates.
Let $T$ be the sum of the largest $m$ original attention weights, so that, since scores outside $S$ are fixed,
\[
 q(S)\le M_r=\min\{F(m),H_{\varepsilon}(T)\}.
\]
For a general evidence prefix, scores can change both inside and outside the prefix, so we use $H_{2\varepsilon}$.

\paragraph{Total variation along the score path.}
Let $p_t=P_F(s+t\Delta s)$, $0\le t\le1$.
The same optimality inequalities and Pinsker's inequality give $\|p_t-p_v\|_1^2\le |t-v|\,\|\Delta s\|_\infty\|p_t-p_v\|_1$.
Hence the path is Lipschitz and absolutely continuous.
The sorting and block-merging procedures in Appendix~\ref{app:A} involve finitely many candidate comparisons, each determined by the sign of a finite sum of exponentials in $t$ after clearing denominators.
Comparisons that are identically tied along the path are resolved using a fixed order.
The remaining comparison expressions are analytic on an open interval containing $[0,1]$ and therefore have finitely many zeros on this closed interval.
Thus, even when the path follows a boundary, the fixed block representation can be differentiated almost everywhere.

Since the mass of block $B$ is fixed and is distributed according to a softmax over the scores within the block,
\[
 \dot p_{t,i}=p_{t,i}\left(\Delta s_i-
 \frac{\sum_{j\in B}p_{t,j}\Delta s_j}{p_t(B)}\right),\qquad
 \tfrac12\|\dot p_t\|_1\le\sum_i p_{t,i}|\Delta s_i|\le\varepsilon p_t(S).
\]
The bound on $\tfrac12\|\dot p_t\|_1$ follows by applying the triangle inequality within each block and summing, and the final inequality uses $|\Delta s_i|\le\varepsilon$ and $\Delta s_i=0$ outside $S$.
Substituting $p_t(S)\le\min\{F(m),H_{t\varepsilon}(T)\}$, integrating, and combining with Theorem~\ref{thm:tv} yields
\[
 \TV(p,q)\le D_r=\min\{D_F(m),\ \varepsilon F(m),\ \log(1-T+Te^\varepsilon)\}.
\]
The last term is the integral of $\varepsilon H_{t\varepsilon}(T)$.

\paragraph{Margin and radius.}
For each prefix of patches sorted by increasing evidence, denoted $A_j$, we substitute the minimum of $F(j)$, $p(A_j)+D_r$, $H_{2\varepsilon}(p(A_j))$, and the available Sparse Prefix and Hull upper bounds into Eq.~\eqref{eq:lower}.
Since evidence differences are nonnegative, this combination is valid.
Defining $L_{yc}(m,\varepsilon;D_r)$ as the maximum of the resulting lower bound and independently derived valid margin lower bounds, such as Tangent, gives
\[
 d'_{yc}\ge L_{yc}(m,\varepsilon;D_r)-r\|a\|_2M_r.
\]
Certification is granted only when the right-hand side is positive for every competing class.
For $m=0$ or $r=0$, we use the original margin.
A certified ball contains smaller balls, so the last certified grid point is a lower bound on the robust radius.
Failure to certify does not imply an actual reversal.

\paragraph{Exact radius for uniform attention.}
For $k=1$, $q_i=1/N$.
If $a\ne0$, adding $-ra/\|a\|_2$ to the features of any $m$ patches attains the pairwise minimum $d_{yc}(p)-mr\|a\|_2/N$.
Thus, when all original margins are positive, the exact tie boundary, with a positive numerator divided by zero interpreted as $+\infty$, is
\[
 r_*=\min_{c\ne y}\frac{N d_{yc}(p)}{m\|W_y-W_c\|_2}.
\]
At a finite $r_*$, at least one competing class ties the correct class, so the strict guarantee holds only for $r<r_*$.
This boundary is computed for continuous perturbations.
The maximum distances to actual donor features in \tabref{tab:casesJ} exceeded this boundary in all five cases.

\subsection{Feature Radii and Tissue Replacement}\label{app:featureResults}
\revised{At a 5\% budget, the feature certificate is sensitive to the choice of radius. Moderate Coalition certifies 40.00\% of evaluations at $r/S_h=0.1$ and 0.0157\% at the radius set by the median maximum displacement under clustered tissue replacement on validation slides.}

\begin{figure}[!ht]\centering
\begin{tikzpicture}
\begin{semilogxaxis}[twin,at={(0cm,0)},xmin=.00085,xmax=1.19,ymin=-3,ymax=83,
 title={\textbf{Moderate constraint}},xtick={.001,.005,.02,.1,.5,1},xticklabels={.001,.005,.02,.1,.5,1},minor x tick num=0,
 ytick={0,20,40,60,80},xlabel={Normalized radius $r/S_h$},ylabel={CRA (\%)},legend columns=3,legend style={at={(1.12,1.22)},anchor=south}]
\addplot[ink,mark=triangle*] coordinates {(0.001,76.7854) (0.0025,75.7918) (0.005,73.7958) (0.01,69.8929) (0.02,61.7930) (0.05,47.1867) (0.1,42.3866) (0.25,28.6425) (0.5,7.4471) (1,0.3065)};
\addplot[bluecap,mark=square*,mark size=2.45pt] coordinates {(0.001,74.4112) (0.0025,72.9422) (0.005,70.1296) (0.01,63.9888) (0.02,55.3090) (0.05,44.5099) (0.1,40.0186) (0.25,24.2393) (0.5,6.5273) (1,0.8259)};
\addplot[rust,mark=*,dashed,mark size=1.5pt,mark options={solid,fill=white}] coordinates {(0.001,74.5231) (0.0025,73.0295) (0.005,70.2477) (0.01,63.8028) (0.02,54.9402) (0.05,44.4909) (0.1,40.0041) (0.25,24.2103) (0.5,7.6058) (1,1.3623)};
\legend{Softmax,Individual,Coalition}
\end{semilogxaxis}
\begin{semilogxaxis}[twin,at={(8cm,0)},xmin=.00085,xmax=1.19,ymin=-3,ymax=83,
 title={\textbf{Strong constraint}},xtick={.001,.005,.02,.1,.5,1},xticklabels={.001,.005,.02,.1,.5,1},minor x tick num=0,
 ytick={0,20,40,60,80},xlabel={Normalized radius $r/S_h$},ylabel={CRA (\%)},legend columns=3,legend style={at={(1.12,1.22)},anchor=south}]
\addplot[ink,mark=triangle*] coordinates {(0.001,76.7854) (0.0025,75.7918) (0.005,73.7958) (0.01,69.8929) (0.02,61.7930) (0.05,47.1867) (0.1,42.3866) (0.25,28.6425) (0.5,7.4471) (1,0.3065)};
\addplot[bluecap,mark=square*,mark size=2.45pt] coordinates {(0.001,69.7670) (0.0025,68.0918) (0.005,65.2057) (0.01,59.5653) (0.02,53.7726) (0.05,47.4982) (0.1,42.0438) (0.25,26.6952) (0.5,15.2148) (1,10.1044)};
\addplot[rust,mark=*,dashed,mark size=1.5pt,mark options={solid,fill=white}] coordinates {(0.001,69.2220) (0.0025,67.5731) (0.005,64.6154) (0.01,59.0121) (0.02,53.7438) (0.05,47.5828) (0.1,41.8078) (0.25,26.7202) (0.5,17.2752) (1,10.7102)};
\end{semilogxaxis}
\end{tikzpicture}
\caption{
Certified robust accuracy under feature perturbations as a function of the adapter-output perturbation radius at the 5\% budget.
The horizontal axis is logarithmic.
At zero radius, Softmax accuracy is 77.26\%. Individual and Coalition achieve 75.28 and 75.41\% under moderate constraints, respectively, and 70.69 and 70.16\% under strong constraints.
}\label{fig:featuresJ}
\end{figure}
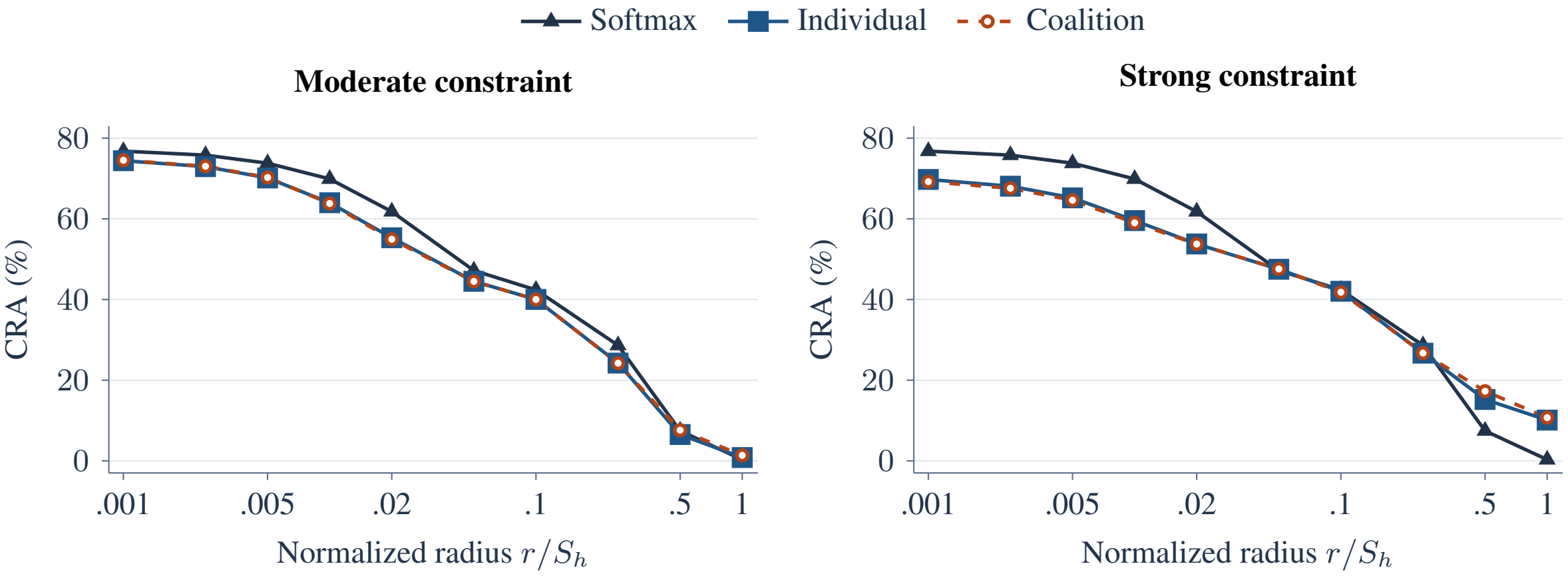

\paragraph{Normalized radius.}
For each SOE checkpoint, we computed the scale $S_h^2=|\mathcal T|^{-1}\sum_{B\in\mathcal T}|B|^{-1}\sum_{i\in B}\|h_i-\bar h_B\|_2^2$ using all patches in the training slides $\mathcal T$.
$\bar h_B$ is the mean feature of slide $B$.
We first averaged results over the five folds or seeds within each dataset and then weighted the three datasets equally.
\revised{At $r/S_h=0.1$, moderate Individual and Coalition attain similar CRA values of 40.02\% and 40.00\%, respectively (\figref{fig:featuresJ}).}
At $r/S_h=1$, CRA was 10.10 and 10.71\% for strong Individual and Coalition, respectively.

\paragraph{Contribution of each bound.}
\revised{For moderate Coalition at $r/S_h=0.1$, the feature-induced score intervals yield the largest increase in CRA. The starting certificate uses unrestricted score changes, Sparse Prefix, and $F(m)$ and achieves 8.31\% CRA.}
Applying only the architecture-bounded scorer range increased CRA to 8.84\%, and additionally applying the score intervals induced by the perturbation increased it to 36.73\%.
Replacing $F(m)$ with $M_r$ in the evidence loss term gave 39.93\%, and additionally using $D_r$ as the prefix TV bound gave 40.00\%.
With the feature-induced score intervals in place, adding the two upper bounds improved CRA by 3.28~pp based on unrounded values.
Because existing valid lower bounds were retained at each step, gains may depend on the order of application.
The free-score variant permits arbitrary finite score changes on the perturbed subset even at $r=0$.

\paragraph{Validation radii.}
For each checkpoint and budget, we performed three spatially clustered replacements per validation slide.
Donors were selected from the same validation split, using different ISUP 0 slides from the same provider for PANDA, Normal slides from different patients for BRACS, and Negative slides from different patients at the same center for CAM17.
We excluded the recipient slide itself and any identifiable duplicates.
Patient independence cannot be verified for PANDA.
For each validation replacement plan, we computed its maximum feature displacement $r_{\rm obs}=\max_{i\in S}\|h_i^{\rm donor}-h_i\|_2$. We fixed the radius at the median (Q50) or 90th percentile (Q90) of these displacements across plans.
On the test set, Coverage is the fraction of plans with $r_{\rm obs}\le r$, and Protected is the fraction of all plans satisfying both this condition and certification of the original correct prediction.
CRA is the fraction of test evaluations certified to remain correctly classified, and CBA is the unweighted mean of the corresponding class-wise fractions.
\begin{table}[!ht]\centering
\caption{%
Coverage, certification, and protection rates (\%) under moderate constraints at radii calibrated to feature displacements observed during spatially clustered tissue replacement.
Where two values are reported, they are for Individual and Coalition, respectively.
Coverage is shared by both methods.
For each budget, we calibrate the radius on validation data and evaluate the resulting certificates on test data.
}\label{tab:featuresJ}
\small\setlength{\tabcolsep}{5pt}
\begin{tabular}{lrrrrr}\toprule
Budget & Quantile & Coverage & CRA & CBA & Protected\\\midrule
0.1\% & Q50 & 55.16 & 53.73 / 53.99 & 46.49 / 46.44 & 29.01 / 29.14\\
0.5\% & Q50 & 56.24 & 18.41 / 18.62 & 16.69 / 16.83 & 9.15 / 9.33\\
1\% & Q50 & 57.26 & 10.78 / 11.21 & 9.77 / 10.16 & 4.79 / 5.02\\
5\% & Q50 & 57.26 & .0157 / .0157 & .0197 / .0197 & .0084 / .0084\\
5\% & Q90 & 88.92 & 0 / 0 & 0 / 0 & 0 / 0\\\bottomrule
\end{tabular}\end{table}%

\paragraph{Scope of protection.}
At the 5\% budget with Q50 radii in \tabref{tab:featuresJ}, both methods certified 4 of the 24 PANDA slide--checkpoint combinations with $k=1$ and protected 8 of the 72 replacement plans.
Among the 12,026 combinations with $k>1$, one PANDA combination was certified, and none of the 36,078 plans was protected.
Q90 covered more replacement plans, but preservation of correct predictions was not certified in any case.

For the 5\% budget, using each plan's observed $r_{\rm obs}$ in a post-hoc certificate yielded a certification rate of 0.0538\% for both methods.
The conditional rates of retaining the original correct prediction after empirical replacement were 98.68\% for Individual and 98.74\% for Coalition.
The retention rate is the outcome observed for individual replacements on samples correctly classified before perturbation.
The post-hoc certification rate uses all plans as the denominator. Each successful certificate guarantees correctness for every allowed perturbation within that plan's observed radius.

\paragraph{Score scale and numerical checks.}
Across 15 checkpoints, the median and range of $Gr/\sigma_{\rm within}$ were 1.05 [0.54, 8.41] at $r/S_h=0.1$, 30.82 [11.69, 186.38] at Q50, and 48.77 [26.66, 298.91] at Q90, with both quantiles calibrated using 5\% clustered replacement.
At both quantiles, at least one side of the score interval for every patch was clipped by the architecture-bounded range.
This ratio measures the magnitude of the global Lipschitz upper bound rather than the actual change in scores.

We computed $G$ by accounting for orthogonality errors and reconstruction residuals in the FP64 SVD and allowing for numerical tolerance.
The theorem assumes real arithmetic, and floating-point interval verification was not performed.
We evaluated stored scores and patch logits, and recomputing predictions from the adapter onward on the CPU in FP32 changed four of 60,250 predictions (one Softmax, one strong Individual, and two strong Coalition cases).
There were no discrepancies in the main comparison of moderate Individual and Coalition.
In the 289,200 observed plans, changes in scores and class-pair evidence remained within $Gr_{\rm obs}$ and $\|a\|_2r_{\rm obs}$, respectively.
All empirically calibrated radii were determined on validation data and fixed before the feature-space test evaluation.
We report certified lower bounds only, as no adversarial feature-space search was performed.

\section{Robustness Across Frozen Encoders on PANDA}
\label{app:encoder}
\subsection{Evaluation protocol}
\label{sec:enc-protocol}
\revised{We assess whether the robustness gains on PANDA persist across frozen encoders.} We evaluated UNI2-h, \href{https://huggingface.co/histai/hibou-L}{Hibou-L}, and \href{https://huggingface.co/bioptimus/H-optimus-0}{H-optimus-0} on the same five PANDA folds (2,123 test slides each). Within each encoder and fold, pooling and certificate comparisons share one Softmax + SOE checkpoint. \emph{Transfer} applies the moderate UNI2-h schedule from \tabref{tab:activationF} ($\rho=.015$ for Fold~1 and $.025$ for Folds~2--5) unchanged to both additional encoders. UNI2-h serves as the reference.

Using TRIDENT 0.3.2, we extracted the additional features from the stored UNI2-h coordinates (level-0 $256\times256$ pixels, nominal $20\times$, no overlap), verifying identical coordinate sequences for all 10,615 slides. Both encoders resize RGB patches to $224\times224$ pixels. Hibou-L uses bicubic interpolation and its pooler output (1,024 dimensions); H-optimus-0 uses bilinear interpolation and token pooling (1,536 dimensions). We adjusted the adapter input dimensions and retained its width of 512 and the training protocol of Appendix~\ref{app:F}. \revtext{The reproduction materials specify the normalization settings. The exact encoder weight revisions are unavailable.}

We allow at most $\lceil0.05N\rceil$ score changes with fixed evidence, reusing narrower-range attacks after verifying their success under the target threat on the original scores and evidence. We used 20,000 paired bootstrap replicates of slides within folds, holding checkpoints fixed and weighting folds equally (Appendix~\ref{app:statisticalTests}).

\subsection{Matched individual caps}
\label{sec:enc-cap}
Under transfer, Coalition's certified lower bound exceeded the attack-based upper bound for matched-cap Individual across all three encoders and both threats (\tabref{tab:enc-cap}, Eq.~\eqref{eq:gap}), with clean $J$ losses below 0.08~pp. Coalition also had higher CRA than ESS- and TV-matched controls, with overlapping robust accuracy intervals in several comparisons. Across calibration conditions, maximum absolute test residuals were .001326 for ESS/$N$ and .001317 for TV.

\begin{table}[H]
\centering
\caption{Transferred five-fold PANDA results. Clean $J$ compares matched-cap Individual (I) and Coalition (C). CRA is in \%; $B=L_C-U_I$ (pp) uses matched-cap Individual. All six tests yielded Holm-adjusted $p=.0036$ across 72 comparisons per endpoint (G.3). Differences use unrounded endpoints.}
\label{tab:enc-cap}
\small
\setlength{\tabcolsep}{3pt}
\begin{tabular*}{\linewidth}{@{\extracolsep{\fill}}lrrrrrrrrr@{}}
\toprule
& \multicolumn{2}{c}{Clean $J$} & \multicolumn{5}{c}{Unbounded} & \multicolumn{2}{c}{Arch.-bounded}\\
\cmidrule(lr){2-3}\cmidrule(lr){4-8}\cmidrule(l){9-10}
Encoder & I & C & I-cap & I-ESS & I-TV & C & $B$ & C & $B$ \\
\midrule
UNI2-h      & .85017 & .85003 & 6.90 & 8.26 & 8.55 & 10.47 & \textbf{+1.44} & 10.53 & \textbf{+1.49}\\
Hibou-L     & .84057 & .83985 & 12.74 & 14.41 & 14.93 & 17.67 & \textbf{+2.58} & 17.87 & \textbf{+2.75}\\
H-optimus-0 & .86597 & .86537 & 7.05 & 8.13 & 8.38 & 9.70 & \textbf{+0.90} & 9.76 & \textbf{+0.95}\\
\bottomrule
\end{tabular*}
\end{table}

\subsection{Certificate tightness}
\label{sec:enc-cert}
Sparse Prefix improved CRA over Exact-TV by 5.20--6.75~pp under transfer and 5.01--9.57~pp under recalibration (\tabref{tab:enc-cert}). At this 5\% budget, no prediction was certified exclusively by Exact-TV.

\begin{table}[H]
\centering
\caption{Coalition CRA (\%) under unbounded perturbations. Sparse Prefix (SP) gains over Exact-TV use unrounded estimates (pp), with 95\% bootstrap CIs. All six Holm-adjusted $p$-values are $.0006$ across 12 comparisons (six encoder--calibration conditions, two metrics). A dagger denotes Folds~1--4.}
\label{tab:enc-cert}
\small
\begin{tabular*}{\linewidth}{@{\extracolsep{\fill}}llrrrrl@{}}
\toprule
Protocol & Encoder & TV & Combined & Exact-TV & SP & Gain [95\% CI]\\
\midrule
Transfer & UNI2-h & 1.17 & 4.51 & 4.56 & \textbf{10.47} & +5.91 [5.46, 6.36]\\
& Hibou-L & 1.61 & 10.90 & 10.92 & \textbf{17.67} & +6.75 [6.28, 7.24]\\
& H-optimus-0 & 1.02 & 4.45 & 4.50 & \textbf{9.70} & +5.20 [4.79, 5.62]\\
\midrule
Recalibrated & UNI2-h & 0.94 & 3.40 & 3.45 & \textbf{8.46} & +5.01 [4.60, 5.43]\\
& Hibou-L$^\dagger$ & 2.45 & 15.60 & 15.67 & \textbf{23.54} & +7.87 [7.30, 8.43]\\
& H-optimus-0 & 1.75 & 7.64 & 7.73 & \textbf{17.31} & +9.57 [9.02, 10.12]\\
\bottomrule
\end{tabular*}
\end{table}

\subsection{Sensitivity to the calibration protocol}
\label{sec:enc-cal}
On the evaluated samples, recalibration improved worst-case robust accuracy under unbounded changes for H-optimus-0 and Hibou-L. For Hibou-L, the 95\% CI for the lower endpoint included zero. For UNI2-h, the bounds on the difference included zero (\tabref{tab:enc-paired}).

The two protocols apply the same validation rule at different checkpoints. Transfer uses UNI2-h scores from epochs 10, 25, and 50 (Appendix~\ref{app:F}). Recalibration uses the checkpoint that maximized validation $J$ for each encoder. For UNI2-h Fold~1, changing the calibration checkpoints shifted $\rho$ from $.015$ to $.025$. For Hibou-L and H-optimus-0, the comparison also involves a change of encoder.

Hibou-L Fold~5 had no eligible coefficient. The adjacent values $.015$ and $.025$ yielded effective intervention rates on validation data of 40.3013\% and 19.9623\%, outside the allowed range of 20--40\%. For Hibou-L, transfer used all five folds. Recalibration and the paired comparison used Folds~1--4.

Mean $\rho$ was $.023$ under transfer for every encoder. Under recalibration it was $.025$ for UNI2-h, $.0175$ for Hibou-L, and $.015$ for H-optimus-0. Across each protocol's eligible folds, test effective intervention rates changed from 29.48\% to 26.50\% for UNI2-h, from 23.65\% to 33.94\% for Hibou-L, and from 22.39\% to 36.03\% for H-optimus-0.

\begin{table}[H]
\centering
\caption{Coalition under unbounded perturbations on common folds. T and R denote transfer and recalibration. We report bounds on $\mathrm{RA}^*_R-\mathrm{RA}^*_T$ and a 95\% CI for the lower endpoint, all in pp.}
\label{tab:enc-paired}
\small
\begin{tabular*}{\linewidth}{@{\extracolsep{\fill}}lrrrcc@{}}
\toprule
Encoder & Folds & Clean $J$ (T / R) & CRA (\%, T / R) & Difference bounds & 95\% CI for $L_R-U_T$\\
\midrule
UNI2-h & 5 & .85003 / .85155 & 10.47 / 8.46 & $[-6.14,+1.54]$ & $[-6.60,-5.71]$\\
Hibou-L & 4 & .83929 / .83643 & 18.61 / 23.54 & $[+0.35,+10.81]$ & $[-0.17,+0.87]$\\
H-optimus-0 & 5 & .86537 / .86173 & 9.70 / 17.31 & $[+4.05,+14.01]$ & $[+3.55,+4.54]$\\
\bottomrule
\end{tabular*}
\end{table}

For H-optimus-0, recalibration lowered clean $J$ by 0.364~pp and increased Coalition's robust accuracy by at least 4.05~pp (Holm-adjusted $p=.0015$ across 30 comparisons per endpoint and metric: three encoders, two threats, five pooling rules). The recalibrated Coalition did not consistently outperform matched-cap Individual across encoders.

\subsection{Classification with fixed CAP}
\label{sec:enc-clean}
CoCoMIL achieved the highest mean $J$ for each encoder, but all three CIs for the gain over SOE included zero (\tabref{tab:enc-clean}). CoCoMIL uses SOE with fixed CAP ($\rho_0\simeq .120546$) during training and inference. Its gain over SOE ranged from 0.034 to 0.120~pp. After Holm correction, the gain over AEM was significant only for H-optimus-0 ($p=.0037$).

\begin{table}[H]
\centering
\caption{Five-fold mean clean $J$ and paired CoCoMIL gains (pp) with 95\% CIs. Holm correction covers 27 comparisons (G.3).}
\label{tab:enc-clean}
\small
\begin{tabular*}{\linewidth}{@{\extracolsep{\fill}}lrll@{}}
\toprule
Encoder & CoCoMIL $J$ & vs.\ AEM & vs.\ SOE\\
\midrule
UNI2-h & \textbf{.85430} & $+.391\,[.028,.758]$ & $+.120\,[-.059,.297]$\\
Hibou-L & \textbf{.84353} & $+.066\,[-.311,.443]$ & $+.036\,[-.136,.207]$\\
H-optimus-0 & \textbf{.86779} & $+.754\,[.365,1.140]$ & $+.034\,[-.178,.246]$\\
\bottomrule
\end{tabular*}
\end{table}

\clearpage
\section{Certifying Patient-Level Survival Ranking}\label{app:survival}

\subsection{Cohorts and Evaluation Protocol}
We evaluated eight TCGA cohorts (GBM, UCEC, LUSC, LUAD, KIRC, STAD, HNSC, and KIRP) with 3,398 patients, 1,331 observed events, and 4,103 whole-slide images. The endpoint was overall survival, measured in days to death or last follow-up, with patients alive at the last follow-up treated as right-censored. We retrieved clinical records from the Genomic Data Commons cases endpoint \citep{gdcCases}, using the latest follow-up if the diagnosis record lacked a follow-up time. We excluded missing or nonpositive times.

We stratified five patient-level folds by event status and reserved 12.5\% of the remaining patients for validation.

We used frozen UNI2-h features, a 512-dimensional adapter, a gated scorer of width 128, and a four-output linear head. Each event slide counted once in the training event-time quartiles defining four bins per fold. Each slide contributed once per epoch to the discrete-time negative log-likelihood. For an event in bin $t$, the likelihood is survival through $t-1$ times the hazard in $t$. For censoring it is survival through $t$.

We trained with Softmax and scorer-only entropy regularization ($-0.1H(w)$) for 50 epochs using Adam at $10^{-4}$, one slide per batch, and eight-slide gradient accumulation. Each fold used its best validation C-index checkpoint throughout.

\paragraph{Constraint selection.}
On the 19-point grid in Appendix~\ref{app:F}.3, no fold met all three classification targets. After refinement, only KIRC Fold~1 met all three, and four folds met the moderate target. We therefore used a separate exploratory rule.

We chose the strongest evaluated constraint with $k=\lceil\rho N\rceil=1$ on at most 5\% of $V$ validation slides. We fixed $\rho$ at the reciprocal bag size of descending rank $\lfloor0.05V\rfloor+1$ plus $10^{-12}$. Mean $k=1$ rates were 3.99\% on validation and 6.19\% on test (6.36\% over all test slides).

Individual and Coalition shared the same per-slide cap $k/N$. We allowed arbitrary finite changes to at most $\lceil\eta N\rceil$ scores per slide, independently across slides, with fixed patch features and outcomes. We evaluated $\eta\in\{0.5\%,1\%,2\%,5\%\}$.

\subsection{From Slide Logits to Certified Concordance}
Let $e_{ist}$ collect the inner products of head weight $t$ with fixed patch representations on slide $s$ of patient $i$. A lower bound $B_{is}(e)$ on $w^\top e$ under admissible score changes gives both logit bounds.
\[
\ell_{ist}=b_t+w^\top e_{ist},\qquad
\ell^-_{ist}=b_t+B_{is}(e_{ist})\le\ell_{ist}\le
b_t-B_{is}(-e_{ist})=\ell^+_{ist}.
\]
The sigmoid $\sigma$ gives conditional hazards. For patient $i$ with slides $\mathcal S_i$, we define slide risk, patient risk, and bounds by
\[
R(z)=-\sum_{t=1}^{4}\prod_{u=1}^{t}[1-\sigma(z_u)],\qquad
r_i=\frac{\sum_{s\in\mathcal S_i}R(\ell_{is})}{|\mathcal S_i|},\qquad
L_i=\frac{\sum_{s\in\mathcal S_i}R(\ell^-_{is})}{|\mathcal S_i|},\quad
U_i=\frac{\sum_{s\in\mathcal S_i}R(\ell^+_{is})}{|\mathcal S_i|}.
\]
For Harrell's C-index, $(i,j)$ is comparable if $i$ has an observed event before $j$'s follow-up ends or at the same time as $j$ is censored. The pair contributes one for $r_i-r_j>\tau$, half for $|r_i-r_j|\le\tau$, and zero otherwise, with $\tau=10^{-8}$.

\newtheorem{survivalprop}{Proposition}[section]
\begin{survivalprop}[Certified concordance under sparse score changes]\label{prop:survival}
For a nonempty set $\mathcal P$ of comparable pairs oriented as above, the certified C-index bounds the worst-case C-index over admissible perturbations $\Delta$ from below.
\[
C_{\mathrm{cert}}=\frac{1}{|\mathcal P|}\sum_{(i,j)\in\mathcal P}
\mathbf 1\{L_i-U_j>\tau\}
\le C^*=\inf_\Delta C(r(\Delta))\le C_{\mathrm{clean}}.
\]
\end{survivalprop}
\begin{proof}
Each factor $1-\sigma(z_u)$ lies in $[0,1]$ and is nonincreasing, so $R$ is coordinatewise nondecreasing. Averaging the slide bounds yields $L_i\le r_i(\Delta)\le U_i$. Each counted pair remains strictly concordant and contributes one. All other contributions are nonnegative. Taking the infimum gives the lower bound, and the clean scores are feasible.
\end{proof}

\paragraph{Conservative prefix bounds.}
Both rules used a $32\times8$ grid of prefix ranks and splits. On $[a,h]$, Appendix~\ref{app:adaptive-prefix} gives $q_j(a')\le q_j(a)+F(h)-F(a)$ for $a\le a'\le h$. We maximized over intervals, used the next evaluated rank for skipped ranks, and took the minimum with Combined. This gives $\widehat U_j\ge U_j$. Nonnegative evidence gaps imply $\widehat L_{\rm SP}\le L_{\rm SP}\le d^*$ for each linear objective. Exact suprema can only narrow risk intervals, preserving certified pairs. Theorem~\ref{thm:sp-gap} bounds the linear error with exact suprema.

\subsection{Certification Results}
\begingroup
\setlength{\textfloatsep}{8pt}
\setlength{\intextsep}{8pt}
\setlength{\abovecaptionskip}{5pt}
\setlength{\belowcaptionskip}{5pt}
\begin{table}[!htb]
\centering\small
\caption{Certified C-index under unbounded per-slide changes. Both rules share caps, SOE checkpoints, and the Sparse Prefix (SP) grid. We average five test folds per cohort and weight the eight cohorts equally. Higher values give stronger lower bounds.}
\label{tab:surv-cert}
\begin{tabular*}{.95\linewidth}{@{\extracolsep{\fill}}llrrrr@{}}
\toprule
Pooling & Certificate & 0.5\% & 1\% & 2\% & 5\%\\
\midrule
Individual & Combined / Exact-TV & .50808 & .43106 & .32783 & .17583\\
 & Sparse Prefix & .52209 & .46067 & .37367 & .23221\\
\midrule
Coalition & TV & .46606 & .35898 & .22636 & .07016\\
 & Combined & .51066 & .43757 & .34055 & .19937\\
 & Exact-TV & .51073 & .43762 & .34073 & .19957\\
 & Sparse Prefix & .52415 & .46524 & .38653 & .26145\\
\midrule
Difference & SP, Coalition $-$ Individual & $+.00206$ & $+.00457$ & $+.01286$ & $+.02924$\\
\bottomrule
\end{tabular*}
\end{table}

Sparse Prefix improved on Exact-TV at every budget for Coalition (\tabref{tab:surv-cert}). At 5\%, the gain was 0.06188 (paired 95\% CI $[0.05587,0.06793]$, Holm-adjusted $p=.00020$). For Individual, Combined and Exact-TV certified the same pairs, and Sparse Prefix raised the bound by 0.05638 at 5\%. With Sparse Prefix, Coalition's lower bound exceeded Individual's by 0.02924 at 5\% (paired 95\% CI $[0.02542,0.03316]$, Holm-adjusted $p=.00020$), with a positive difference in all 40 folds.

We computed differences before rounding. We jointly resampled patients within each fold, redrawing samples with no comparable pairs to obtain 20,000 valid paired bootstrap replicates. We recomputed concordance each time. Percentile intervals condition on the checkpoints and validation choices. We applied Holm correction across four budgets per contrast to centered two-sided tests (Appendix~\ref{app:statisticalTests}).

\subsection{Attacks and Limits of the Comparison}
\begin{table}[!htb]
\centering\small
\caption{Worst-case C-index bounds from Sparse Prefix and feasible joint attacks. Each patient's perturbed risk is shared across all pairs in a fold.}
\label{tab:surv-attack}
\begin{tabular*}{.85\linewidth}{@{\extracolsep{\fill}}lcc@{}}
\toprule
Per-slide budget & Individual & Coalition\\
\midrule
0.5\% & $[.52209,.58353]$ & $[.52415,.58442]$\\
1\%   & $[.46067,.55567]$ & $[.46524,.55844]$\\
2\%   & $[.37367,.50701]$ & $[.38653,.51644]$\\
5\%   & $[.23221,.39654]$ & $[.26145,.42761]$\\
\bottomrule
\end{tabular*}
\end{table}

\paragraph{Joint attacks.}
We ranked patches by evidence projected onto the clean gradient of $R$ and used both orders. For $m=\lceil\eta N\rceil$, we raised the first $m$ scores to the clean maximum plus 60, either equally or with an extra $35(m-j)$ at rank $j$. We also lowered the last $m$ scores to the clean minimum minus 60, or combined equal increases on the first $\lceil m/2\rceil$ with decreases on the last $\lfloor m/2\rfloor$. We repeated the ordered increases with each evidence vector as the ranking criterion.

We averaged slide minima, clean risks, and maxima to obtain three choices per patient. From the clean assignment and nine random starts, we made up to 20 passes in random patient order, updating only to reduce total pair credit. We kept the lowest C-index including the clean assignment. For all 320 attacks we checked slide budgets and recomputed projections, risks, and C-indices in double precision.

\paragraph{Cohort and pairwise results.}
At 5\%, \tabref{tab:surv-attack} leaves the ordering of worst-case concordance unresolved, with $C^*_{\rm Coalition}-C^*_{\rm Individual}\in[-0.13509,0.19540]$. Among 64,068 comparable pairs, we found 101 initially concordant pairs for which Coalition certified concordance and Individual admitted a reversal. We used the low risk for the earlier event and the high risk for the other patient. These perturbations can differ across pairs. In 98 pairs, clean attention agreed on every slide of both patients (TV at most $10^{-8}$). Of these, 83 remained after excluding 250 patients with a $k=1$ slide.

\paragraph{Uniform pooling.}
On shared SOE checkpoints, uniform pooling at inference gave a clean C-index of 0.61851 versus 0.62300 for Coalition. The clean gain is uncertain (paired difference 0.00450, 95\% CI $[-0.00003,0.00947]$). Uniform pooling is score-invariant and exceeded both attack upper bounds at every budget in \tabref{tab:surv-attack}.
\endgroup

\end{document}